\documentclass[10pt,twocolumn,letterpaper]{article}

\usepackage[pagenumbers]{cvpr}

\usepackage{xspace}

\makeatletter
\DeclareRobustCommand\onedot{\futurelet\@let@token\@onedot}
\def\@onedot{\ifx\@let@token.\else.\null\fi\xspace}

\def\ie{\emph{i.e}\onedot}

\makeatother

\definecolor{cvprblue}{rgb}{0.21,0.49,0.74}
\usepackage[pagebackref,breaklinks,colorlinks,allcolors=cvprblue]{hyperref}
\usepackage[table]{xcolor}
\usepackage{multirow}
\usepackage{booktabs}
\definecolor{loopblue}{RGB}{42,109,163}
\newcommand{\looptwo}{\cellcolor{loopblue!15}2}
\newcommand{\loopthree}{\cellcolor{loopblue!35}3}

\def\confName{CVPR}
\def\confYear{2027}
\title{TinyLoop: Selective Block Looping Makes Parameter-Efficient DiTs}

\author{
Bochong Zhang\textsuperscript{1,5}\quad
Peng-Tao Jiang\textsuperscript{2,*}\quad
Chengcheng Liu\textsuperscript{2}\quad
Bo Li\textsuperscript{2}\quad
Bin Li\textsuperscript{1}\quad
Xuhui Fan\textsuperscript{3}\quad \\
Chi-Man Pun\textsuperscript{4}\quad
Xiaodong Cun\textsuperscript{5,*}\\[3pt]
{\small \textsuperscript{1}Fudan University\quad \textsuperscript{2}vivo BlueImage Lab}
{\small \textsuperscript{3}Macquarie University\quad \textsuperscript{4}University of Macau}\\
{\small \textsuperscript{5}GVC Lab, Great Bay University}\\[5pt]
{\normalsize\bfseries\href{https://tiny-loop.github.io}{Project page: tiny-loop.github.io}}
}

\begin{document}

\twocolumn[{
\maketitle
\begin{center}
    \captionsetup{type=figure}
    \vspace{-1em}\includegraphics[width=1.0\textwidth,height=0.5\textwidth]{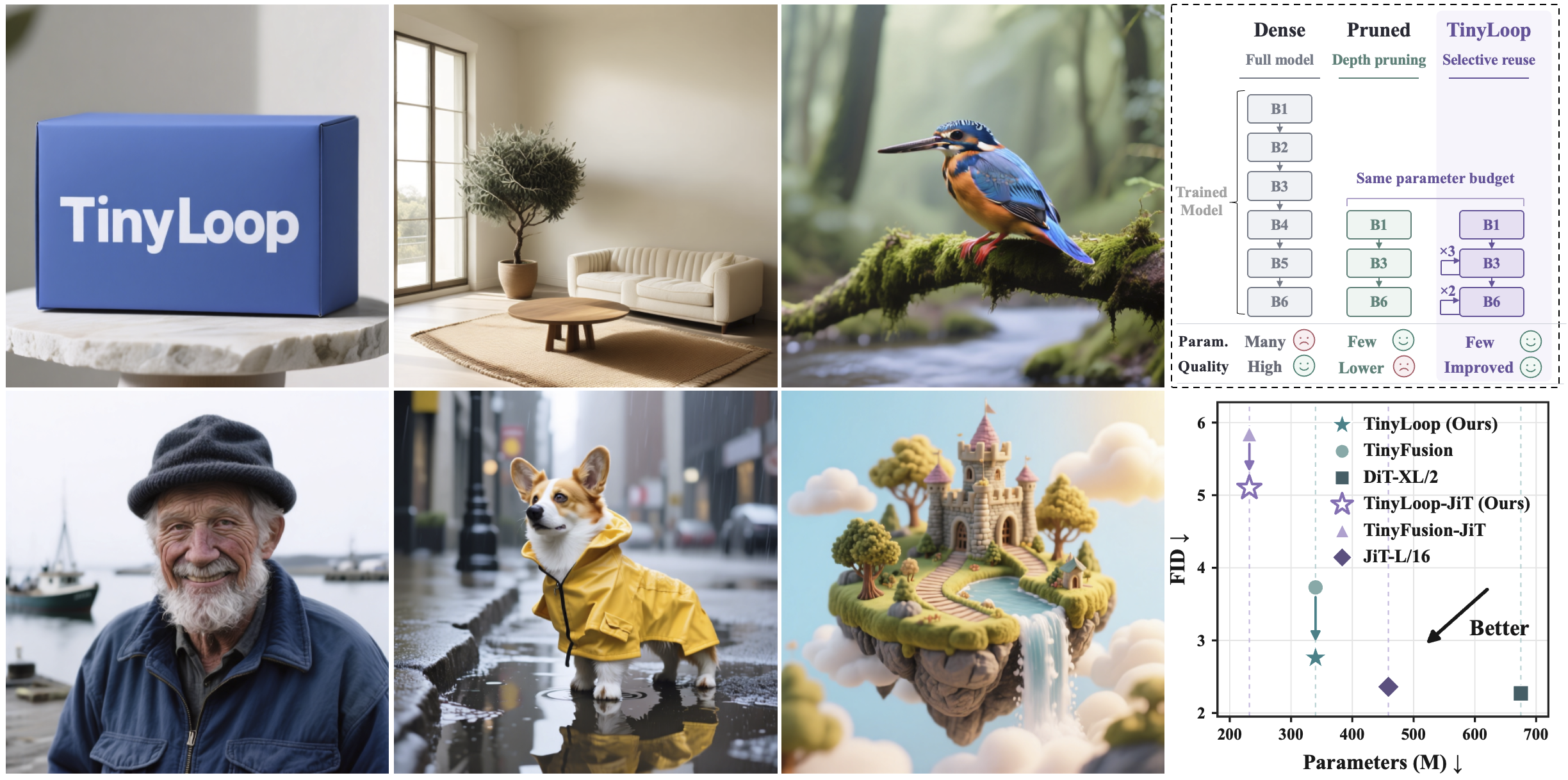}
    \vspace{-2em}
    \captionof{figure}{
    \textbf{TinyLoop improves generation quality through selective layer reuse.}
    \textbf{Left:} 
    Text-to-image samples from TinyLoop on Qwen-Image~\cite{qwenimage} illustrate diverse subjects and text rendering.
    \textbf{Top right:} 
    Depth pruning reduces both parameter count and computational depth. 
    TinyLoop selectively reuses retained blocks with shared weights to recover computational depth at the same parameter budget. 
    Layer indices and repetition counts are schematic.
    \textbf{Bottom right:} 
    TinyLoop achieves lower FID than depth-pruned baselines at matched parameter budgets across DiT~\cite{dit} and JiT~\cite{jit}, using approximately half the parameters of their original models.
    }
    \label{fig:teaser}
    \vspace{-0.2em}
\end{center}
}]

\begingroup
\renewcommand{\thefootnote}{*}
\footnotetext[1]{Corresponding authors.}
\endgroup
\begin{abstract}
Diffusion Transformers~(DiTs) have strong generative capabilities, but their large parameter counts limit deployment efficiency. 
Existing depth-pruning approaches reduce model size by removing redundant Transformer blocks directly, often at the cost of degraded generation quality. 
We propose TinyLoop, a parameter-efficient framework that combines structured depth pruning with selective, weight-shared reuse of retained blocks to recover computational depth.
Our key observation is that retained blocks exhibit different sensitivities to repeated execution.
To exploit this heterogeneity, TinyLoop learns per-block execution counts through compute-aware loop allocation.
We then fine-tune the looped student with intermediate feature distillation from the pretrained teacher to recover generation quality.
We evaluate TinyLoop on DiT and JiT for class-conditional image generation and on Qwen-Image for text-to-image generation. 
Experiments show that TinyLoop reduces the parameter count of DiT-XL/2 by 49.6\%, with FID-50K increasing from 2.27 to 2.76 on ImageNet $256\times256$. 

\end{abstract}

\vspace{-1em}
\section{Introduction}
\label{sec:intro}

Large Diffusion Transformers~(DiTs)~\cite{dit} serve as powerful backbones for both image generation~\cite{pixart,sd35,qwenimage,flux1,flux2} and video generation~\cite{cogvideox,hunyuanvideo,wan,opensora2}.
As these models grow in size, their weights become increasingly difficult to fit in device memory and limit their practical usage.

Structured depth pruning removes entire Transformer blocks from pretrained DiTs, thereby directly reducing model parameters and computational costs. 
Recent methods select blocks for pruning based on their importance or position~\cite{sana15,hierarchicalprune}, identify redundant groups of consecutive blocks~\cite{PPCL}, or learn which blocks to retain based on expected performance after fine-tuning~\cite{tinyfusion}.
Although effective, removing entire blocks reduces computational depth, which can hurt generation quality under aggressive pruning~\cite{tinyfusion,PPCL}.
How can we make better use of the remaining parameters to improve generation quality?

Looped Transformers offer a way to reuse the remaining parameters. Looped language models repeatedly apply the same Transformer blocks with shared weights~\cite{think-at-hard,loopformer,mor,looplm}.
In visual generation, prior works have explored parameter-efficient generation and flexible inference depth~\cite{ELT,lift}, stable iterative refinement~\cite{loopdit}, and representation-guided recurrence~\cite{loopREG}.
In contrast, we investigate whether looping blocks retained from a pretrained DiT can recover generation quality lost to pruning.

\begin{figure}[t]
    \centering
    \includegraphics[width=\columnwidth]{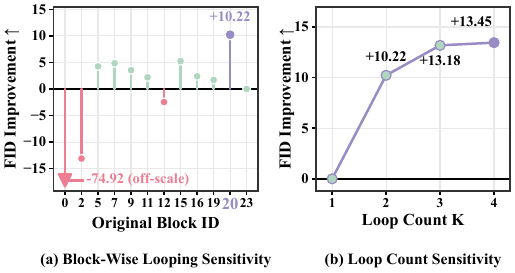}
    \vspace{-2em}
    \caption{\textbf{Block-dependent sensitivity in pruned JiT-L/16.} 
    We train a 12-block student for one epoch per configuration with the
    same initialization.
    Both panels report FID improvement over the no-loop baseline.
    (a) Each retained block is independently executed twice,
    while all other blocks are executed once.
    (b) Effects of different loop counts.
    }
    \label{fig:loop_difference}
\end{figure}

However, retained blocks exhibit different sensitivities to repeated execution. Uniformly looping all retained blocks therefore ignores this heterogeneity and may introduce unnecessary computational overhead.
For example, in Fig.~\ref{fig:loop_difference}, repeating a single block can either reduce or increase FID, depending on which block is repeated (Fig.~\ref{fig:loop_difference}(a)). Even for a block that benefits from repetition, each additional execution yields a smaller gain~(Fig.~\ref{fig:loop_difference}(b)). Overall, given a fixed compute budget, which retained blocks should be repeated, and how often?

We propose TinyLoop, a three-stage framework for parameter-efficient compression that combines depth pruning with selective block reuse.
First, we employ structured depth pruning to identify and retain a compact subset of Transformer blocks, substantially reducing the number of unique model parameters.
Second, with the retained architecture fixed, we introduce a learnable per-block loop allocation mechanism that determines the execution count of each retained block under an explicit compute constraint. 
Unlike uniform looping or strategies relying on predefined, static criteria, our approach learns to distribute loop computation non-uniformly across the network, allowing different blocks to receive different amounts of computation.
Finally, we perform loop-aware fine-tuning on the resulting compressed student, leveraging supervision from the pretrained teacher to mitigate performance degradation and preserve generation quality.
Together, these stages decouple the number of unique DiT blocks from the effective execution depth, enabling substantial parameter reduction while maintaining generation quality.
We evaluate the proposed framework on DiT~\cite{dit}, JiT~\cite{jit} and Qwen-Image~\cite{qwenimage}, considering different compression ratios and inference-compute budgets. 
We compare against depth-pruned models and manually designed recurrent configurations to investigate the effectiveness of the proposed method.

Our main contributions are summarized as follows:
\begin{itemize}
    \item We present a parameter-efficient DiT compression framework that combines structured depth pruning with parameter-shared block looping, decoupling the number of unique Transformer blocks from the effective execution depth.
    
    \item We introduce a learnable per-block loop allocation mechanism that distributes recurrent computation non-uniformly across retained blocks under an explicit computation budget.
    
    \item We develop a teacher-guided, loop-aware fine-tuning strategy that adapts the compressed DiT to its recurrent execution structure and helps preserve generation quality after compression.
\end{itemize}

\section{Related Work}
\label{sec:related}

\noindent\textbf{Parameter-Efficient Diffusion Transformers.}
Compressing pretrained DiTs aims to reduce model size while preserving generation quality.
Structured compression reduces the storage and inference costs of diffusion transformers by removing redundant model components.
Structured depth pruning removes redundant blocks, with importance- and position-aware criteria guiding layer selection~\cite{hierarchicalprune,amberimage}.
TinyFusion~\cite{tinyfusion} selects layers according to their recoverability after adaptation, while PPCL~\cite{PPCL} identifies redundant contiguous block intervals and transfers their transformations through distillation.
Although depth pruning reduces the number of unique blocks, it also removes intermediate transformations from the computational path.
This motivates reusing retained blocks to increase executed depth without reinstating independent parameters for each removed layer.

\begin{figure*}[t]
    \centering
    \includegraphics[width=\textwidth]{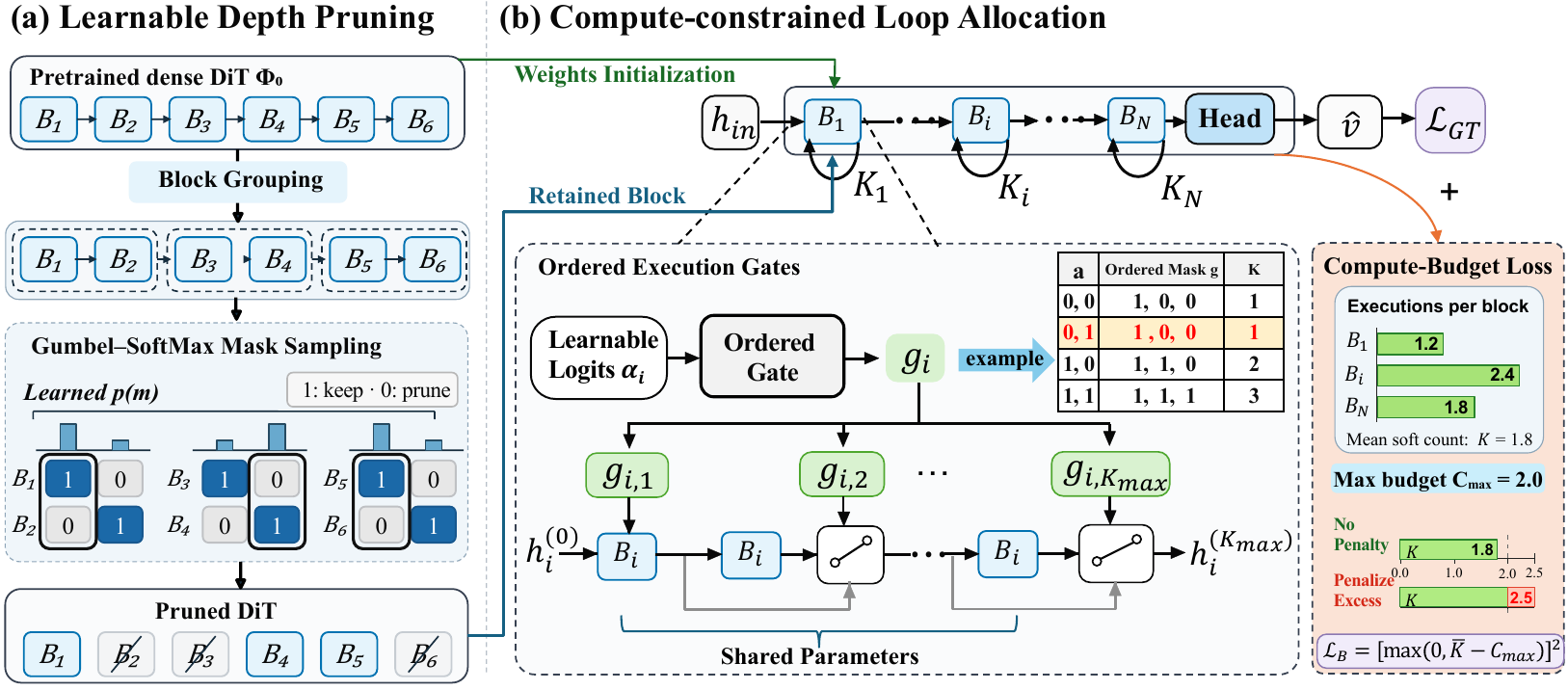}
    \vspace{-2em}
    \caption{
    \textbf{Overview of parameter-efficient architecture selection.}
    \textbf{(a) Learnable Depth Pruning.}
    Starting from a pretrained dense DiT $\Phi_0$, group-wise Gumbel--Softmax mask sampling identifies the retained block set $\mathcal{S}$.
    The resulting pruned model inherits the corresponding pretrained weights.
    \textbf{(b) Compute-constrained loop allocation.}
    With $\mathcal{S}$ fixed, ordered continuation gates are optimized with soft budget regularization to allocate repeated executions with shared weights.
    Thresholding these gates yields discrete per-block execution counts $\widehat{\mathbf{K}}$, each including the initial execution.
    }
    \vspace{-1em}
    \label{fig:framework}
\end{figure*}

\noindent\textbf{Looped Transformers in Language Models.}
Looped transformers decouple parameter count from computational depth by repeatedly applying shared blocks. 
This paradigm has been extensively explored in natural language processing (NLP), where recurrent computation provides a parameter-efficient means of increasing effective depth.
Universal Transformers~\cite{uni_transformers} explore depth recurrence with adaptive halting, while Mixture-of-Recursions~\cite{mor} and looped language models~\cite{looplm} investigate dynamic recursive computation.
LoopFormer~\cite{loopformer} further supports elastic inference depth.
Looping can also be introduced into pretrained transformers.
Relaxed Recursive Transformers~\cite{relaxedrecursive} compress pretrained language models through weight sharing and adaptation, while UpLoop~\cite{uploop} introduces local layer-wise recurrence with learned residual gates.
Think-at-Hard~\cite{think-at-hard} learns token-wise continuation in pretrained language models, whereas LoopMDM~\cite{loopmdm} studies selective block recurrence and adaptive inference in masked diffusion language modeling.

\noindent\textbf{Looped Transformers for Visual Generation.}
For visual generation, Elastic Looped Transformers (ELT)~\cite{ELT} introduce intra-loop self-distillation to support elastic inference depths.
LiFT~\cite{lift} employs continuous-depth flow targets, while Looped-DiT~\cite{loopdit} combines intermediate supervision with self-modulating attention to stabilize recurrent updates.
LoopREG~\cite{loopREG} places recurrence at a representation-supervised layer and aligns the final recurrent state with frozen visual-encoder features.
These studies show how to train shared blocks for repeated execution. We study how to allocate those executions across the blocks retained after pruning a pretrained large DiT.

\section{Method}
\label{sec:method}

Given a pretrained large DiT, TinyLoop aims to reduce the number of unique Transformer blocks while preserving its computational depth and generation quality. 
Unlike conventional depth pruning, which reduces both parameter count and computational depth, we decouple the two through repeated execution of retained blocks.
To this end, we propose a three-stage framework comprising learnable depth pruning, compute-constrained loop allocation, and loop-aware recovery training.
We first identify a compact subset of pretrained blocks and learn which retained blocks to repeat and how many times under a computational budget (Sec.~\ref{sec:autolayer}). 
We then adapt the resulting architecture through loop-aware recovery training to mitigate the generation quality degradation caused by pruning (Sec.~\ref{sec:method_recovery}).

\subsection{Parameter-Efficient Architecture Selection}
\label{sec:autolayer}
Given a pretrained DiT with \(L\) Transformer blocks, we seek to retain \(N<L\) unique blocks and determine the execution count of each retained block under a prescribed compute budget. We formulate this joint pruning and loop-allocation problem as architecture selection, where each candidate is evaluated by its recoverability after parameter adaptation.
Let $\mathcal M_N=\{\mathbf m\in\{0,1\}^{L}:\sum_{i=1}^{L}m_i=N\}$ denote the admissible pruning masks, so that every candidate retains exactly $N$ of the $L$ pretrained blocks.
Formally, the ideal objective is:
\begin{equation}
\label{eq:ideal}
    \min_{\mathbf m\in\mathcal M_N,\mathbf K}\; \mathcal R(\mathbf m,\mathbf K)
    \quad \mathrm{s.t.}\quad C(\mathbf m,\mathbf K)\le C_{\max}.
\end{equation}
Here, $m_i=1$ indicates that block $i$ is retained, and $
\mathbf K=(K_i)_{i\in\mathcal S}\in\{1,\ldots,K_{\max}\}^{N}$, and
$K_i\in\{1,\ldots,K_{\max}\}$ specifies the execution counts of the retained blocks.
The recoverability objective $\mathcal R(\mathbf m,\mathbf K)$ is the minimum expected generation training loss attainable after adapting the selected architecture from the pretrained weights $\Phi_0$; lower values indicate better recoverability.

Specifically, this searching loss is:
\begin{equation}
\label{eq:searching_loss}
\mathbb E_{x\sim\mathcal D}[\mathcal L_{\mathrm{GT}}(x;\Phi_0+\Delta\Phi,\mathbf m,\mathbf K)],
\end{equation}
minimized over the parameter updates $\Delta\Phi$, where $\mathcal D$ is the training data distribution and $\mathcal L_{\mathrm{GT}}$ is the standard diffusion~\cite{ddpm} or flow matching~\cite{flow_matching} loss.
$C(\mathbf m,\mathbf K)$ and $C_{\max}$ denote the computational cost of the resulting architecture and the prescribed compute budget, respectively.

However, directly optimizing Eq.~\eqref{eq:ideal} is challenging, as the joint search over pruning masks and per-block loop allocations results in a large combinatorial search space. We therefore decompose the joint architecture search into two sequential stages, \ie, we first select a compact subset of pretrained blocks through depth pruning without looping in Sec.~\ref{sec:depth_pruncing}, and then optimize their execution counts using compute-budget regularization in Sec.~\ref{sec:loop_allocation}.

\subsubsection{Learnable Depth Pruning}
\label{sec:depth_pruncing}

Following TinyFusion~\cite{tinyfusion}, we adopt learnable depth pruning to identify a compact subset of retained Transformer blocks. 
As illustrated in Fig.~\ref{fig:framework}~(a), we partition the pretrained blocks into groups and employ differentiable Gumbel-Softmax sampling~\cite{gumbel-softmax} to select the retained block from each group. 
Let $\mathbf m=[m_1,\ldots,m_L]\in\{0,1\}^{L}$ denote the binary pruning mask, where $m_i=1$ indicates that block $i$ is retained. 
The masked block computation is defined as
\begin{equation}
\label{eq:masked_layer}
    h_{i+1}
    =m_i B_i(h_i)+(1-m_i)h_i,
\end{equation}
where $B_i$ denotes the $i$-th pretrained Transformer block and $h_i$ is its input.
We parameterize the pruning mask with a learnable distribution $p(\mathbf m)$ supported on $\mathcal M_N$, restricting the search to architectures with exactly $N$ retained blocks, and optimize
\begin{equation}
\label{eq:pruning}
    \min_{p(\mathbf m),\Delta\Phi_{\mathrm{prune}}}
    \mathbb E_{\substack{x\sim\mathcal D\\
    \mathbf m\sim p(\mathbf m)}}
    \Big[
    \mathcal L_{\mathrm{GT}}
    \big(x;\Phi_0+\Delta\Phi_{\mathrm{prune}},\mathbf m\big)
    \Big],
\end{equation}
where $\Delta\Phi_{\mathrm{prune}}$ denotes LoRA~\cite{lora} updates used to approximate the
recoverability of sampled pruning architectures. 
We employ Gumbel-Softmax~\cite{gumbel-softmax} to enable gradient-based optimization of the pruning distribution.
After optimization, we discretize the learned distribution to obtain the pruning mask $\mathbf m^\star$, yielding a set of $N$ retained blocks $\mathcal S=\{i\mid m_i^\star=1\}$.

\subsubsection{Compute-Constrained Loop Allocation}
\label{sec:loop_allocation}

Given the selected architecture $\mathbf m^\star$, we next seek per-block execution counts $\mathbf K$ that minimize $\mathcal R(\mathbf m^\star,\mathbf K)$ subject to $C(\mathbf m^\star,\mathbf K)\le C_{\max}$.
Since retained blocks differ in their ability to compensate for pruned depth through repeated execution, effective loop allocation requires determining both which blocks to repeat and how many additional executions to assign.
However, the discrete nature of loop counts poses challenges for direct gradient-based optimization.
As illustrated in Fig.~\ref{fig:framework}(b), we address this
challenge with learnable ordered execution gates that control successive executions of each retained block, along with a soft penalty to encourage adherence to the prescribed compute budget. Below, we give the details of each part.

\paragraph{Ordered Execution Gates.}
The effectiveness of repeated execution varies across retained DiT blocks. 
To enable selective block reuse, we learn a variable execution count for each retained block, allowing additional computation to be allocated where it is beneficial.

Rather than directly optimizing discrete execution counts, we formulate per-block looping allocation as a sequence of ordered continuation decisions. 
For each retained block $i\in\mathcal S$, the first execution is always performed, while each subsequent execution is enabled only if all preceding continuation decisions are active. 
Specifically, we introduce $K_{\max}-1$ learnable logits $\{\alpha_{i,r}\}_{r=1}^{K_{\max}-1}$, where $\alpha_{i,r}$ controls whether block $i$ continues to its $(r+1)$-th execution. 
To enable gradient-based optimization, we adopt stretched hard-concrete gates~\cite{hard-concrete} with a straight-through estimator.
For each continuation decision $r\in\{1,\ldots,K_{\max}-1\}$, we sample $u_{i,r}\sim\mathcal U(\epsilon,1-\epsilon)$ and compute
\begin{equation}
    \label{eq:gate}
    \begin{aligned}
        s_{i,r}
        &=\operatorname{clip}_{[0,1]}\!\left[
        (\zeta-\gamma)\sigma\!\left(
        \frac{\alpha_{i,r}+\operatorname{logit}(u_{i,r})}{\tau}
        \right)+\gamma\right],\\
        a_{i,r}
        &=\operatorname{sg}\!\left(
        \mathbb I[s_{i,r}\ge\eta]-s_{i,r}
        \right)+s_{i,r},
    \end{aligned}
\end{equation}
where $\tau$ is the relaxation temperature, $(\gamma,\zeta)$ are the stretch parameters, $\eta$ is the binarization threshold, and $\operatorname{sg}(\cdot)$ denotes the stop-gradient operator. 
The resulting gates $a_{i,r}$ are binary in the forward pass while gradients propagate through their continuous relaxations $s_{i,r}$.

To ensure consecutive executions, we construct ordered execution gates
\begin{equation}
\label{eq:prefix}
    g_{i,1}=1,\qquad
    g_{i,k}=\prod_{r=1}^{k-1}a_{i,r},
    \quad 2\le k\le K_{\max}.
\end{equation}
This prefix constraint ensures that the $k$-th execution is enabled only if all preceding continuation decisions are active.
Given the input hidden state $h_i^{(0)}$, the $k$-th execution of the retained block is defined as
\begin{equation}
\label{eq:loop_forward}
    \begin{aligned}
        \widetilde h_i^{(k)}
        &=B_i(h_i^{(k-1)}),\\
        h_i^{(k)}
        &=g_{i,k}\widetilde h_i^{(k)}
        +(1-g_{i,k})h_i^{(k-1)},
    \end{aligned}
\end{equation}
for $k=1,\ldots,K_{\max}$. During loop search, all candidate executions are evaluated to preserve gradients for the gates, whereas inference evaluates only the selected number of executions.
We initialize the learnable logits to yield an approximately uniform distribution over execution counts.

\paragraph{Compute-Budget Regularization.}
To control the computational overhead introduced by block looping, we regularize the expected number of executions per retained block.
Let $q_{i,r}=\sigma(\alpha_{i,r})$ denote a differentiable approximation to the probability of activating the $r$-th continuation gate of block $i$.
Under independent gate sampling and the prefix constraint in Eq.~\eqref{eq:prefix}, the average execution count is estimated as
\begin{equation}
\label{eq:expected_loop_count}
    \bar K =
    \frac{1}{N}\sum_{i\in\mathcal S}
    \left(
    1+\sum_{r=1}^{K_{\max}-1}
    \prod_{j=1}^{r}q_{i,j}
    \right).
\end{equation}
To discourage allocations exceeding the prescribed compute budget, we introduce a one-sided penalty:
\vspace{-0.5em}
\begin{equation}
\label{eq:budget}
    \mathcal L_{\mathrm B}
    =
    \left[\max(0,\bar K-C_{\max})\right]^2,
\end{equation}
The overall loop search objective jointly optimizes the architecture logits $\boldsymbol\alpha$ and model parameters $\Delta\Phi_\mathrm{loop}$:
\vspace{-1em}
\begin{multline}
\label{eq:loop_search}
    \min_{\boldsymbol\alpha,\Delta\Phi_{\mathrm{loop}}}\;
    \mathbb E_{\substack{x\sim\mathcal D\\
    \mathbf a\sim p_{\boldsymbol\alpha}(\mathbf a)}}\!
    \Big[\mathcal L_{\mathrm{GT}}
    \big(x;\Phi_0+\Delta\Phi_{\mathrm{loop}},
    \mathbf m^\star,\mathbf K(\mathbf a)\big)\Big]\\
    {}+\lambda_{\mathrm B}\mathcal L_{\mathrm B},
\end{multline}
where $p_{\boldsymbol\alpha}$ denotes the distribution of sampled execution gates, $\mathbf K(\mathbf a)$ represents the resulting per-block execution counts, and $\lambda_{\mathrm B}$ controls the budget regularization strength.
After optimization, we obtain a discrete loop allocation by thresholding the deterministic hard-concrete gate values:
\begin{equation}
\label{eq:loop_export}
    \begin{aligned}
        \widehat a_{i,r}
        &=\mathbb I\left[
        (\zeta-\gamma)
        \sigma\left(\frac{\alpha_{i,r}}{\tau}\right)
        +\gamma\ge\delta
        \right],\\
        \widehat K_i
        &=1+\sum_{r=1}^{K_{\max}-1}
        \prod_{j=1}^{r}\widehat a_{i,j},
    \end{aligned}
\end{equation}
where $\delta$ denotes the discretization threshold.
This yields the final loop allocation $\widehat{\mathbf K}$, which specifies the fixed architecture for subsequent loop-aware recovery training.

\begin{figure}[t]
    \centering
    \includegraphics[width=\columnwidth]{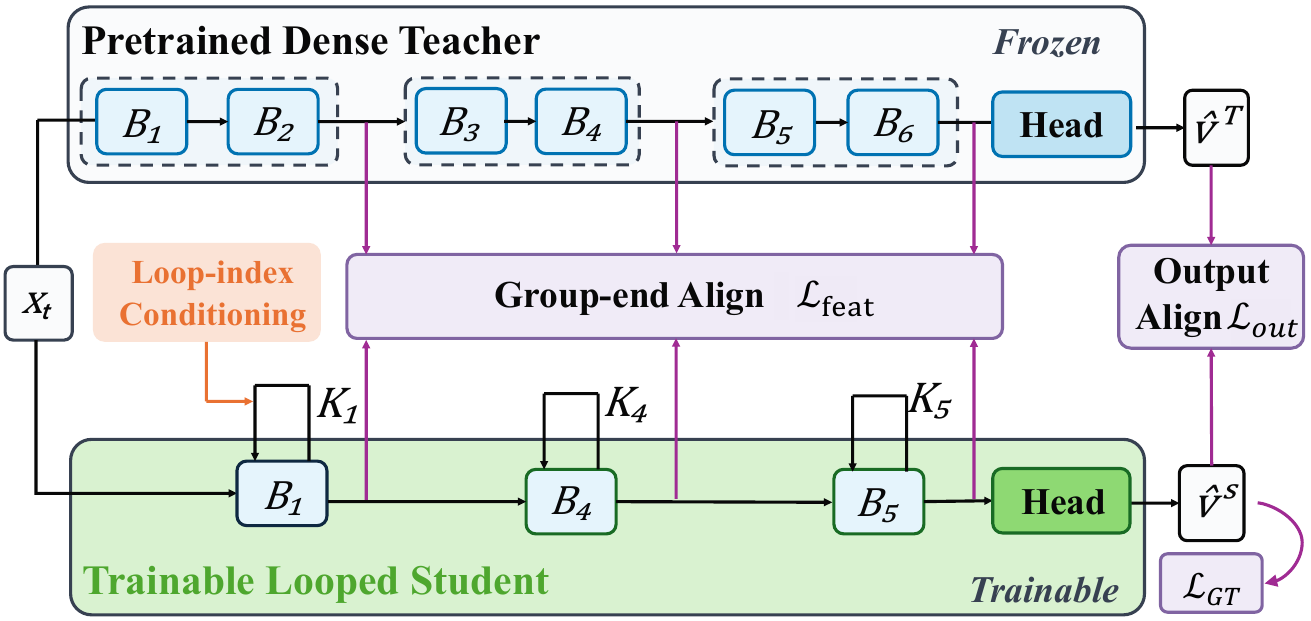}
    \vspace{-2em}
    \caption{\textbf{Loop Recovery Fine-Tuning.}
    The student is reinitialized from the original pretrained weights and fully fine-tuned with both $\mathcal{S}$ and $\widehat{\mathbf{K}}$ fixed.
    Blocks with $\widehat{K}_i>1$ incorporate a zero-initialized loop-index conditioning pathway.
    A frozen dense teacher provides output and group-end feature distillation, with student features extracted after the final execution of the corresponding retained blocks.
    Only architecture information is transferred between stages.
    }
    \vspace{-1em}
    \label{fig:loop_recovery}
\end{figure}

\subsection{Loop-Aware Recovery Training}
\label{sec:method_recovery}
The preceding architecture search determines which pretrained blocks to retain and how many times each retained block should be executed.
To adapt the resulting architecture, we perform loop-aware recovery training to restore generation quality.  Given the pruning mask $\mathbf m^\star$ and the selected loop allocation $\widehat{\mathbf K}$, we initialize each retained block of the student model with its corresponding pretrained weights from $\Phi_0$. 
We then perform model distillation by fine-tuning the parameters of the student with the architecture fixed using the frozen teacher~( in Fig.~\ref{fig:loop_recovery}).

Although repeated executions share the same block parameters, they may serve different computational roles.
To distinguish these executions, we introduce a learnable loop-index embedding $e_k$ for blocks executed more than once.
For retained block $i$, its $k$-th execution is defined as
\begin{equation}
\label{eq:loop_condition}
    h_i^{(k)} =
    \begin{cases}
        B_i(h_i^{(k-1)}), & \widehat K_i=1,\\
        B_i(h_i^{(k-1)}; e_k), & \widehat K_i>1,
    \end{cases}
\end{equation}
where $k=1,\ldots,\widehat K_i$, and $h_i^{(0)}$ denotes the input to block $i$.
The loop-index embedding is incorporated through an additional conditioning pathway, which is zero-initialized to preserve the pretrained block behavior at the beginning of recovery training.

\begin{table*}[t]
    \centering
    \caption{Main comparison on ImageNet $256\times256$.
    \emph{Unique blocks} is the number of distinct Transformer blocks,
    while \emph{block executions} counts all block applications per denoiser forward pass, including repeated uses of shared weights.
    Params reports the base-model parameter count $\rightarrow$ the pruned-model parameter count; unpruned models show a single value.
    FID-50K uses 50,000 generated images under a consistent evaluation protocol.}
    \vspace{-1em}
    \label{tab:main_comparison}
    \setlength{\tabcolsep}{5pt}
    \renewcommand{\arraystretch}{1.15}
    \normalsize
    \def\TinyLoopMainTableBody{%
        \toprule
        \multirow{2}{*}{Model}
        & Unique blocks
        & \multirow{2}{*}{Epochs}
        & \multirow{2}{*}{Params.}
        & \multirow{2}{*}{FID-50K $\downarrow$}
        & \multirow{2}{*}{IS $\uparrow$}
        & \multirow{2}{*}{Precision $\uparrow$}
        & \multirow{2}{*}{Recall $\uparrow$} \\
        & $\Rightarrow$ Block exec.
        & & & & & & \\
        \midrule
    
        \rowcolor{gray!10}
        DiT-XL/2~\cite{dit}
        & 28 & -- & 675M
        & 2.27 & 278.24 & 0.83 & 0.57 \\
    
        $+$ TinyFusion~\cite{tinyfusion}
        & 14 $\Rightarrow$ 14 & 20
        & 675M $\rightarrow$ 340M
        & 3.73 & 207.27 & 0.81 & 0.54 \\
    
        \textbf{+ TinyLoop~(Ours)}
        & \textbf{14 $\Rightarrow$ 29} & 20
        & \textbf{675M $\rightarrow$ 340M}
        & \textbf{2.76} & \textbf{229.66}
        & \textbf{0.82} & \textbf{0.56} \\
    
        \midrule
        \rowcolor{gray!10}
        JiT-L/16~\cite{jit}
        & 24 & -- & 459M
        & 2.36 & 298.50 & 0.80 & 0.59 \\
    
        $+$ TinyFusion~\cite{tinyfusion}
        & 12 $\Rightarrow$ 12 & 20
        & 459M $\rightarrow$ 232M
        & 5.84 & 189.87 & 0.73 & 0.56 \\
    
        \textbf{+ TinyLoop~(Ours)}
        & \textbf{12 $\Rightarrow$ 26} & 20
        & \textbf{459M $\rightarrow$ 232M}
        & \textbf{5.10} & \textbf{203.14}
        & \textbf{0.74} & \textbf{0.57} \\
    
        \midrule
        \rowcolor{gray!10}
        JiT-H/16~\cite{jit}
        & 32 & -- & 953M
        & 1.86 & 303.40 & 0.78 & 0.62 \\
    
        $+$ TinyFusion~\cite{tinyfusion}
        & 16 $\Rightarrow$ 16 & 20
        & 953M $\rightarrow$ 481M
        & 3.65 & 227.59 & 0.73 & 0.61 \\
    
        \textbf{+ TinyLoop~(Ours)}
        & \textbf{16 $\Rightarrow$ 33} & 20
        & \textbf{953M $\rightarrow$ 481M}
        & \textbf{3.01} & \textbf{242.00}
        & \textbf{0.74} & \textbf{0.64} \\
    
        \bottomrule
    }
    \sbox0{\begin{tabular}{@{}llllcccc@{}}\TinyLoopMainTableBody\end{tabular}}
    \setlength{\tabcolsep}{\dimexpr\tabcolsep+(\textwidth-\wd0)/14\relax}
    \begin{tabular}{@{}llllcccc@{}}
        \TinyLoopMainTableBody
    \end{tabular}
\end{table*}

To mitigate the representational mismatch introduced by pruning and repeated execution, we further distill knowledge from the frozen dense teacher.
We employ output-level supervision to align their predictions and group-end feature supervision to recover transformations associated with pruned blocks.
Specifically, for each pruning group $\mathcal G_j$, let $i_j\in\mathcal G_j$ denote the retained block and $b_j=\max\mathcal G_j$ the corresponding teacher endpoint. 
We align the student representation $H_j^S=h_{i_j}^{(\widehat K_{i_j})}$, obtained after all loop executions, with the teacher representation $H_{b_j}^T$ at the group endpoint.
This alignment encourages each retained block to approximate the aggregate transformation of its corresponding pruning group. 

Let $\widehat{\mathbf v}^S$ and
$\widehat{\mathbf v}^T$ denote the student and teacher predictions, respectively.
The distillation losses are defined as
\begin{equation}
\label{eq:kd}
    \begin{aligned}
        \mathcal L_{\mathrm{out}}
        &=\mathbb E\left[
        \left\|\widehat{\mathbf v}^{S}-
        \operatorname{sg}(\widehat{\mathbf v}^{T})\right\|_2^2
        \right],\\
        \mathcal L_{\mathrm{feat}}
        &=\mathbb E\left[
        \frac{1}{N}\sum_{j=1}^{N}
        \left\|H_j^{S}-
        \operatorname{sg}(H_{b_j}^{T})\right\|_2^2
        \right].
    \end{aligned}
\end{equation}
The final recovery objective combines the ground-truth generation loss with both distillation terms:
\begin{equation}
\label{eq:recovery_objective}
    \mathcal L_{\mathrm{rec}}
    =
    \mathcal L_{\mathrm{GT}}
    +\lambda_{\mathrm{out}}\mathcal L_{\mathrm{out}}
    +\lambda_{\mathrm{feat}}\mathcal L_{\mathrm{feat}},
\end{equation}
where $\lambda_{\mathrm{out}}$ and $\lambda_{\mathrm{feat}}$ control the contributions of output and feature distillation, respectively.

\section{Experiments}
\label{sec:exp}

\begin{table*}[t]
    \centering
    \caption{
    Comparison of model efficiency and text-to-image generation quality on Qwen-Image at $1328\times1328$ resolution.
    }
    \vspace{-1em}
    \label{tab:qwenimage_exp}
    \setlength{\tabcolsep}{4.5pt}
    \renewcommand{\arraystretch}{1.15}

    \begin{tabular}{@{}lll|ccccccc@{}}
        \toprule
        \multirow{2}{*}{Method}
        & \multirow{2}{*}{\shortstack[l]{Unique blocks\\$\Rightarrow$ block exec.}}
        & \multirow{2}{*}{\shortstack{Params.}}
        & \multirow{2}{*}{DPG~\cite{dpg}$\uparrow$}
        & \multirow{2}{*}{GenEval~\cite{geneval}$\uparrow$}
        & \multicolumn{2}{c}{OneIG~\cite{oneig}$\uparrow$}
        & \multicolumn{3}{c}{T2I-CompBench~\cite{compbench}$\uparrow$} \\
        \cmidrule(lr){6-7}
        \cmidrule(l){8-10}
        & & & & 
        & EN & ZH
        & B-VQA & UniDet & S-CoT \\
        \midrule

        \rowcolor{gray!10} Qwen-Image~\cite{qwenimage}
        & 60 & 20B & 88.9 & 0.870 & 0.539 & 0.548 & 0.709 & 0.532 & 82.47 \\

        + TinyFusion~\cite{tinyfusion}
        & 30 $\Rightarrow$ 30 & 20B $\rightarrow$ 10B & 84.3 & 0.663 & 0.330 & 0.369 & 0.643 & 0.444 & 77.92 \\
        
        \textbf{+ TinyLoop~(Ours)}
        & \textbf{30 $\Rightarrow$ 59} & \textbf{20B $\rightarrow$ 10B} & \textbf{86.3} & \textbf{0.739} & \textbf{0.366} & \textbf{0.385} & \textbf{0.680} & \textbf{0.474} & \textbf{78.77} \\

        \bottomrule
    \end{tabular}
    \vspace{-1em}
\end{table*}

\begin{figure*}[t]
    \centering
    \begingroup
    \setlength{\tabcolsep}{1pt}
    \renewcommand{\arraystretch}{1.0}

    \newlength{\qualImgWidth}
    \setlength{\qualImgWidth}{%
        \dimexpr(\textwidth-8\tabcolsep-1pt)/6\relax
    }

    \newcommand{\showprompt}[2]{%
        \multicolumn{3}{@{}c@{}}{%
            \parbox[t]{%
                \dimexpr3\qualImgWidth+4\tabcolsep\relax
            }{%
                \raggedright
                \footnotesize
                \textbf{#1} \textit{#2}%
            }%
        }%
    }

    \newcommand{\methodlabels}{%
        \scriptsize\textbf{Qwen-Image~\cite{qwenimage}} &
        \scriptsize\textbf{+TinyFusion~\cite{tinyfusion}} &
        \scriptsize\textbf{+TinyLoop (Ours)} &
        \scriptsize\textbf{Qwen-Image~\cite{qwenimage}} &
        \scriptsize\textbf{+TinyFusion~\cite{tinyfusion}} &
        \scriptsize\textbf{+TinyLoop (Ours)}%
    }

    \begin{tabular}{@{}ccc@{\hspace{1pt}}ccc@{}}

        \showprompt{Prompt 1:}{%
            A layered paper-cut illustration of a white deer
            beside a stream in a deep green forest, featuring
            overlapping trees, crisp edges, subtle shadows,
            and a golden sun.
        }
        &
        \showprompt{Prompt 2:}{%
            A realistic street photograph of a neighborhood
            cafe with a dark green sign reading exactly
            ``MORNING BREW'' in cream capital letters,
            a bicycle, potted plants, and warm morning sunlight.
        }
        \\[4pt]

        \includegraphics[width=\qualImgWidth]{%
            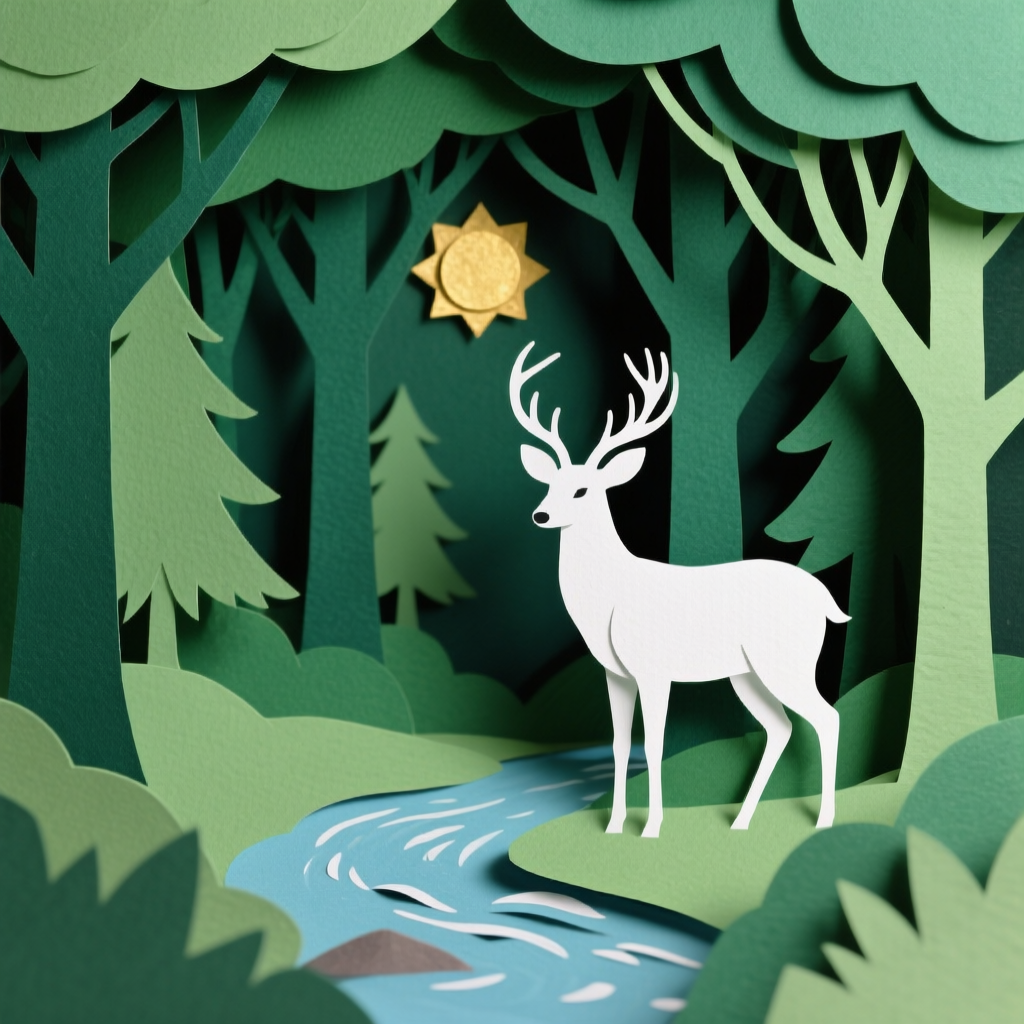
        }
        &
        \includegraphics[width=\qualImgWidth]{%
            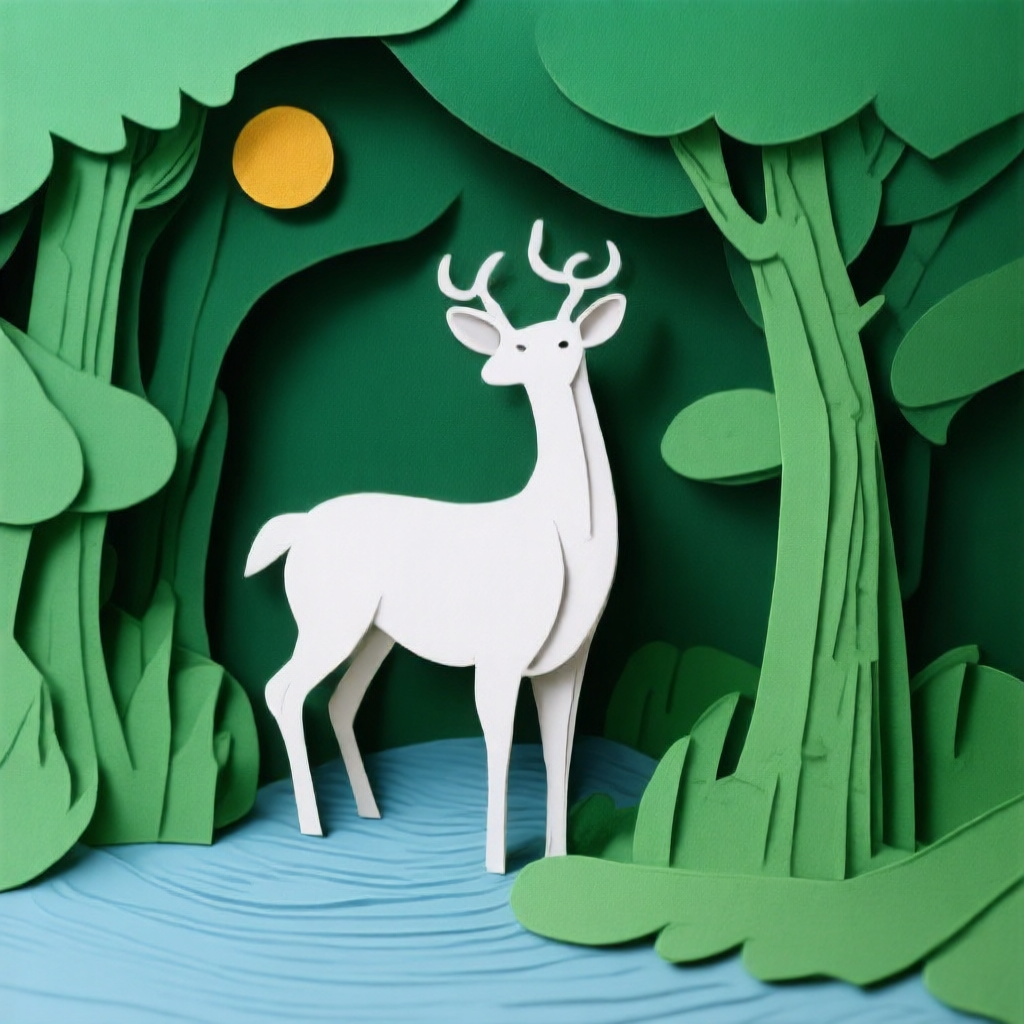
        }
        &
        \includegraphics[width=\qualImgWidth]{%
            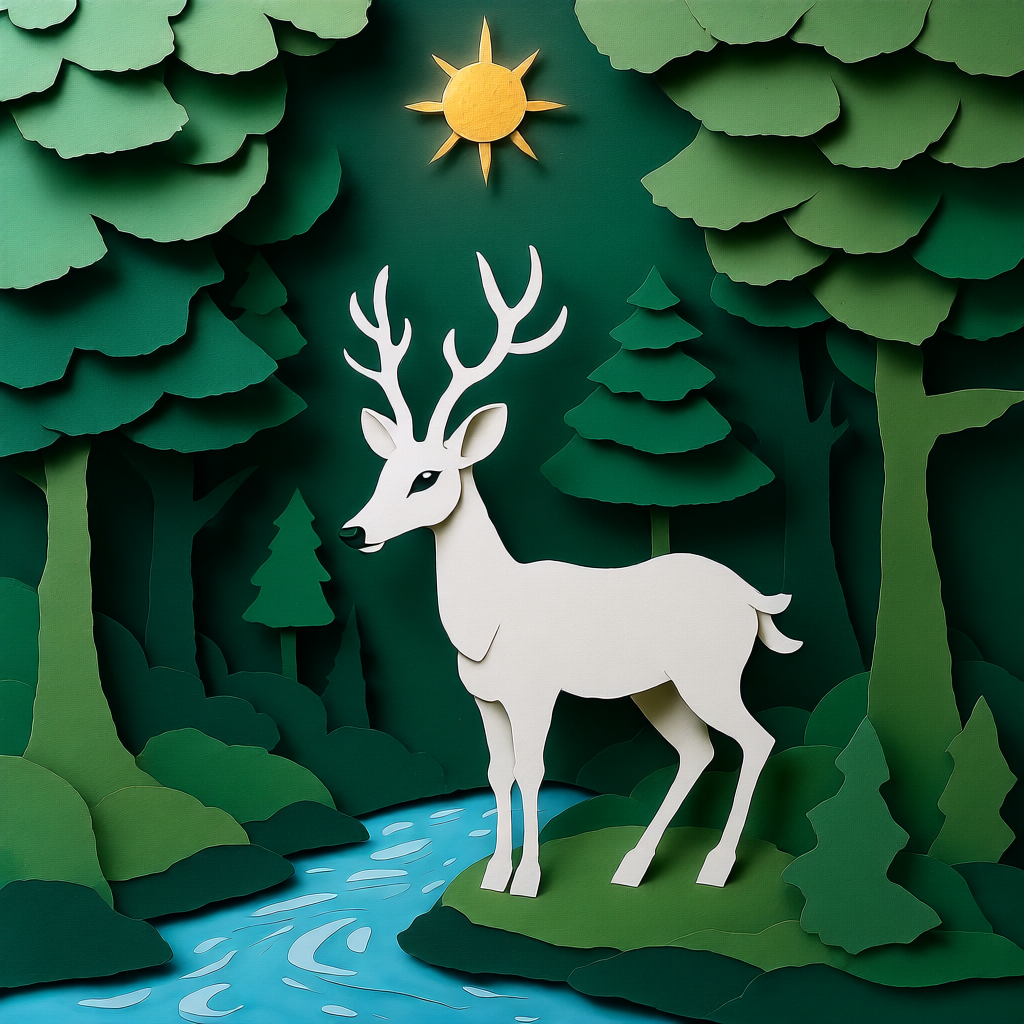
        }
        &
        \includegraphics[width=\qualImgWidth]{%
            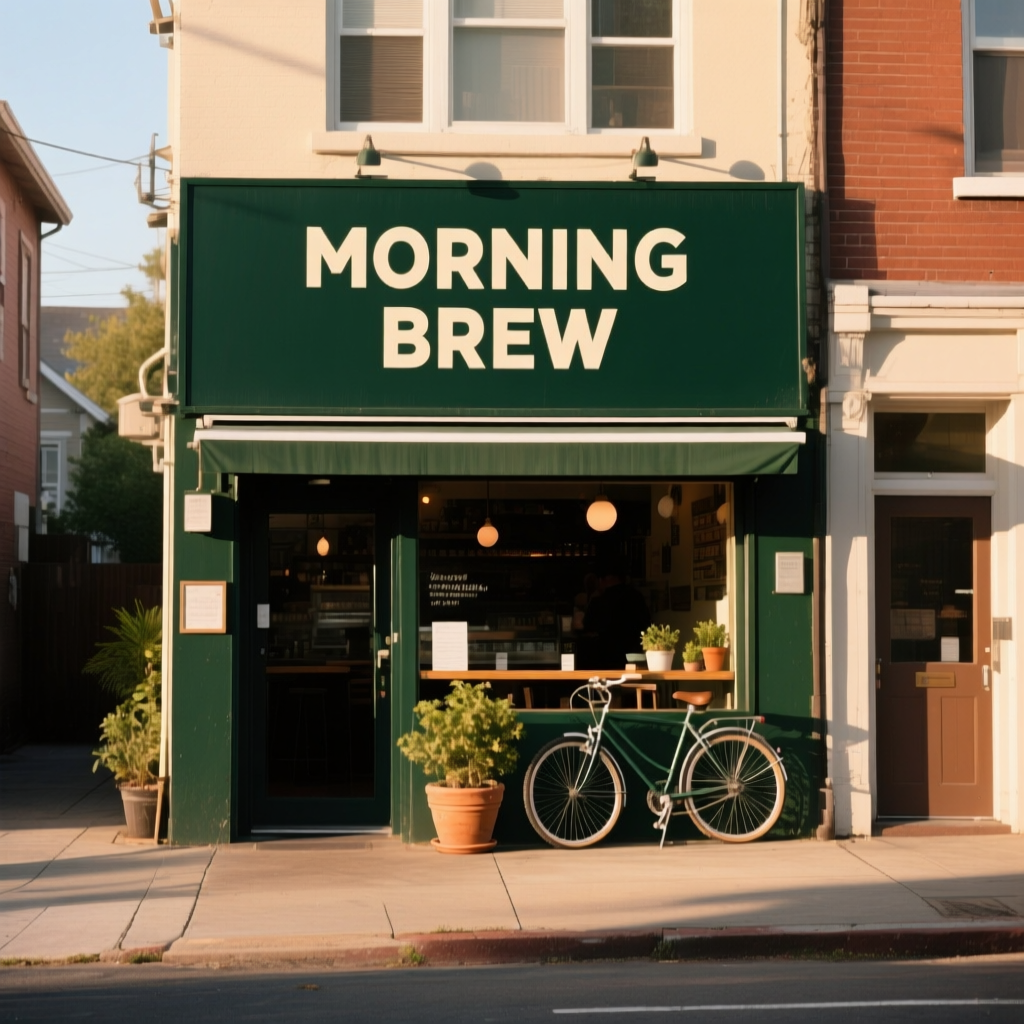
        }
        &
        \includegraphics[width=\qualImgWidth]{%
            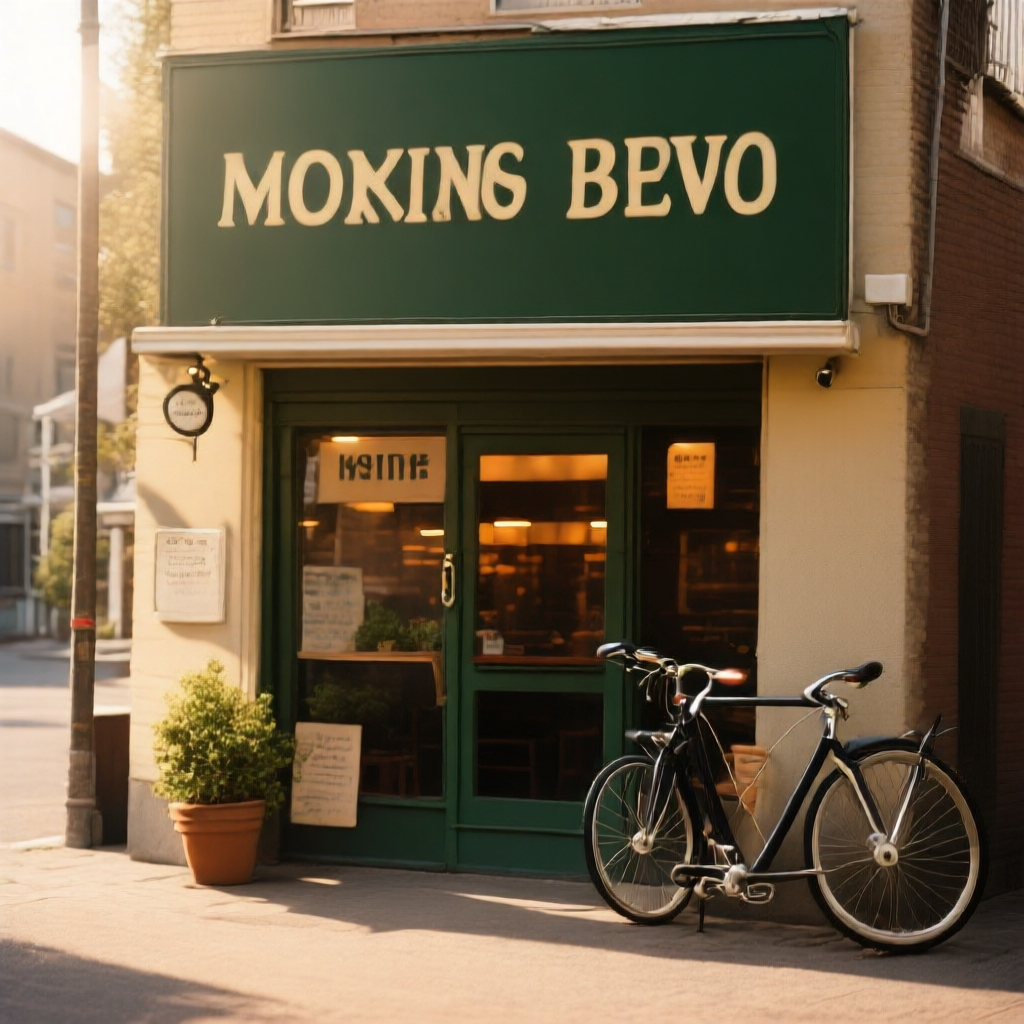
        }
        &
        \includegraphics[width=\qualImgWidth]{%
            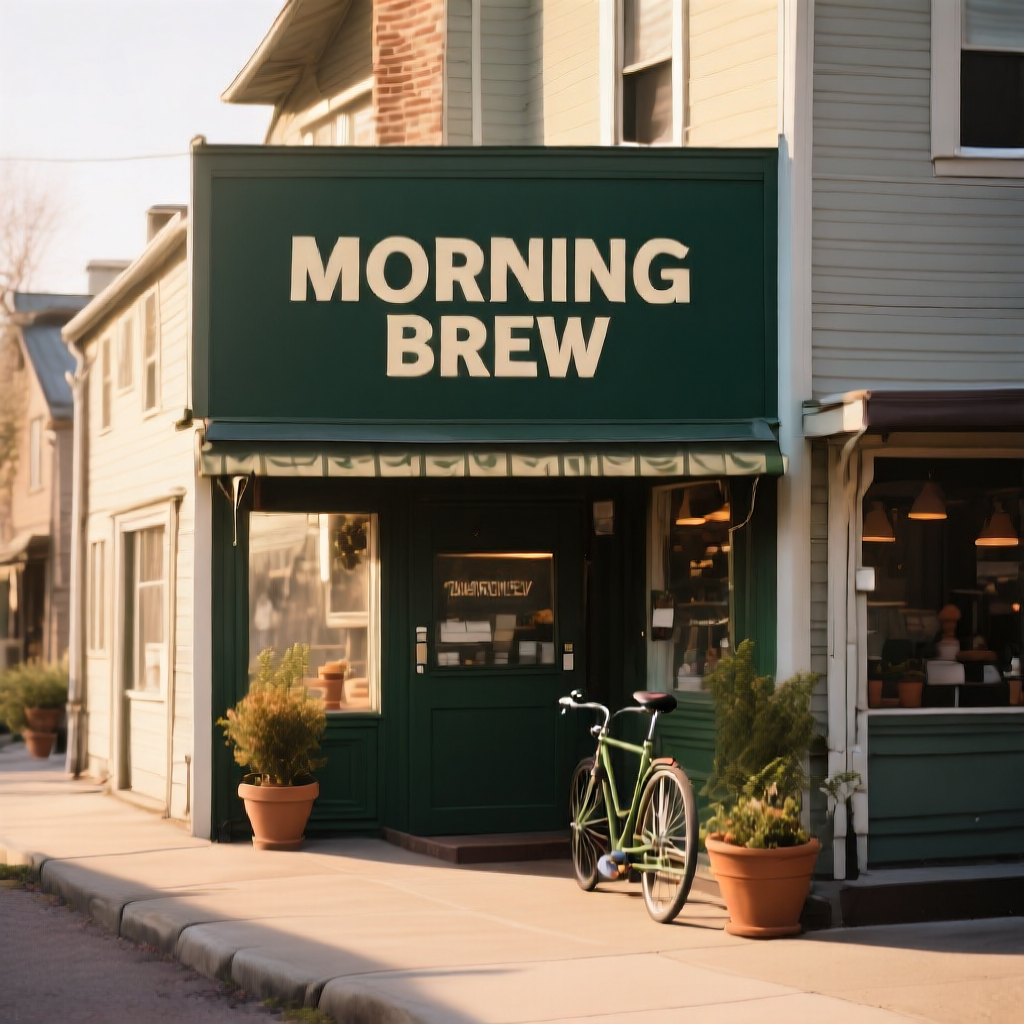
        }
        \\[1pt]

        \showprompt{Prompt 3:}{%
            A Japanese mountain temple framed by red maple
            leaves, with stone steps leading to an ornate
            wooden gate, glowing lanterns, and soft morning
            mist. Atmospheric travel photography.
        }
        &
        \showprompt{Prompt 4:}{%
            A wildlife photograph of exactly two small blue
            birds perched on opposite sides of a woven nest
            containing exactly three pale eggs. All birds
            and eggs are clearly visible, with soft natural
            light and a blurred forest background.
        }
        \\[4pt]

        \includegraphics[width=\qualImgWidth]{%
            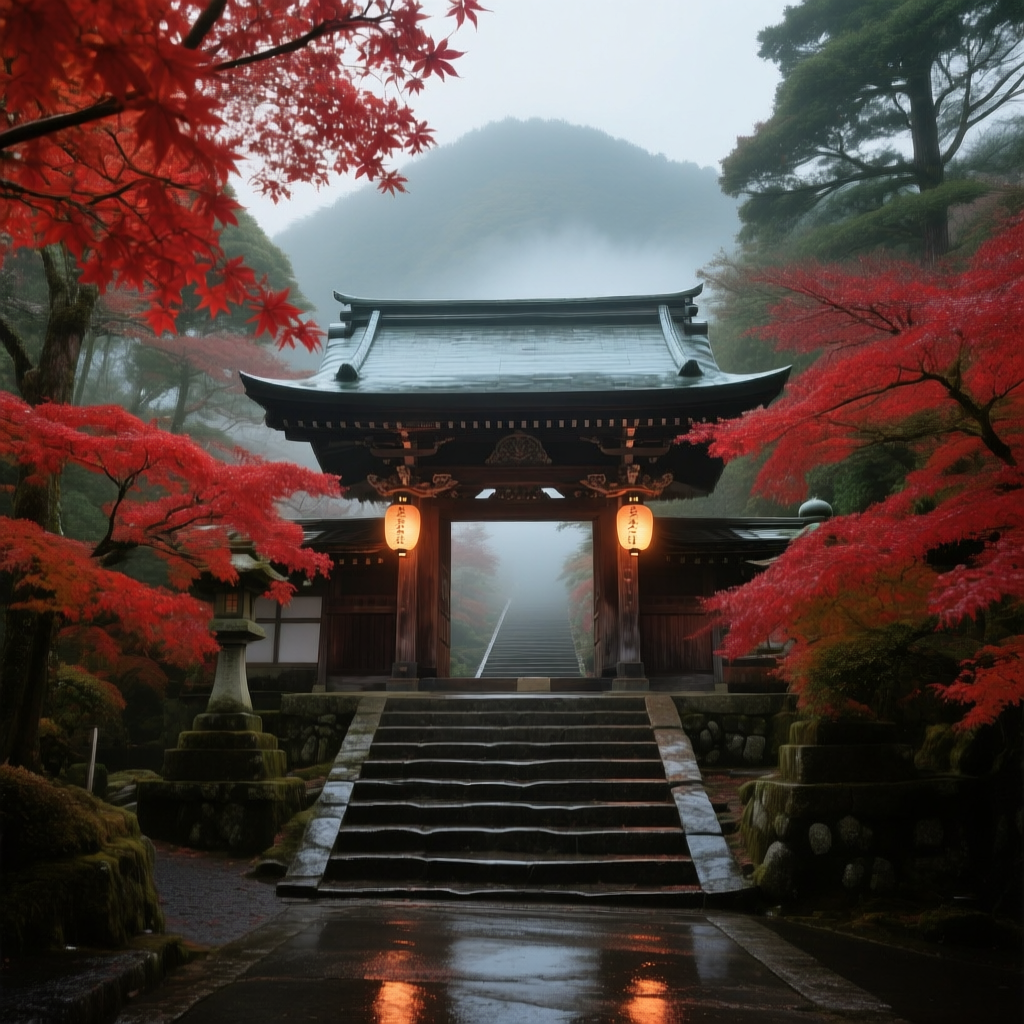
        }
        &
        \includegraphics[width=\qualImgWidth]{%
            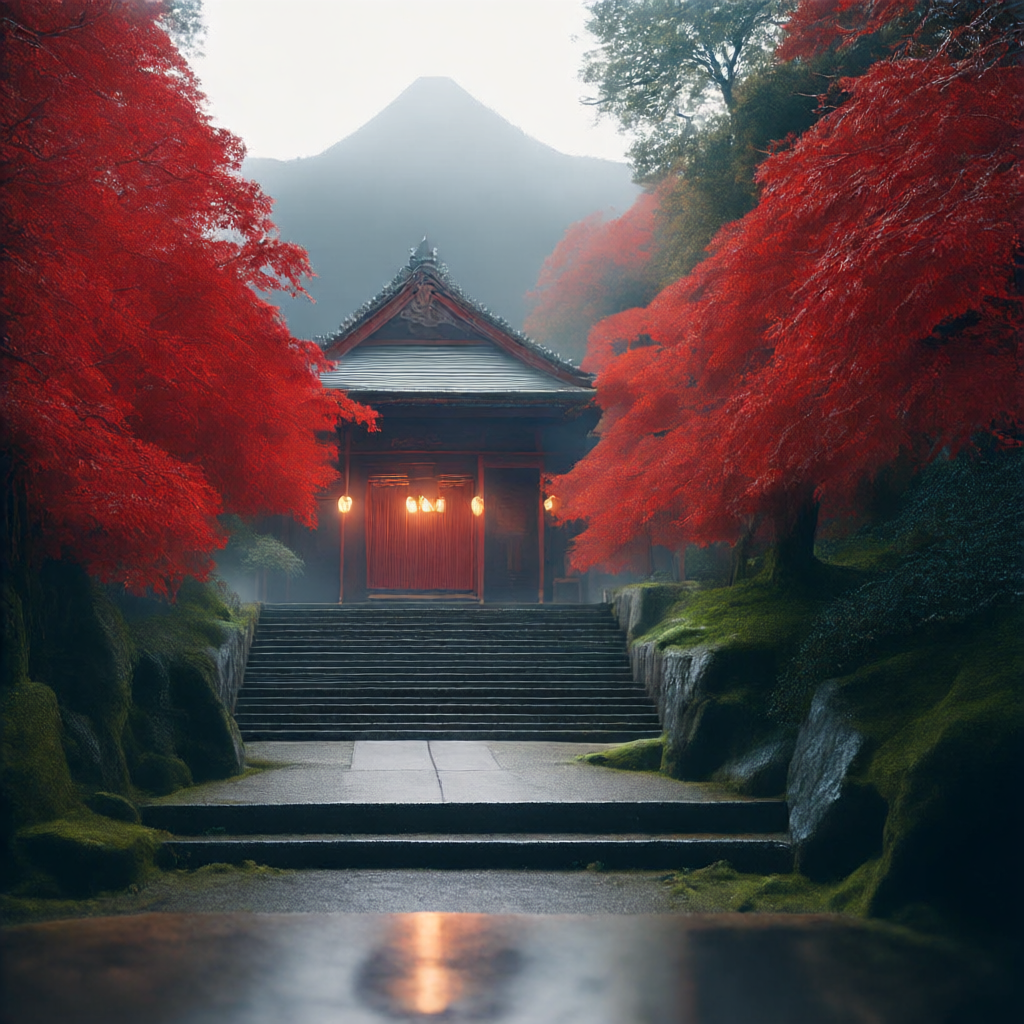
        }
        &
        \includegraphics[width=\qualImgWidth]{%
            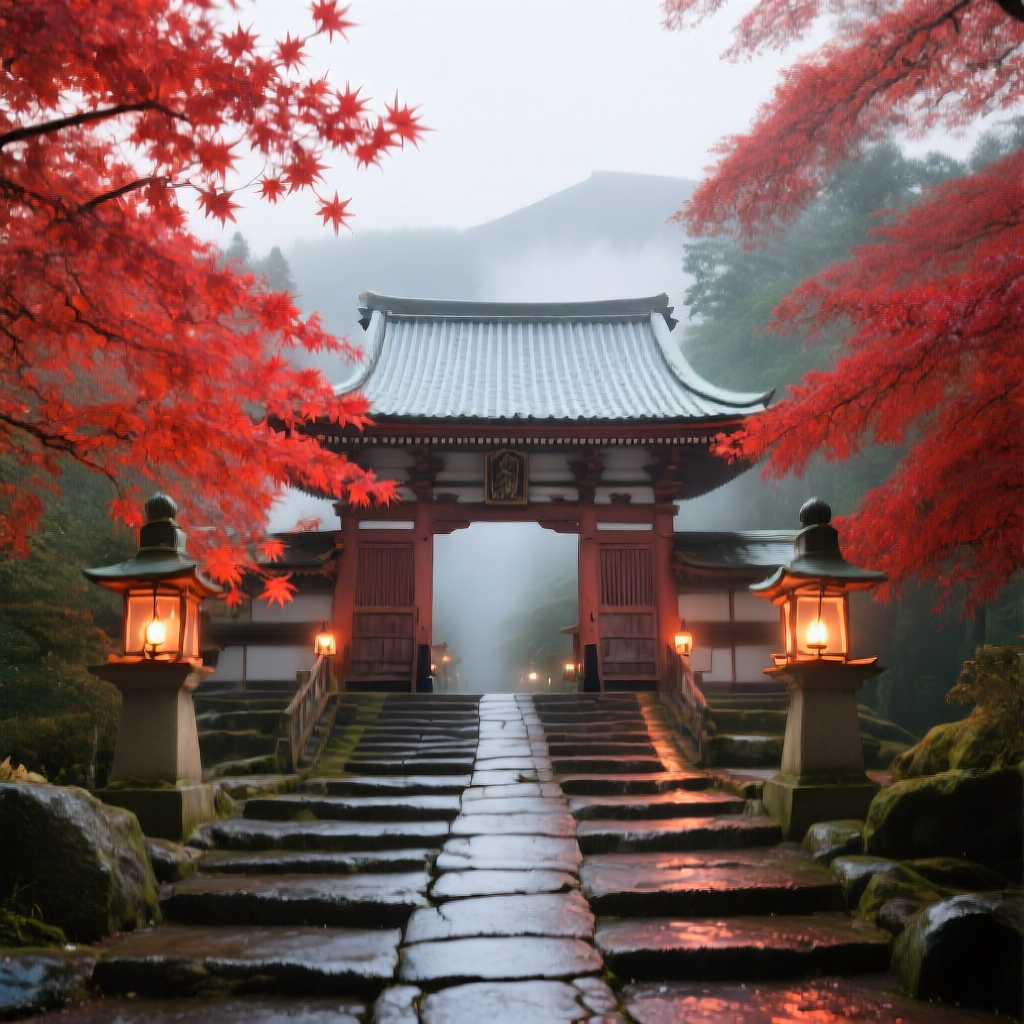
        }
        &
        \includegraphics[width=\qualImgWidth]{%
            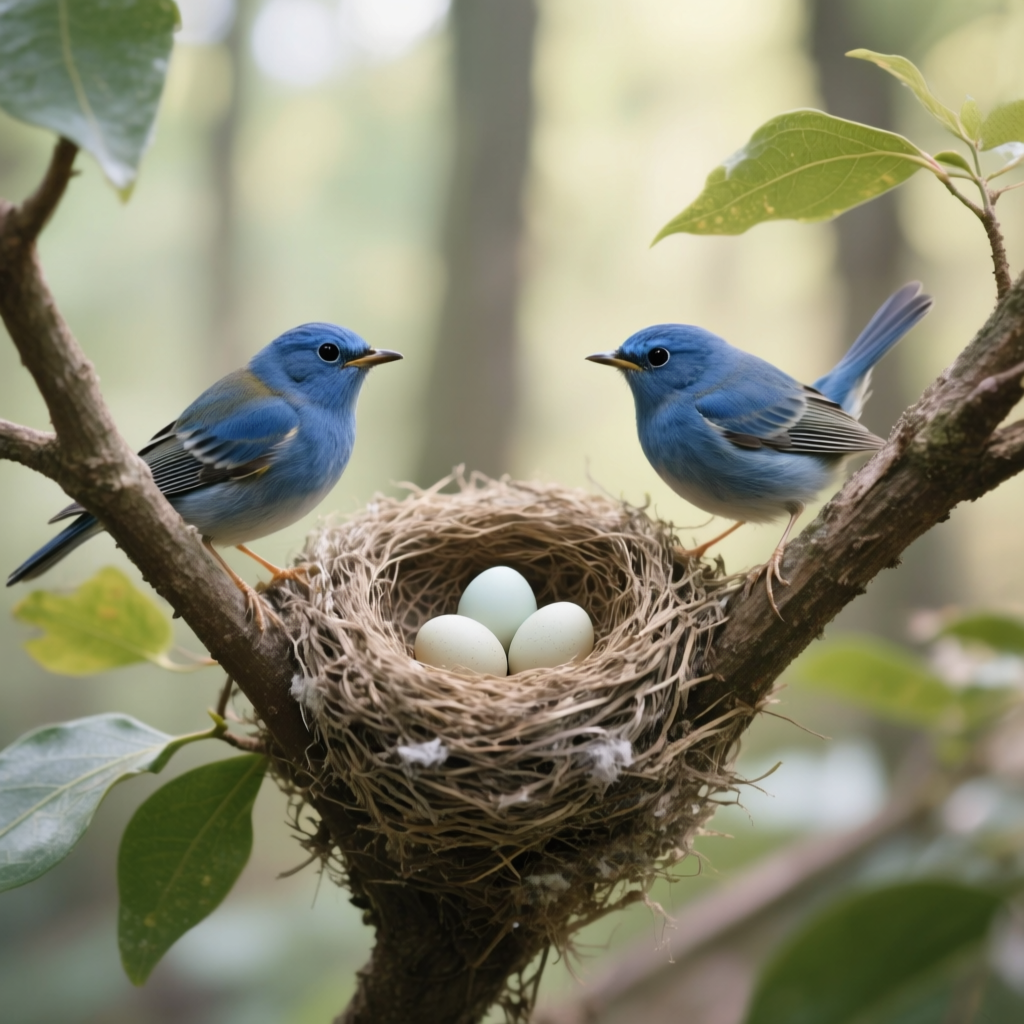
        }
        &
        \includegraphics[width=\qualImgWidth]{%
            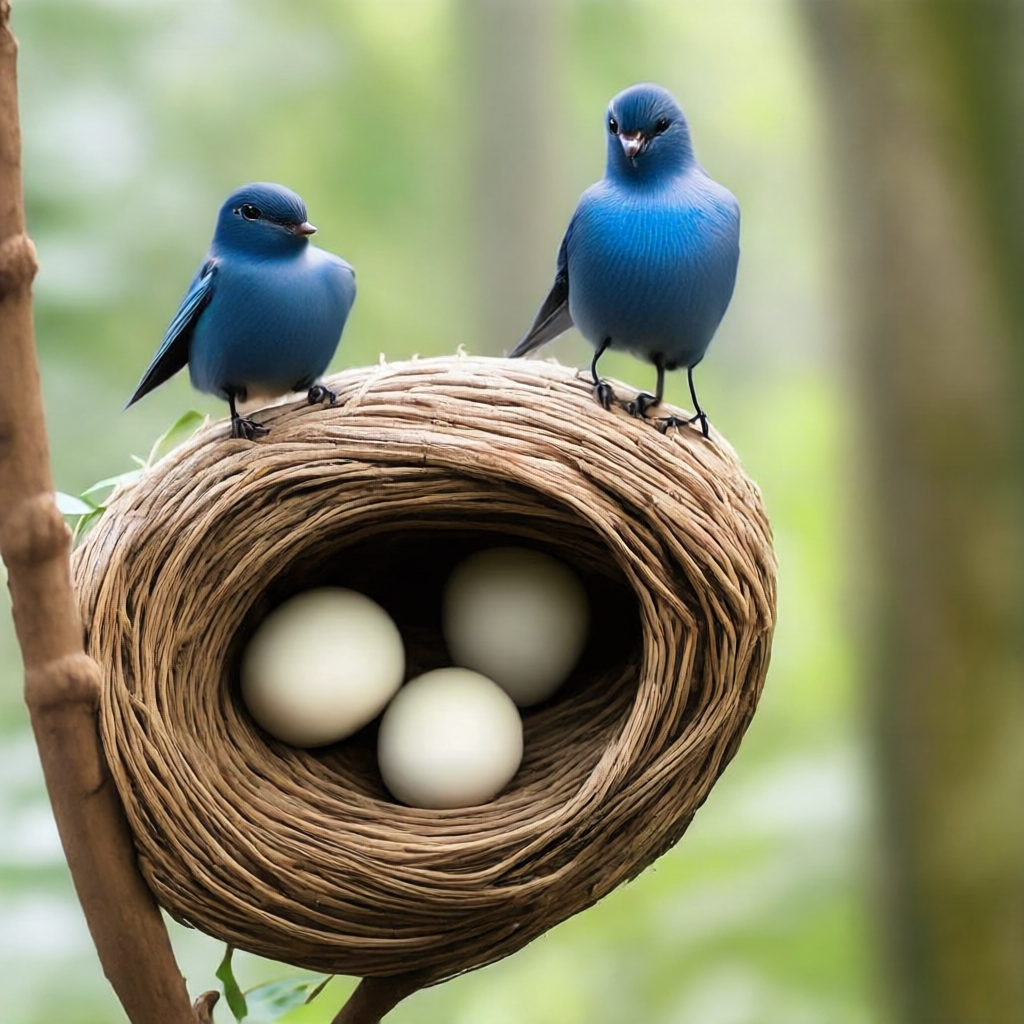
        }
        &
        \includegraphics[width=\qualImgWidth]{%
            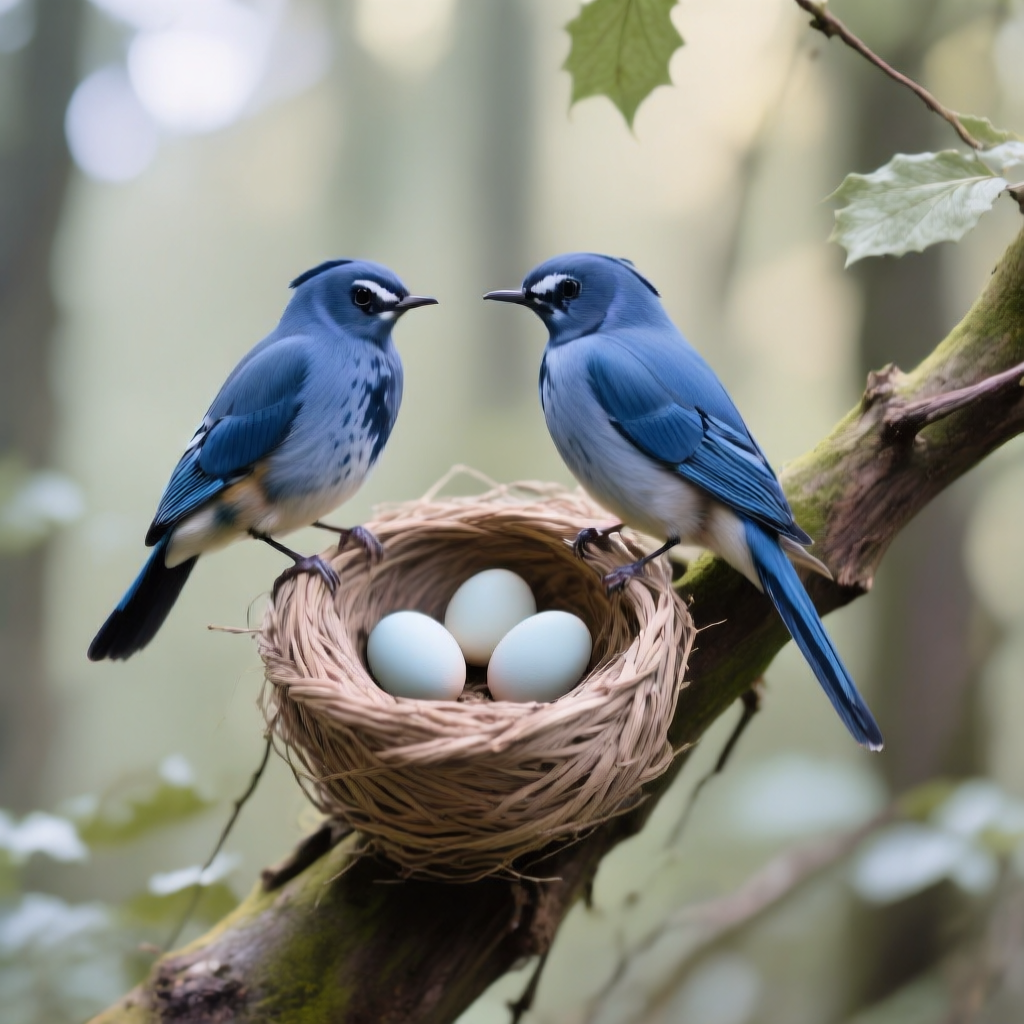
        }
        \\[1pt]

        \methodlabels

    \end{tabular}

    \endgroup

    \caption{%
        \textbf{Qualitative comparison on Qwen-Image.}
        We compare the original Qwen-Image, TinyFusion, and TinyLoop (ours) under identical text prompts, covering artistic rendering, text rendering, complex scenes, and object counting.
    }
    \label{fig:qwenimage_qualitative}
\end{figure*}

We evaluate TinyLoop on DiT-XL/2~\cite{dit} and JiT-L/16 and JiT-H/16~\cite{jit} for class-conditional generation on ImageNet~\cite{imagenet} at $256\times256$ resolution.
We further evaluate its scalability on the 20B Qwen-Image~\cite{qwenimage} for text-to-image generation.
For all backbones, we perform LoRA-based pruned layer selection and loop allocation, followed by full-parameter recovery training.
For DiT and JiT, each search stage is trained for one epoch, followed by 20 epochs of recovery training.
For Qwen-Image, we construct a training set of 100K caption--image pairs, with images generated by the original Qwen-Image model.
Each search stage is trained for 1.5K iterations, followed by 10K iterations of full-parameter fine-tuning.

At inference, DiT uses 250-step DDPM ancestral sampling with a classifier-free guidance (CFG)~\cite{cfg} scale of $1.5$.
JiT uses 50-step Heun sampling, with CFG scales of $2.4$ and $2.2$ for JiT-L/16 and JiT-H/16, respectively.
Qwen-Image uses 40-step Euler sampling with its original flow-matching scheduler and a CFG scale of $4.0$ at $1328\times1328$ resolution.
On ImageNet, we report Fr\'echet Inception Distance (FID), Inception Score (IS), Precision, and Recall over 50K generated images.
For text-to-image generation, we assess prompt following, compositionality, and image quality using DPG~\cite{dpg}, GenEval~\cite{geneval}, OneIG~\cite{oneig}, and T2I-CompBench~\cite{compbench}.
All experiments use up to eight NVIDIA H100 GPUs, with further details provided in the supplementary material.

\subsection{Quantitative Results}
\noindent\textbf{DiT and JiT.}
TinyLoop consistently improves generation quality over TinyFusion~\cite{tinyfusion} at identical parameter budgets for both latent-space DiT and pixel-space JiT.
As shown in Table~\ref{tab:main_comparison}, TinyLoop retains approximately half of the original parameters across all three backbones while achieving lower FID than TinyFusion.
On DiT-XL/2, TinyLoop reduces FID from 3.73 to 2.76, a 26.0\% reduction, and increases IS from 207.27 to 229.66 with the same 340M parameters.
The improvement also holds for pixel-space generation: FID decreases from 5.84 to 5.10 on JiT-L/16 and from 3.65 to 3.01 on JiT-H/16, accompanied by higher IS, precision, and recall.
These gains involve additional computation through shared weights; for example, JiT-L/16 executes its 12 retained blocks 26 times per denoiser forward pass, compared with 12 executions in TinyFusion.
Together, these results support block reuse as an effective strategy for mitigating pruning-induced quality degradation, improving the parameter--quality trade-off without introducing additional Transformer-block parameters.

\noindent\textbf{Qwen-Image.}
We further evaluate TinyLoop on large-scale text-to-image generation using Qwen-Image
at $1328\times1328$ resolution.
As shown in Table~\ref{tab:qwenimage_exp}, both TinyLoop and TinyFusion reduce the model size from 20B to 10B parameters, while TinyLoop consistently outperforms TinyFusion across all seven quality metrics.
Specifically, TinyLoop improves DPG from 84.3 to 86.3 and GenEval from 0.663 to 0.739, while increasing OneIG scores from 0.330 to 0.366 for English and from 0.369 to 0.385 for Chinese.
These improvements are achieved by reusing 30 retained blocks for 59 executions per denoiser forward pass, maintaining an execution depth close to the original model's 60 blocks, compared with only 30 executions in TinyFusion.
These results show that the quality gains over TinyFusion persist beyond class-conditional generation, supporting the applicability of block reuse to a larger text-to-image model.
Overall, TinyLoop offers a more favorable quality--parameter trade-off than pruning alone, demonstrating the effectiveness of block reuse.

\subsection{Qualitative Results}

Fig.~\ref{fig:qwenimage_qualitative} presents qualitative comparisons among the original Qwen-Image, TinyFusion~\cite{tinyfusion}, and our TinyLoop on text-to-image generation.
Compared with TinyFusion, TinyLoop better preserves fine-grained visual details and follows the input prompts more faithfully under the same parameter budget.
In particular, TinyLoop produces more coherent layered paper-cut structures in the deer example and accurately renders the specified text in the caf\'e example, whereas TinyFusion exhibits noticeable text rendering errors.
These observations complement our quantitative findings and suggest that reusing retained blocks can partially mitigate the degradation in visual structure and text fidelity introduced by depth pruning.

\subsection{Ablation Study}
\label{sec:ablation}
\begin{table}[t]
    \centering
    \caption{Ablation of loop allocation, loop conditioning, and the decoupled search strategy on ImageNet-256.}
    \vspace{-1em}
    \label{tab:ablation}
    \setlength{\tabcolsep}{2.5pt}
    \renewcommand{\arraystretch}{1.12}
    \footnotesize
    \resizebox{\columnwidth}{!}{%
    \begin{tabular}{@{}lcccc@{}}
        \toprule
        \textbf{Method}
        & \shortstack{FID-50K$\downarrow$}
        & \shortstack{IS$\uparrow$}
        & \shortstack{Prec.$\uparrow$}
        & \shortstack{Rec.$\uparrow$} \\
        \midrule
        w/o Looping Search %
        & 3.45 & 212.63 & 0.84 & 0.51 \\
        w/o loop conditioning
        & 3.33 & 219.56 & 0.82 & 0.53 \\
        w/o decoupled prune \& loop search %
        & 3.30 & 206.20 & 0.81 & 0.54 \\
        \midrule
        \rowcolor{blue!10}
        \textbf{Ours}
        & \textbf{2.76} & \textbf{229.66} & 0.82 & \textbf{0.56} \\
        \bottomrule
    \end{tabular}%
    }
\end{table}

We conduct ablation studies on ImageNet-256 to evaluate the effectiveness of the key components in our framework.
The results are summarized in Table~\ref{tab:ablation}.

\begin{figure}[t]
    \centering
    \includegraphics[width=\columnwidth]{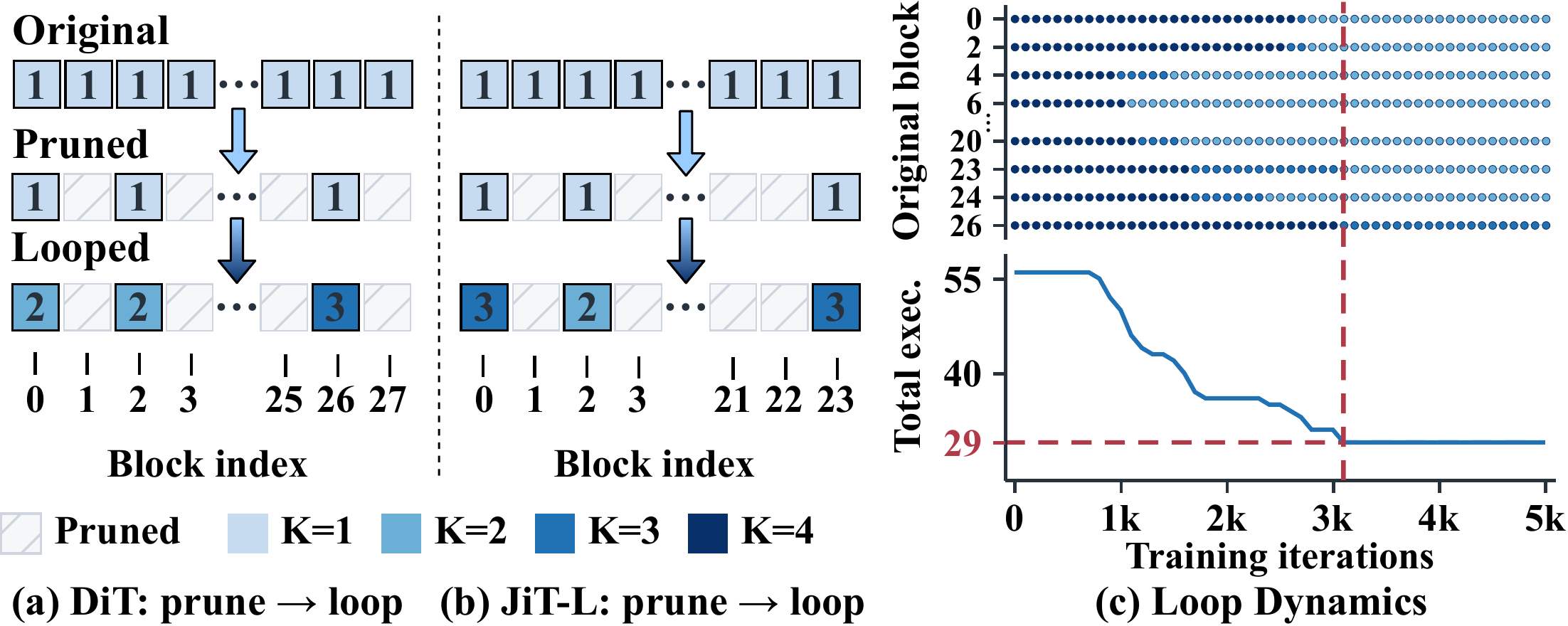}
    \vspace{-1em}
    \caption{\textbf{Learned block structures and loop-allocation dynamics.}
     (a,b) Original, pruned, and looped structures of DiT and JiT-L. 
    (c) Evolution of selected per-block execution counts (top) and total executions (bottom) in DiT-XL.
    }
    \vspace{-1em}
    \label{fig:structure}
\end{figure}

\noindent\textbf{Architecture search.}
We investigate the effectiveness of learnable loop allocation and the proposed decoupled search strategy. 
Fig.~\ref{fig:structure}(a,b) illustrates the learned architectures of DiT-XL/2 and JiT-L/16.
Depth pruning reduces their unique blocks from 28 to 14 and from 24 to 12, respectively, while learned loop allocation increases the corresponding block executions to 29 and 26 through weight sharing.
The resulting architectures exhibit non-uniform execution counts across retained blocks.
Fig.~\ref{fig:structure}(c) further shows that the per-block execution counts evolve during search, with the total number of executions stabilizing at 29.

To evaluate the benefit of learned allocation, we compare against a manually designed configuration with the same 14 retained blocks and 29 total executions on DiT-XL/2.
The manual configuration executes five intermediate blocks four times each, while executing the remaining blocks once.
In contrast, our learned allocation executes 13 blocks twice and one block three times.
Despite the identical number of retained blocks and block executions, manual allocation increases FID from 2.76 to 3.45, demonstrating the importance of learning how to distribute computation across blocks.
Furthermore, jointly searching for pruning and looping configurations degrades FID to 3.30, highlighting the benefit of decoupling pruning from loop allocation.

\noindent\textbf{Loop conditioning.}
We examine the effect of loop-index conditioning during recovery training.
Removing loop conditioning increases FID from 2.76 to 3.33 and reduces IS from 229.66 to 219.56.
This suggests that explicitly distinguishing different executions of a shared block facilitates effective feature refinement through repeated computation.

\begin{table}[t]
    \centering
    \caption{Ablation of recovery losses and feature alignment strategies on ImageNet-256.}
    \vspace{-1em}
    \label{tab:loss_ablation}
    \setlength{\tabcolsep}{2.5pt}
    \renewcommand{\arraystretch}{1.12}
    \footnotesize
    \resizebox{\columnwidth}{!}{%
    \begin{tabular}{@{}ccccccc@{}}
        \toprule
        \textbf{GT}
        & \shortstack{\textbf{Output}\\\textbf{Distillation}}
        & \shortstack{\textbf{Feature}\\\textbf{Distillation}}
        & FID-50K$\downarrow$
        & IS$\uparrow$
        & Prec.$\uparrow$
        & Rec.$\uparrow$ \\
        \midrule
        $\checkmark$ &   &
        & \multicolumn{4}{c}{\textit{Diverged}} \\
        $\checkmark$ & $\checkmark$ &  
        & \multicolumn{4}{c}{\textit{Diverged}} \\
            & $\checkmark$ & group-end
        & \multicolumn{4}{c}{\textit{Diverged}} \\
        $\checkmark$ &   & group-end
        & 3.15  & 218.88 & 0.82 & 0.53 \\
        $\checkmark$ & $\checkmark$ & block-index
        & 3.19 & 219.55 & 0.83 & 0.52 \\
        \midrule
        \rowcolor{blue!10}
        $\checkmark$ & $\checkmark$ & group-end
        & \textbf{2.76} & \textbf{229.66}
        & 0.82 & \textbf{0.56} \\
        \bottomrule
    \end{tabular}%
    }
\end{table}

\noindent\textbf{Recovery training objectives.}
Table~\ref{tab:loss_ablation} examines the effects of different recovery objectives and feature alignment strategies.
Removing either the diffusion loss or feature distillation leads to training divergence.
Combining these two losses enables stable recovery, while adding output distillation further reduces FID from 3.15 to 2.76 and improves recall from 0.53 to 0.56.
We also compare our group-end feature alignment with block-index alignment, which matches each retained block to its corresponding teacher block at the original block index, rather than the end of its pruning group.
Our group-end alignment reduces FID from 3.19 to 2.76, demonstrating the benefit of supervising the recovered transformation of each pruning group.

\noindent\textbf{Aggressive Pruning.}
We further evaluate TinyLoop under a more aggressive 1:4 pruning ratio, retaining only 7 of the original 28 DiT blocks.
As shown in Table~\ref{tab:1to4}, TinyLoop reduces FID from 19.25 to 7.96 compared with TinyFusion, a relative improvement of 58.6\%.
These gains are achieved with the same 173M parameters by increasing block executions from 7 to 19 through weight sharing.
The results demonstrate that selective block reuse can substantially mitigate generation quality degradation even under aggressive depth pruning.

\begin{table}[t]
    \centering
    \caption{
        Comparison with TinyFusion under a 1:4 pruning ratio.
    }
    \vspace{-1em}
    \label{tab:1to4}
    \setlength{\tabcolsep}{3pt}
    \renewcommand{\arraystretch}{1.1}
    \resizebox{\columnwidth}{!}{%
    \begin{tabular}{lcccccc}
        \toprule
        \textbf{Method}
        & \shortstack{Unique blocks\\$\Rightarrow$ block exec.}
        & \shortstack{Params\\(M)}
        & \shortstack{FID-50K\\$\downarrow$}
        & \shortstack{IS\\$\uparrow$}
        & \shortstack{Prec.\\$\uparrow$}
        & \shortstack{Rec.\\$\uparrow$} \\
        \midrule
        TinyFusion
        & $7 \Rightarrow 7$ & 173 & 19.25 & 82.21 & 0.63
        & \textbf{0.55} \\
        \textbf{Ours}
        & $7 \Rightarrow 19$ & 173 & \textbf{7.96}
        & \textbf{132.48} & \textbf{0.76} & 0.53 \\
        \bottomrule
    \end{tabular}%
    }
\end{table}

\section{Conclusion}
\label{sec:conclusion}
In this work, we propose TinyLoop, a parameter-efficient compression framework for pretrained DiTs that combines depth pruning with adaptive block reuse.
TinyLoop employs a decoupled architecture search to select retained blocks and learn their execution counts, followed by loop-aware recovery training to restore generation quality.
Extensive experiments on class-conditional and text-to-image generation demonstrate that TinyLoop consistently outperforms pruning-based baselines under identical parameter budgets.
These results highlight the potential of selective block reuse for improving the trade-off between model compactness and generation quality.

\noindent\textbf{Limitations \& Future Work.}
Our current loop allocation operates at the individual-block level, without considering the joint repetition of consecutive blocks, which may restrict the architecture search space.
Moreover, the soft budget regularization encourages computational efficiency but does not strictly guarantee that the discretized architecture satisfies a hard computation constraint.
Future work could explore group-wise loop allocation and constrained architecture search to enable more flexible block reuse with guaranteed computational constraints.

\section*{LLM Usage Statement}
We used OpenAI Codex to assist with language editing, wording refinement, and LaTeX formatting. 
It was also used to generate and refine parts of the implementation, figures, and diagrams. 
All AI-assisted text, code, and visual materials were reviewed and verified by the authors. 
The authors independently validated the experimental results and take full responsibility for the scientific conclusions and the submitted work.

{
    \small
    \bibliographystyle{ieeenat_fullname}
    \bibliography{main}
}

\clearpage
\setcounter{page}{1}
\maketitlesupplementary
 
\section{Implementation Details}
\label{sec:implement}

\begin{table}[t]
  \centering
  \caption{Pretrained backbones. 
  Patch sizes are measured in latent coordinates for DiT and Qwen-Image, and in pixels for JiT.}
  \label{tab:supp_backbones}
  \setlength{\tabcolsep}{3.5pt}
  \begin{tabular}{@{}lrrrrr@{}}
    \toprule
    Backbone & Blocks & Width & Heads & Patch & Params. \\
    \midrule
    DiT-XL/2   & 28 & 1152 & 16 & $2\times2$   & 675M \\
    JiT-L/16   & 24 & 1024 & 16 & $16\times16$ & 459M \\
    JiT-H/16   & 32 & 1280 & 16 & $16\times16$ & 953M \\
    Qwen-Image & 60 & 3072 & 24 & $2\times2$   & 20B \\
    \bottomrule
  \end{tabular}
\end{table}
\begin{table*}[t]
  \centering
  \caption{Optimization settings for TinyLoop. 
  $r/\alpha$ denotes LoRA rank/scaling; LR denotes learning rate.}
  \label{tab:supp_training}
  \setlength{\tabcolsep}{5pt}
  \renewcommand{\arraystretch}{1.05}
  \footnotesize
  \begin{tabular}{@{}lcccc@{}}
    \toprule
    Setting & DiT-XL/2 & JiT-L/16 & JiT-H/16 & Qwen-Image \\
    \midrule
    Retained blocks / total executions & 14 / 29 & 12 / 26 & 16 / 33 & 30 / 59 \\
    GPUs & $4\times$H100 80GB & $4\times$H100 80GB & $4\times$H100 80GB & $8\times$H100 80GB \\
    \midrule
    \multicolumn{5}{l}{\textit{Architecture search: depth pruning}} \\
    Training length & 1 epoch & 1 epoch & 1 epoch & 1500 updates \\
    Global batch size & 128 & 1024 & 1024 & 64 \\
    LoRA $r/\alpha$ & 8 / 16 & 8 / 16 & 8 / 16 & 32 / 64 \\
    LoRA LR & $10^{-4}$ & $10^{-4}$ & $10^{-4}$ & $10^{-4}$ \\
    Architecture LR & $10^{-3}$ & $10^{-3}$ & $10^{-3}$ & $10^{-3}$ \\
    Temperature & $4.0\to0.1$ & $4.0\to0.1$ & $4.0\to0.1$ & $4.0\to0.1$ \\
    Logit multiplier / gate EMA & 100 / 0.999 & 100 / 0.999 & 100 / 0.999 & 100 / 0.999 \\
    \midrule
    \multicolumn{5}{l}{\textit{Architecture search: loop allocation}} \\
    Training length & 1 epoch & 1 epoch & 1 epoch & 1500 updates \\
    Global batch size & 256 & 1024 & 1024 & 64 \\
    LoRA $r/\alpha$ & 8 / 16 & 8 / 16 & 8 / 16 & 32 / 64 \\
    LoRA LR / gate LR & $10^{-4}/10^{-3}$ & $10^{-4}/10^{-3}$ & $10^{-4}/10^{-3}$ & $10^{-4}/10^{-3}$ \\
    $K_{\max}$ & 4 & 4 & 4 & 4 \\
    Hard-Concrete temperature & $2/3$ & $2/3$ & $2/3$ & 1 \\
    Export threshold $\delta$ & 0.5 & 0.5 & 0.5 & 0.5 \\
    Target mean executions & 2 & 2 & 2 & 2 \\
    Budget-loss coefficient & 10 & 10 & 20 & 10 \\
    \midrule
    \multicolumn{5}{l}{\textit{Recovery: fixed architecture, full-parameter training}} \\
    Training length & 20 epochs & 20 epochs & 20 epochs & 10,000 updates \\
    Global batch size & 256 & 1024 & 1024 & 32 \\
    Microbatch / GPU & 64 & 64 & 64 & 4 \\
    LR & $2\times10^{-4}$ & $2\times10^{-4}$ & $2\times10^{-4}$ & $10^{-5}$ \\
    $\lambda_{\mathrm{gen}}$ & 0.1 & 1 & 1 & 1 \\
    $\lambda_{\mathrm{out}}$ & 0.9 & 1 & 5 & 1 \\
    $\lambda_{\mathrm{feat}}$ & $10^{-4}$ & $5\times10^{-5}$ & $5\times10^{-6}$ & $10^{-13}$ \\
    Feature-weight schedule & Cosine ramp & Constant & Constant & Constant \\
    Feature alignment & Group end & Group end & Group end & Group end \\
    Recovery EMA & 0.9999 & 0.9996 & 0.9996 & Disabled \\
    \bottomrule
  \end{tabular}
\end{table*}

\paragraph{Models.}
We evaluate TinyLoop on three families of pretrained generative transformers: DiT, JiT, and Qwen-Image.
For class-conditional generation, we use DiT-XL/2, JiT-L/16, and JiT-H/16 at an image resolution of $256\times256$, as summarized in Table~\ref{tab:supp_backbones}.
DiT operates on $32\times32$ VAE latents with four channels and a spatial compression factor of eight; its $2\times2$ latent patches yield 256 image tokens.
JiT directly processes RGB images using $16\times16$ pixel patches, also yielding 256 image tokens, in addition to its native class-conditioning tokens.
Qwen-Image uses a 60-block multimodal diffusion transformer with image and text streams, a hidden width of 3072, and 24 attention heads.
Its 16-channel VAE latents are packed into $2\times2$ spatial patches, and its text encoder produces 3584-dimensional token embeddings.
We preserve each backbone's native projections, positional representations, and conditioning mechanisms.
Parameter counts refer to the generative transformer and exclude the VAE and text encoder. 
Repeated executions share the same block parameters.

\paragraph{Data and Preprocessing.}
We use the ImageNet-1K training split for class-conditional experiments.
Following the ADM preprocessing procedure, we progressively downsample large images with box filtering, resize the shorter side to 256 with bicubic interpolation, and apply a $256\times256$ center crop.
Pixel values are normalized to $[-1,1]$.
For DiT, we precompute posterior-sampled latents using the pretrained \texttt{sd-vae-ft-ema} encoder and scale them by 0.18215.
For JiT, we decode images on the fly and apply a random horizontal flip with probability 0.5.
For text-to-image generation, we construct a synthetic training set of 100,000 image--prompt pairs using the pretrained Qwen-Image teacher.
For each selected prompt, the teacher generates one image at a resolution of $1328 \times 1328$, using 50 sampling steps and a classifier-free guidance scale of 4.0.
To reduce training overhead, we precompute image latents and text embeddings using the frozen Qwen-Image VAE and text encoder.

\paragraph{Training pipeline.}
TinyLoop consists of two main stages: architecture search and recovery.
Architecture search proceeds sequentially through depth pruning and loop allocation, determining the retained parameter blocks and their execution counts, respectively.
For block pruning, we partition consecutive pretrained blocks into groups of two and select one block per group while preserving their original order.
We jointly optimize architecture logits using straight-through Gumbel--Softmax and LoRA adapters, keeping the pretrained backbone weights frozen.
LoRA is applied to implementation-specific linear projections in attention, feed-forward, and conditioning modules.
We use LoRA rank $r=8$ with scaling $\alpha=16$ for DiT and JiT, and $r=32$ with $\alpha=64$ for Qwen-Image.
The learning rates for LoRA and architecture logits are $10^{-4}$ and $10^{-3}$, respectively.
The Gumbel--Softmax temperature decreases linearly from 4.0 to 0.1, with a fixed logit multiplier of 100.
At the end of depth-pruning search, we select the highest-scoring block in each group based on architecture logits tracked by an exponential moving average (EMA) with decay 0.999.

With the pruning decisions fixed, loop allocation assigns up to $K_{\max}=4$ executions to each retained block using ordered Hard-Concrete continuation gates.
We employ straight-through hard decisions with gradients propagated through the relaxed gates, using stretch endpoints $(-0.1,1.1)$.
All candidate executions are evaluated during search to preserve architecture gradients, while LoRA adapters are updated jointly with the continuation logits.
For deterministic export, we remove sampling noise and threshold the stretched and clipped gate values at $\delta=0.5$ to determine the active execution prefix.
The resulting architectures retain 14, 12, 16, and 30 independent blocks for DiT-XL/2, JiT-L/16, JiT-H/16, and Qwen-Image, respectively, with corresponding total execution counts of 29, 26, 33, and 59.
These counts include the initial execution of each retained block.

For recovery, we initialize the fixed compressed architecture from the corresponding original pretrained weights, discarding search-stage LoRA updates and optimizer states.
We then fine-tune all student transformer parameters using the backbone-specific generation objective and a frozen full-depth teacher.
The teacher and student receive identical noisy inputs, timesteps, and conditioning.
The loss coefficients and training configurations are provided in Table~\ref{tab:supp_training}.
We use AdamW with zero weight decay and \((\beta_1,\beta_2)=(0.9,0.999)\). 
For JiT recovery, we use \((0.9,0.95)\).
Training employs BF16 mixed precision, with gradient norms clipped to 1.0 during recovery.
DiT and JiT use distributed data parallelism, while Qwen-Image employs FSDP2 with activation checkpointing.

\section{Additional Results}
\label{sec:results}

\begin{table}[t]
    \centering
    \caption{
        Comparison with TinyFusion under a 1:3 pruning ratio.
    }
    \label{tab:1to3}
    \setlength{\tabcolsep}{3pt}
    \renewcommand{\arraystretch}{1.1}
    \resizebox{\columnwidth}{!}{%
    \begin{tabular}{lcccccc}
        \toprule
        \textbf{Method}
        & \shortstack{Unique blocks\\$\Rightarrow$ block exec.}
        & \shortstack{Params\\(M)}
        & \shortstack{FID-50K\\$\downarrow$}
        & \shortstack{IS\\$\uparrow$}
        & \shortstack{Prec.\\$\uparrow$}
        & \shortstack{Rec.\\$\uparrow$} \\
        \midrule
        TinyFusion
        & $10 \Rightarrow 10$ & 244 & 10.08 & 121.36 & 0.72 & 0.53 \\
        \textbf{Ours}
        & $10 \Rightarrow 25$ & 244 & \textbf{5.05} & \textbf{168.60} & \textbf{0.80} & \textbf{0.53} \\
        \bottomrule
    \end{tabular}%
    }
\end{table}

\begin{table*}[t]
    \centering
    \caption{Ablation of different loop allocation strategies on ImageNet-256.
    Execution counts are listed in the order of retained teacher block IDs
    $[0,2,4,6,8,10,13,14,16,18,20,23,24,26]$ (zero-based), including the initial execution of each block.
    Block Exec. denotes the total number of block executions per denoising step.}
    \label{tab:loop_allocation}
    \setlength{\tabcolsep}{4pt}
    \renewcommand{\arraystretch}{1.15}
    \begin{tabular}{@{}lcccccc@{}}
        \toprule
        \textbf{Loop Allocation}
        & Per-block Execution Counts
        & \shortstack{Block\\Exec.}
        & FID$\downarrow$
        & IS$\uparrow$
        & Prec.$\uparrow$
        & Rec.$\uparrow$ \\
        \midrule
        Random
        & $[1,3,1,2,1,2,2,1,5,4,2,1,2,2]$
        & 29 & 3.40 & 210.27 & 0.84 & 0.52 \\

        First 5 blocks ($4\times$)
        & $[4,4,4,4,4,1,1,1,1,1,1,1,1,1]$
        & 29 & \multicolumn{4}{c}{\textit{Diverged}} \\

        Middle 5 blocks ($4\times$)
        & $[1,1,1,1,1,4,4,4,4,4,1,1,1,1]$
        & 29 & 3.45 & 212.63 & \textbf{0.84} & 0.51 \\

        Last 5 blocks ($4\times$)
        & $[1,1,1,1,1,1,1,1,1,4,4,4,4,4]$
        & 29 & 4.00 & 192.44 & 0.82 & 0.51 \\

        Uniform ($2\times$)
        & $[2,2,2,2,2,2,2,2,2,2,2,2,2,2]$
        & 28 & 3.33 & 211.94 & 0.83 & 0.53 \\
        \midrule
        \textbf{Learned (Ours)}
        & $[2,2,2,2,2,2,2,2,2,2,2,2,2,3]$
        & 29 & \textbf{2.76} & \textbf{229.66}
        & 0.82 & \textbf{0.56} \\
        \bottomrule
    \end{tabular}%
\end{table*}
\begin{table*}[t]
    \centering
    \caption{
        \textbf{Budget sensitivity of loop allocation.}
        All experiments are conducted on DiT-XL/2 with uniformly initialized gates. 
        The table shows the learned allocation after one epoch of loop-allocation search.
        (a) Varying the target average execution count $\bar K_{\max}$ with $\lambda_{\mathrm{budget}}=10$.
        (b) Varying the budget regularization weight $\lambda_{\mathrm{budget}}$ with $\bar K_{\max}=2$.
        Columns correspond to the indices of retained blocks.
        Each $K_i$ denotes the total number of executions of block $i$, including its initial execution, with darker colors indicating more executions.
    }
    \label{tab:budget_sensitivity}
    \small
    \setlength{\tabcolsep}{4pt}
    \renewcommand{\arraystretch}{1.15}

    \begin{tabular}{cc*{14}{c}}
        \toprule
        \multicolumn{2}{c}{Configuration}
        & \multicolumn{14}{c}{Layer-wise executions $K_i$} \\
        \cmidrule(lr){1-2}
        \cmidrule(lr){3-16}
        $\bar K_{\max}$
        & $\lambda_{\mathrm{budget}}$
        & 0 & 2 & 4 & 6 & 8 & 10 & 13
        & 14 & 16 & 18 & 20 & 23 & 24 & 26 \\
        \midrule

        \multicolumn{16}{l}{
            \textit{
            (a) $\lambda_{\mathrm{budget}}=10$}
        } \\
        \addlinespace[2pt]

        1.0 & 10
        & 1 & 1 & 1 & 1 & 1 & 1 & 1
        & 1 & 1 & 1 & 1 & 1 & 1 & 1 \\

        1.5 & 10
        & 1 & 1 & 1 & 1 & \looptwo & 1 & 1
        & 1 & 1 & \looptwo & 1 & \looptwo & 1 & 1 \\

        2.0 & 10
        & \looptwo & \looptwo & \looptwo & \looptwo & \looptwo & \looptwo & \looptwo
        & \looptwo & \looptwo & \looptwo & \looptwo & \looptwo & \looptwo & \loopthree \\

        2.5 & 10
        & \looptwo & \looptwo & \looptwo & \looptwo & \looptwo & \looptwo & \looptwo
        & \looptwo & \looptwo & \looptwo & \looptwo & \loopthree & \looptwo & \loopthree \\

        3.0 & 10
        & \looptwo & \looptwo & \looptwo & \looptwo & \looptwo & \looptwo & \looptwo
        & \looptwo & \looptwo & \looptwo & \looptwo & \loopthree & \looptwo & \loopthree \\

        \midrule
        \multicolumn{16}{l}{
            \textit{
            (b) $\bar K_{\max}=2$}
        } \\
        \addlinespace[2pt]

        2.0 & 0
        & \loopthree & \looptwo & \looptwo & \looptwo & \loopthree & \looptwo & \looptwo
        & \looptwo & \looptwo & \loopthree & \loopthree & \loopthree & \loopthree & \loopthree \\

        2.0 & 0.1
        & \looptwo & \looptwo & \looptwo & \looptwo & \looptwo & \looptwo & \looptwo
        & \looptwo & \looptwo & \looptwo & \looptwo & \loopthree & \looptwo & \loopthree \\

        2.0 & 1
        & \looptwo & \looptwo & \looptwo & \looptwo & \looptwo & \looptwo & \looptwo
        & \looptwo & \looptwo & \looptwo & \looptwo & \looptwo & \looptwo & \loopthree \\

        2.0 & 10
        & \looptwo & \looptwo & \looptwo & \looptwo & \looptwo & \looptwo & \looptwo
        & \looptwo & \looptwo & \looptwo & \looptwo & \looptwo & \looptwo & \loopthree \\

        2.0 & 100
        & 1 & 1 & \looptwo & \looptwo & \looptwo & \looptwo & \looptwo
        & \looptwo & \looptwo & \looptwo & \looptwo & \looptwo & \looptwo & \looptwo \\

        \bottomrule
    \end{tabular}
\end{table*}
\begin{figure}[t]
    \centering
    \includegraphics[width=\columnwidth]{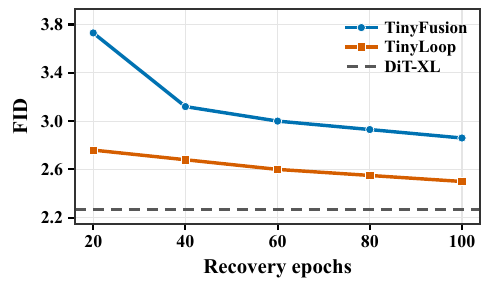}
    \caption{Effect of recovery training on ImageNet $256\times256$.}
    \label{fig:fid_vs_recovery_epochs}
\end{figure}

\paragraph{Effect of Loop Allocation.}
Table~\ref{tab:loop_allocation} compares our learned loop allocation with five alternative strategies under comparable computational budgets.
All strategies operate on the same 14 retained blocks.
For the first-five, middle-five, and last-five strategies, five selected blocks are executed four times, while the remaining blocks are executed once, resulting in 29 total block executions.
Random allocation assigns non-uniform execution counts to the retained blocks, also totaling 29 executions.
Specifically, the retained blocks are assigned execution counts $(1,3,1,2,1,2,2,1,5,4,2,1,2,2)$, respectively.
Uniform allocation executes every retained block twice, resulting in 28 executions.

Our learned allocation achieves the best FID of 2.76 and IS of 229.66, outperforming all alternative allocation strategies. 
Compared with uniform allocation, which achieves the lowest FID among the converged baselines, our method reduces FID from 3.33 to 2.76 and improves IS from 211.94 to 229.66.
These results demonstrate that the allocation of block executions plays a critical role in generation quality. 
In particular, assigning four executions to the first five blocks leads to training divergence, suggesting that excessive repetition of early blocks may destabilize optimization. 
Concentrating additional executions in either the middle or last five blocks also yields a worse FID than uniform allocation, indicating that restricting additional computation to a fixed network region is less effective.
Although uniform allocation provides a competitive baseline by distributing executions across the network, our learned allocation achieves further improvements by adaptively assigning computation to different blocks. 
These findings highlight the importance of learnable, non-uniform execution allocation over predefined looping patterns for improving generation quality under a fixed computational budget.

\paragraph{Aggressive Pruning.}
We further compare TinyLoop with TinyFusion under a more aggressive pruning ratio, as shown in Table~\ref{tab:1to3}. 
Specifically, we partition the first 27 blocks of the 28-block backbone into nine consecutive groups of three and retain one block per group, while preserving the final block as a singleton group.
Both methods retain 10 unique blocks, with approximately 244M parameters.
TinyFusion executes each retained block once, whereas TinyLoop learns a loop allocation that yields 25 block executions through weight sharing.
Under this setting, TinyLoop substantially reduces FID from 10.08 to 5.05 and improves IS from 121.36 to 168.60. 
These results demonstrate that learned block reuse can effectively enhance generative quality and compensate for the representational capacity lost under aggressive pruning, without increasing the number of model parameters.

\paragraph{Budget Sensitivity of Loop Allocation.}
Table~\ref{tab:budget_sensitivity} investigates the sensitivity of learned loop allocation to the target execution budget $\bar K_{\max}$ and the budget regularization weight $\lambda_{\mathrm{budget}}$.

Interestingly, the learned allocations favor moderate loop counts over deeper looping.
Although the search space allows up to four executions per block, none of the configurations selects $K_i=4$ after one epoch, even without budget regularization ($\lambda_{\mathrm{budget}}=0$).
This observation is consistent with the diminishing marginal benefits of additional executions illustrated in Fig.~\ref{fig:loop_difference}(b) of the main paper.
Under a limited execution budget, allocating additional executions to other blocks with higher marginal gains may therefore be more beneficial than repeatedly executing the same block four times.

Moreover, exported architectures do not necessarily satisfy the target execution budget exactly.
For example, with $\bar K_{\max}=2$ and $\lambda_{\mathrm{budget}}=10$, the learned architecture contains 29 block executions, slightly exceeding the target of 28.
This discrepancy arises because the budget constraint is imposed through soft regularization during optimization, whereas the final architecture is obtained through discrete gate decisions.
Consequently, budget regularization encourages compliance but does not guarantee strict satisfaction of the target computational constraint.

The learned allocations also exhibit a tendency toward near-uniform execution under moderate target budgets, with additional executions concentrated in later blocks.
Most retained blocks receive two executions, while additional executions are preferentially assigned to later blocks, particularly those with original indices 23 and 26.
This pattern suggests that the search may favor additional transformations at later network depths.

\paragraph{Effect of recovery duration.}
Figure~\ref{fig:fid_vs_recovery_epochs} compares the FID-50K of TinyFusion and TinyLoop derived from DiT-XL/2 under the same pruning ratio across different recovery durations. 
While both methods benefit from extended recovery training, TinyLoop recovers generation quality substantially faster and consistently achieves lower FID throughout training. 
Notably, TinyLoop with a substantially shorter recovery duration already outperforms TinyFusion trained with the full recovery budget. 
With extended training, TinyLoop further approaches the performance of the unpruned model, 
demonstrating both superior recovery efficiency and generation quality.
\section{Analysis}
\label{sec:analysis}

\begin{figure}[t]
    \centering
    \includegraphics[width=\columnwidth]{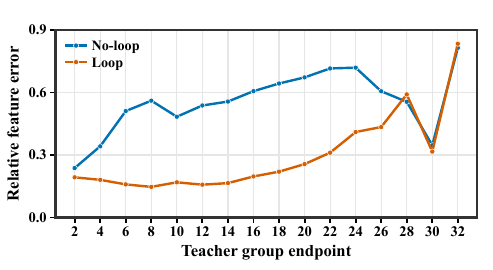}
    \caption{\textbf{Feature alignment on JiT-H/16.}
    Relative feature errors of No-loop and Loop students with respect to the pretrained teacher, measured at the original pruning-group endpoints.
    Errors are averaged over 2,048 images.
    }
    \label{fig:feature_analysis}
\end{figure}

\paragraph{Layer-wise feature alignment.}
To assess intermediate representation recovery, we compare the No-loop and Loop JiT-H/16 students against the pretrained teacher at the original pruning-group endpoints.
Features are extracted from each model's native forward pass, using spatial tokens and excluding context tokens.
For student $m$ and group $g$, we measure
\begin{equation}
    E_m(g) =
    \frac{1}{N}\sum_{i=1}^{N}
    \frac{
        \left\|H^{m}_{i,g}-H^{T}_{i,b_g}\right\|_{\mathrm{F}}
    }{
        \left\|H^{T}_{i,b_g}\right\|_{\mathrm{F}}
    },
\end{equation}
where $b_g$ is the corresponding original teacher endpoint and $N=2{,}048$.

As shown in Fig.~\ref{fig:feature_analysis}, Loop achieves lower relative feature error at 14 of the 16 endpoints, with particularly pronounced differences at intermediate depths.
Averaging equally across endpoints, the error decreases from 0.557 for No-loop to 0.296 for Loop, a 46.8\% relative reduction.
The advantage is not uniform across depth, as Loop exhibits slightly higher errors at endpoints 28 and 32, while both students retain substantial discrepancies at the final endpoint.
These results provide evidence of closer intermediate teacher alignment for the evaluated Loop checkpoint, while revealing persistent discrepancies at late endpoints.

\section{Visualization}
\label{sec:visualization}

\begin{figure*}[t]
    \centering
    \begingroup
    \setlength{\tabcolsep}{1pt}
    \renewcommand{\arraystretch}{1.0}

    \ifdefined\qualImgWidth
    \else
        \newlength{\qualImgWidth}
    \fi
    \setlength{\qualImgWidth}{%
        \dimexpr(\textwidth-8\tabcolsep-2pt)/6\relax
    }

    \newcommand{\showprompt}[2]{%
        \multicolumn{3}{@{}c@{}}{%
            \parbox[t]{%
                \dimexpr3\qualImgWidth+4\tabcolsep\relax
            }{%
                \raggedright
                \footnotesize
                \textbf{#1} \textit{#2}%
            }%
        }%
    }

    \newcommand{\methodlabels}{%
        \scriptsize\textbf{Qwen-Image~\cite{qwenimage}} &
        \scriptsize\textbf{+TinyFusion~\cite{tinyfusion}} &
        \scriptsize\textbf{+TinyLoop (Ours)} &
        \scriptsize\textbf{Qwen-Image~\cite{qwenimage}} &
        \scriptsize\textbf{+TinyFusion~\cite{tinyfusion}} &
        \scriptsize\textbf{+TinyLoop (Ours)}%
    }

    \begin{tabular}{@{}ccc@{\hspace{2pt}}ccc@{}}

        \showprompt{Prompt 1:}{%
            A beautifully designed botanical book cover with layered cream wildflowers and dark green leaves against a muted coral background. The title ``WILD BLOOM'' appears clearly in large ivory serif letters. Fine printed texture, graceful botanical illustration and generous space around the lettering.
        }
        &
        \showprompt{Prompt 2:}{%
            A studio photograph of a matte cream coffee bag with a deep green label reading exactly ``NORTH'' in large clean capital letters. A simple mountain illustration sits beneath the word. Soft directional light, natural paper texture and a few coffee beans on pale stone.
        }
        \\[4pt]

        \includegraphics[width=\qualImgWidth]{%
            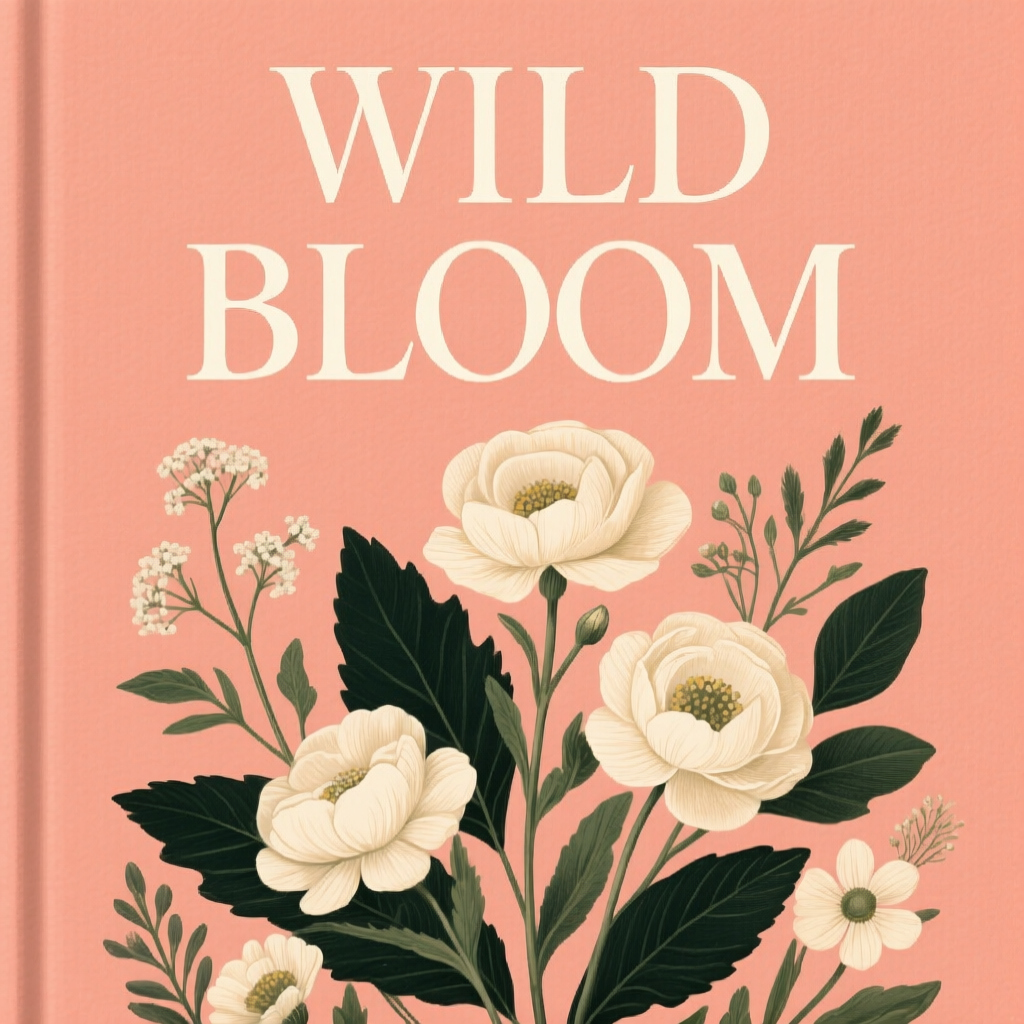
        }
        &
        \includegraphics[width=\qualImgWidth]{%
            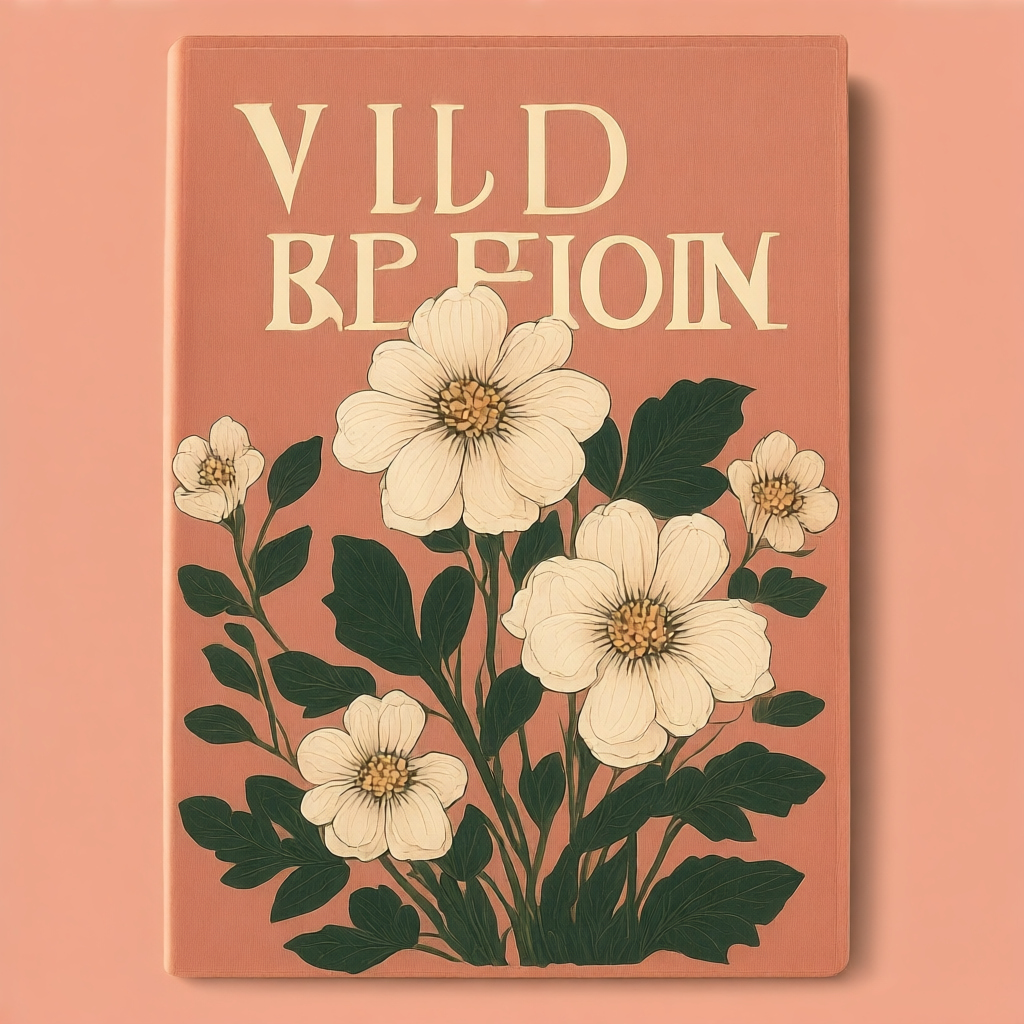
        }
        &
        \includegraphics[width=\qualImgWidth]{%
            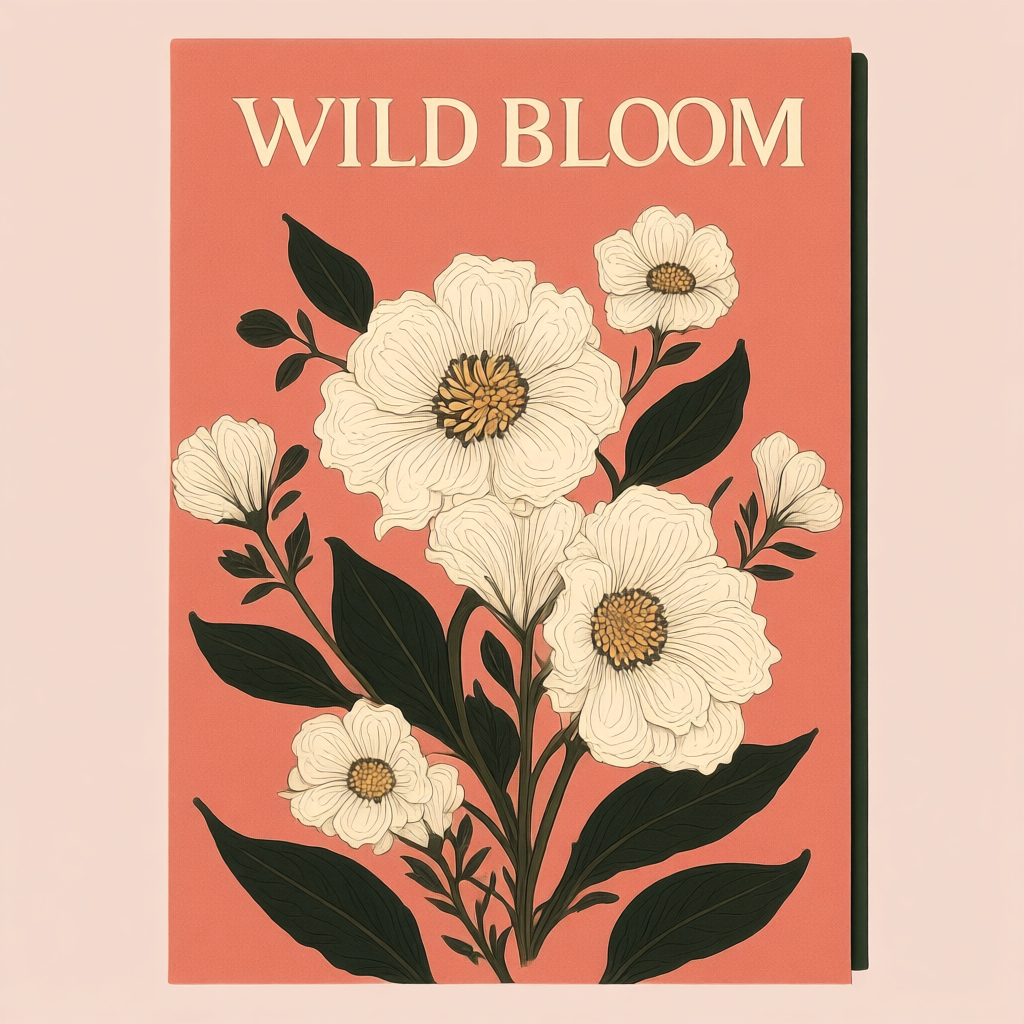
        }
        &
        \includegraphics[width=\qualImgWidth]{%
            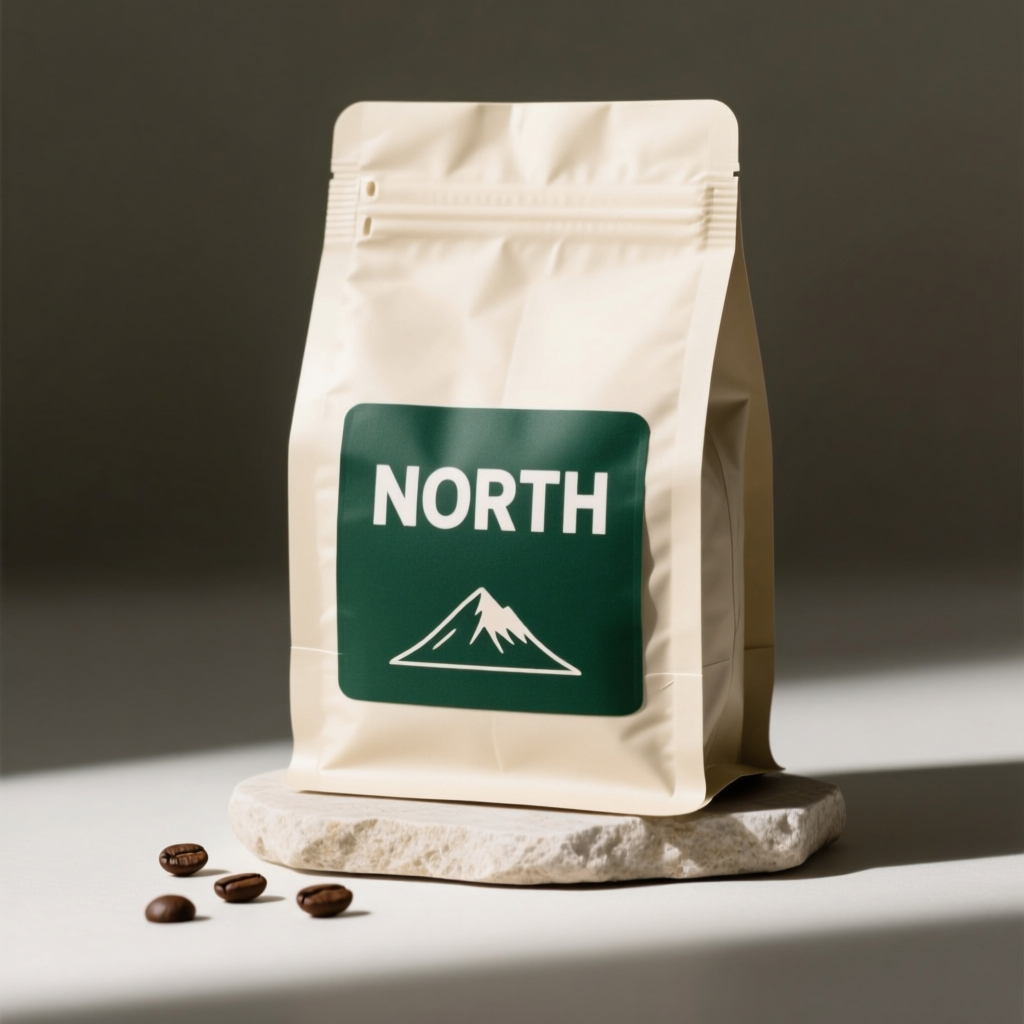
        }
        &
        \includegraphics[width=\qualImgWidth]{%
            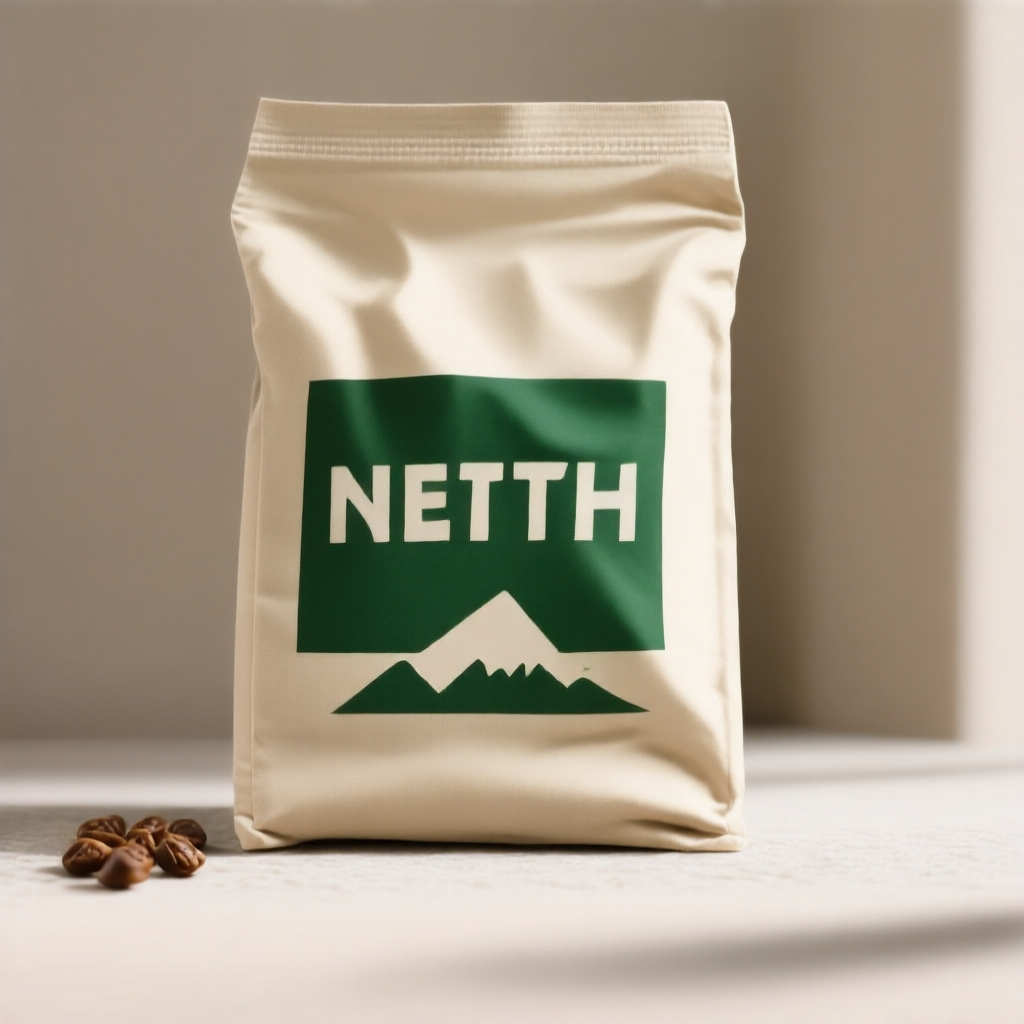
        }
        &
        \includegraphics[width=\qualImgWidth]{%
            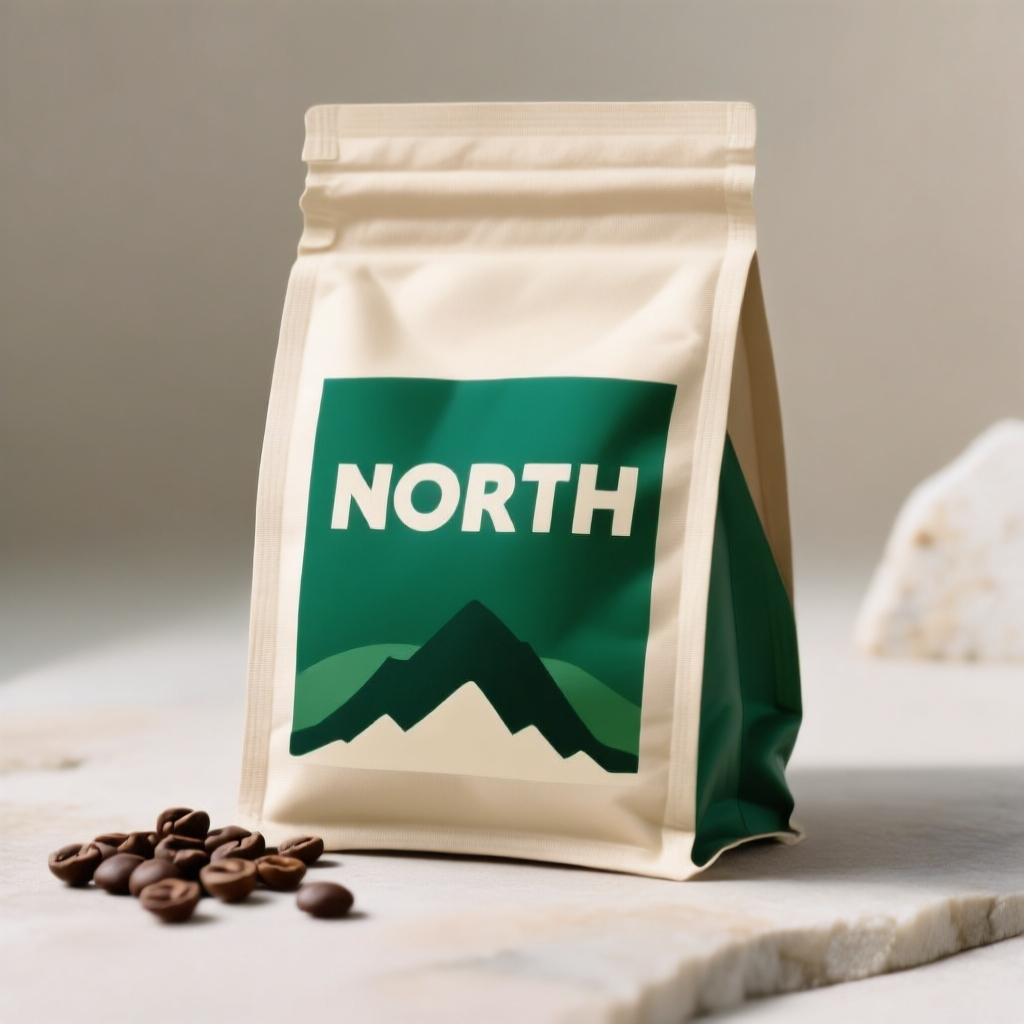
        }
        \\[1pt]

        \showprompt{Prompt 3:}{%
            A small brown rabbit peeking out of a weathered green gardening boot beside flowering chamomile. The boot rests on a rough wooden step with a few scattered petals. Soft morning light, realistic fur and leather, close natural photography with a playful mood.
        }
        &
        \showprompt{Prompt 4:}{%
            A red panda resting along a mossy branch, its striped tail hanging into the foreground. Soft light filters through the green canopy and reveals its rust-colored fur and alert face. Eye-level wildlife photography, intimate framing and a gently blurred forest background.
        }
        \\[4pt]

        \includegraphics[width=\qualImgWidth]{%
            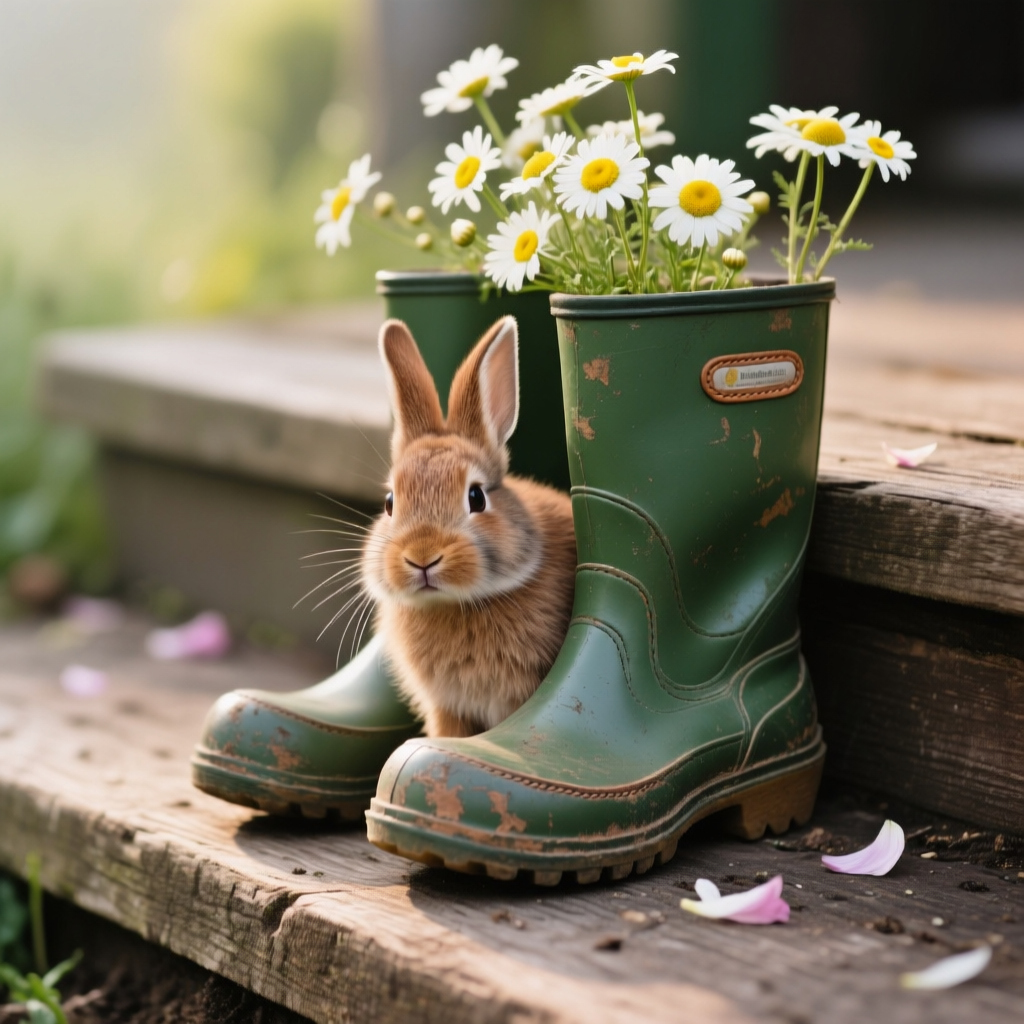
        }
        &
        \includegraphics[width=\qualImgWidth]{%
            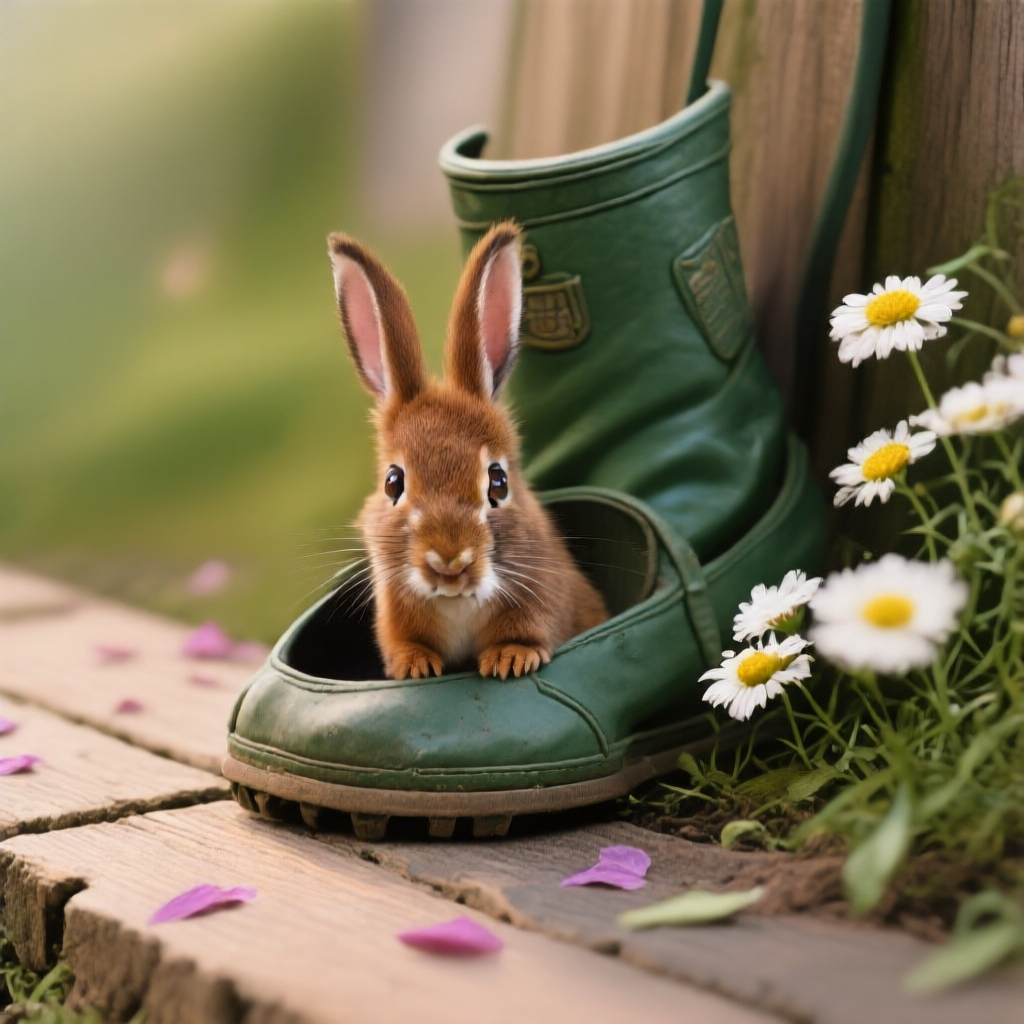
        }
        &
        \includegraphics[width=\qualImgWidth]{%
            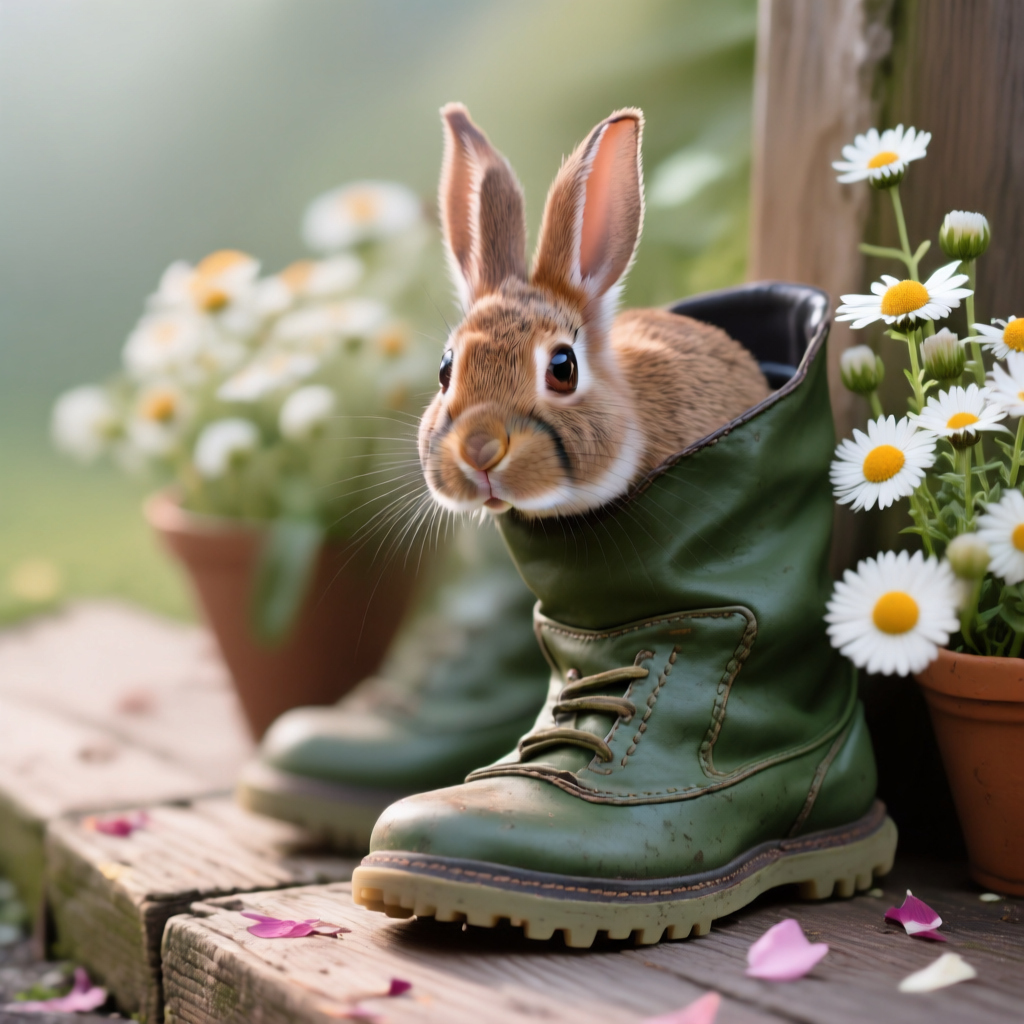
        }
        &
        \includegraphics[width=\qualImgWidth]{%
            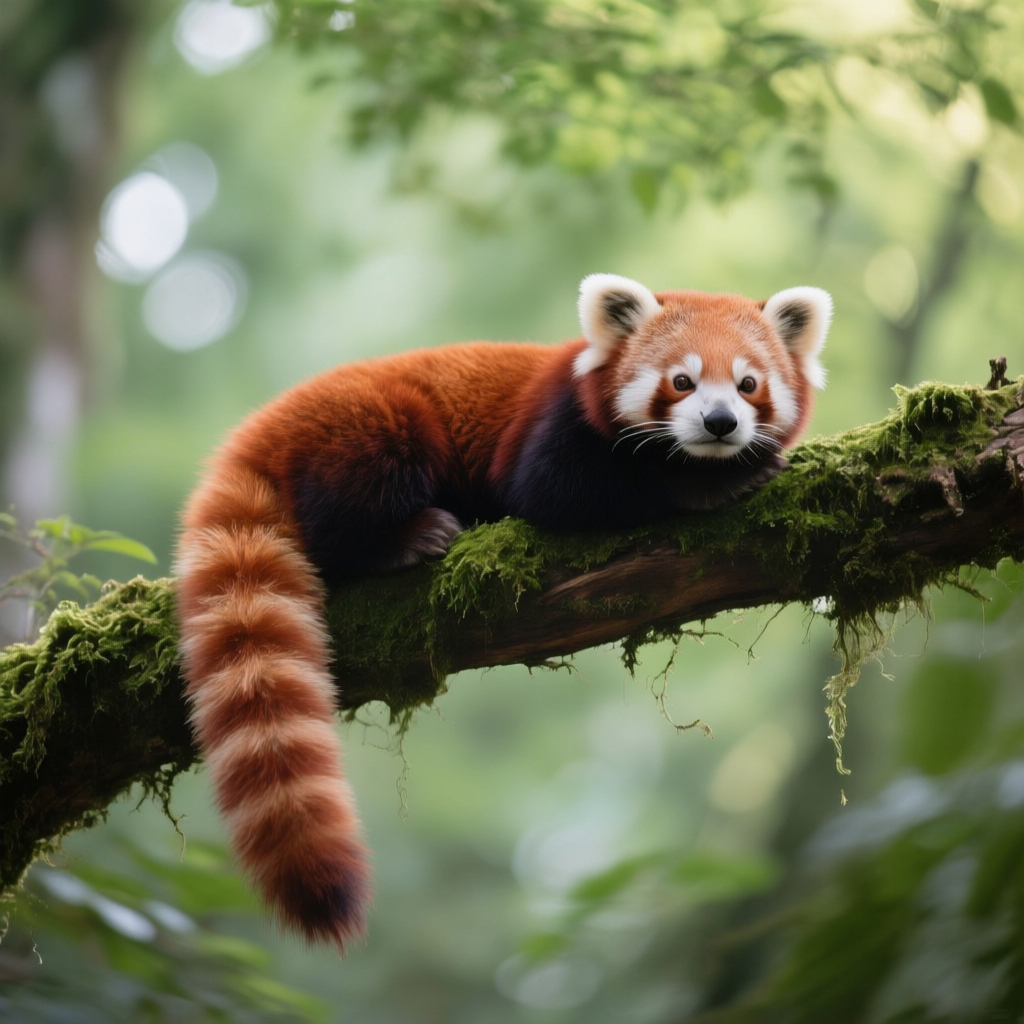
        }
        &
        \includegraphics[width=\qualImgWidth]{%
            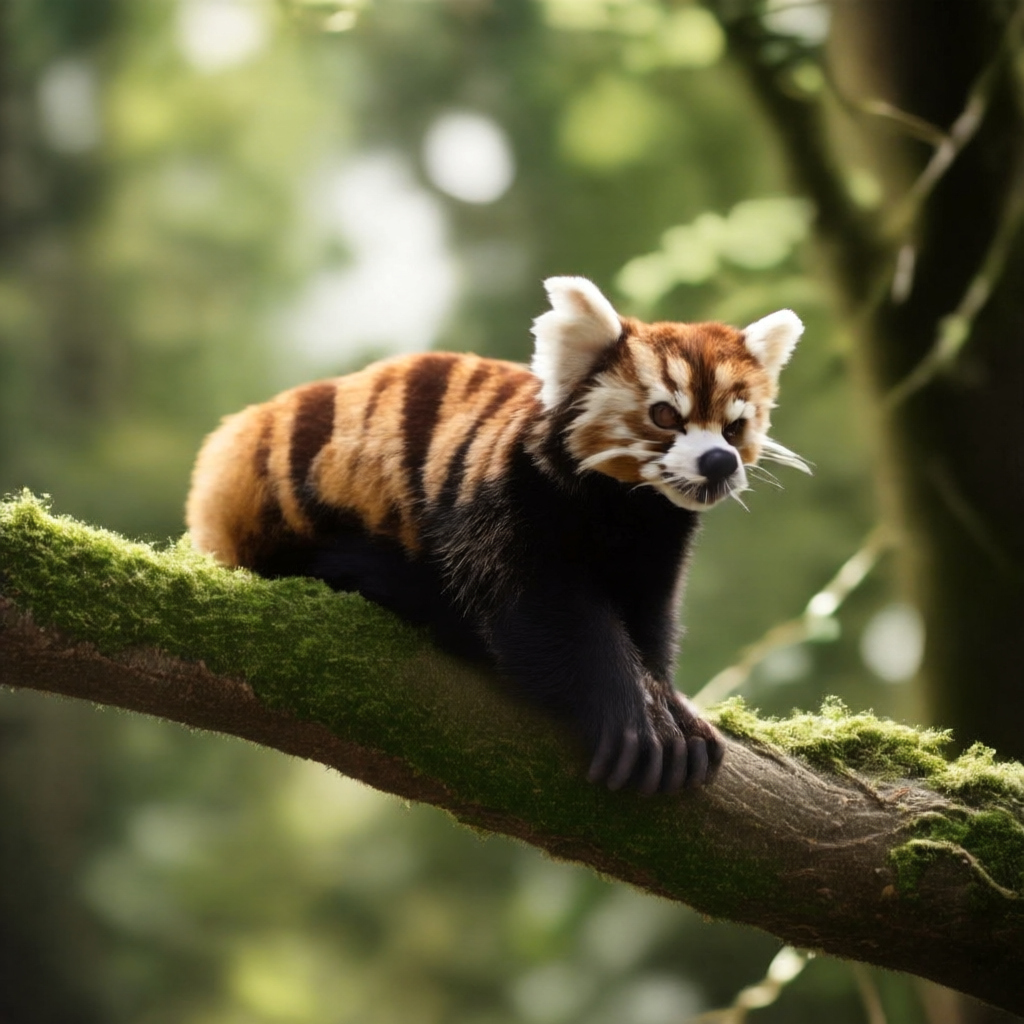
        }
        &
        \includegraphics[width=\qualImgWidth]{%
            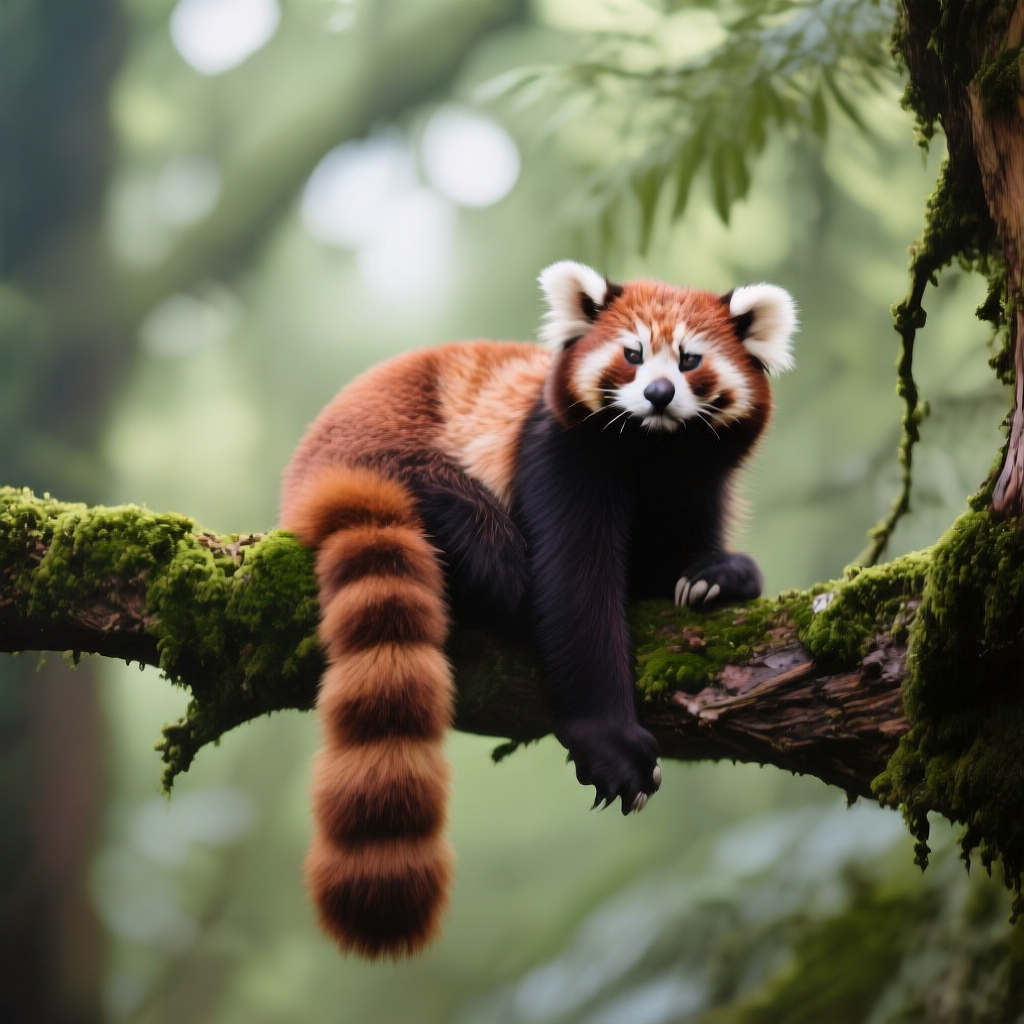
        }
        \\[1pt]

        \showprompt{Prompt 5:}{%
            An intimate portrait of a man with silver hair and round wire spectacles, seated beside a tall window. The shadow of a sheer curtain falls gently across his navy sweater. Direct eye contact, restrained black-and-white photography, luminous skin tones and a softly blurred room.
        }
        &
        \showprompt{Prompt 6:}{%
            A fashion portrait of a woman with a short platinum bob and a sculptural pearl earring, photographed in profile against pale lavender. A soft rim light defines her jaw and the clean silhouette of her black collar. Minimal composition, realistic skin, delicate pearlescent highlights.
        }
        \\[4pt]

        \includegraphics[width=\qualImgWidth]{%
            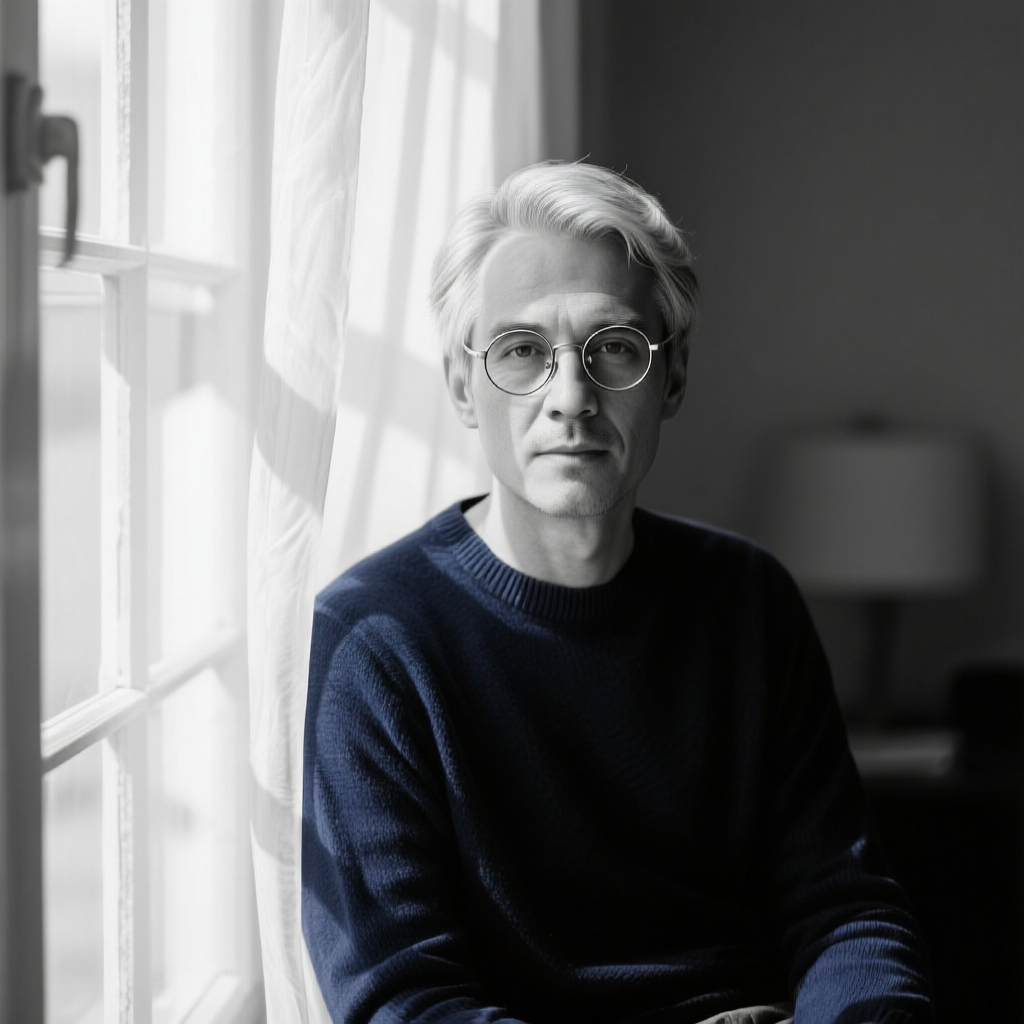
        }
        &
        \includegraphics[width=\qualImgWidth]{%
            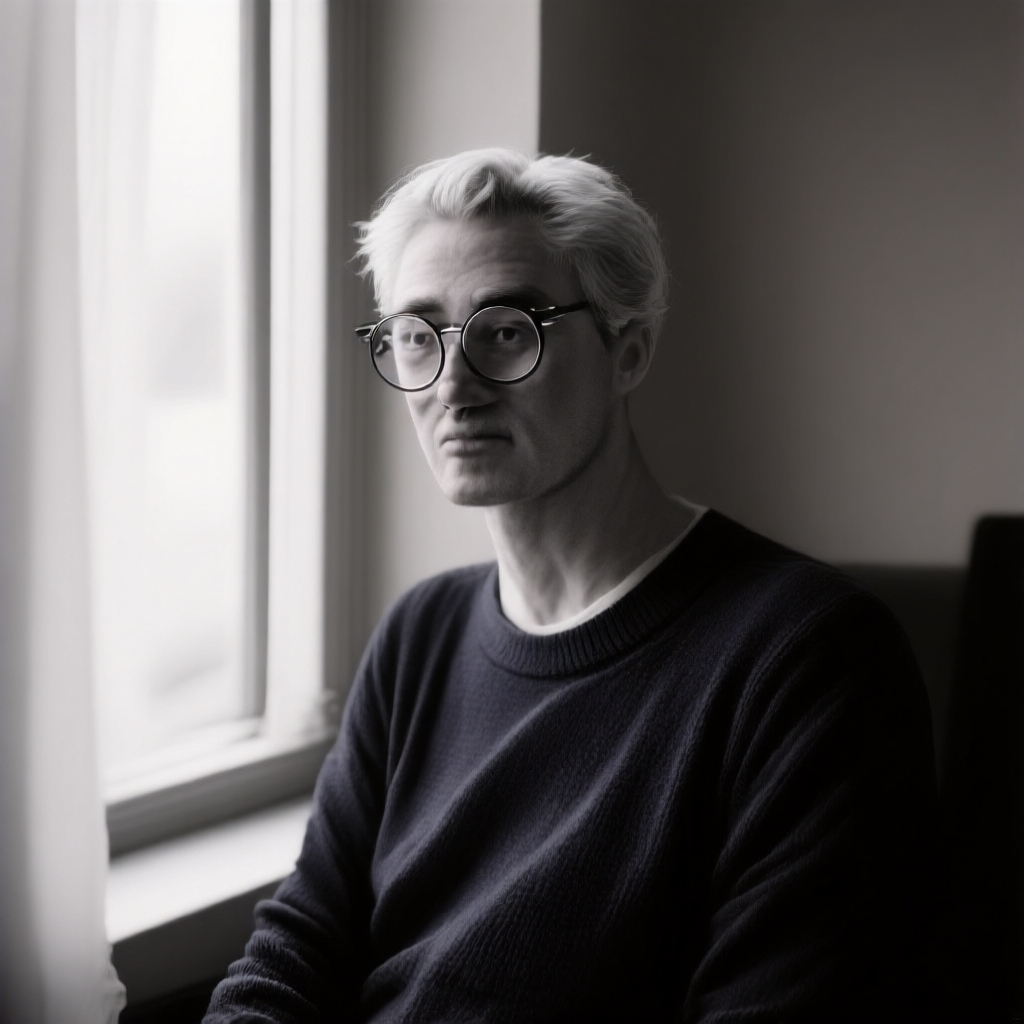
        }
        &
        \includegraphics[width=\qualImgWidth]{%
            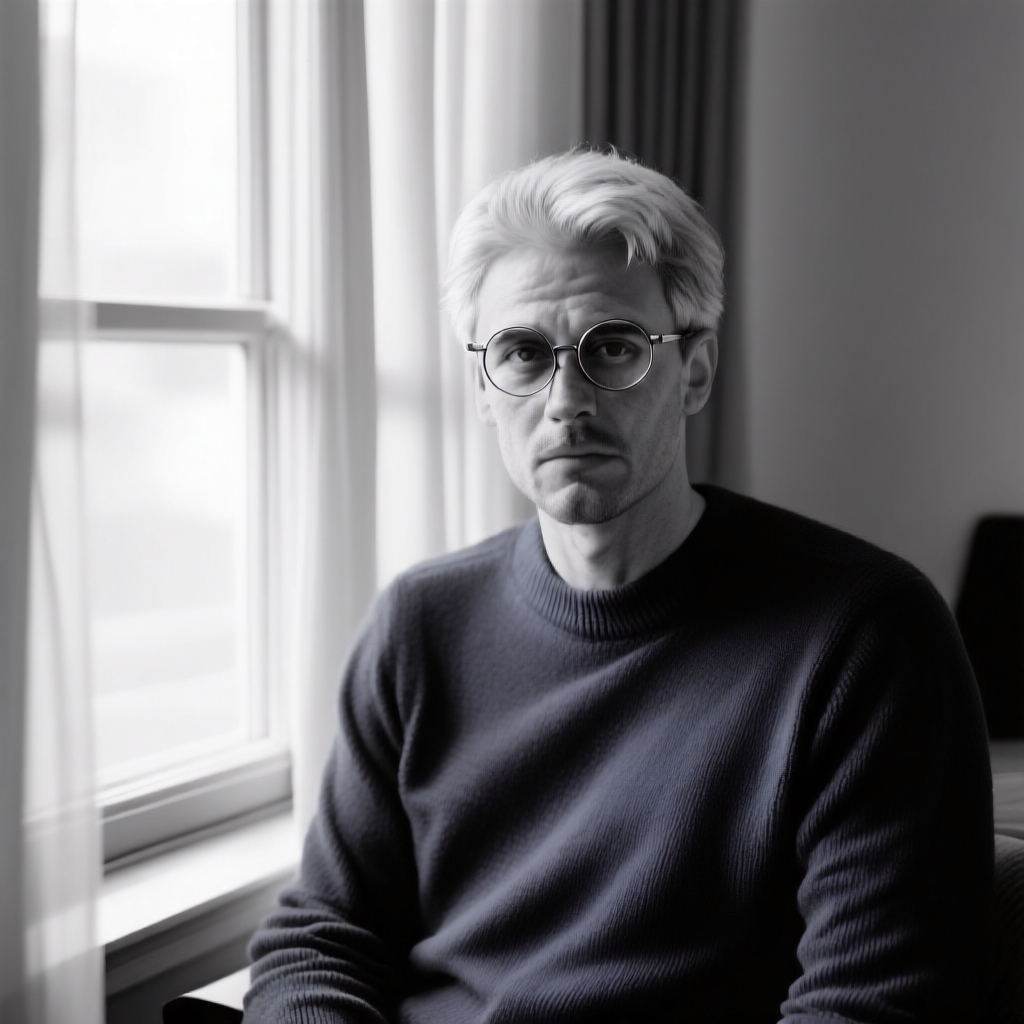
        }
        &
        \includegraphics[width=\qualImgWidth]{%
            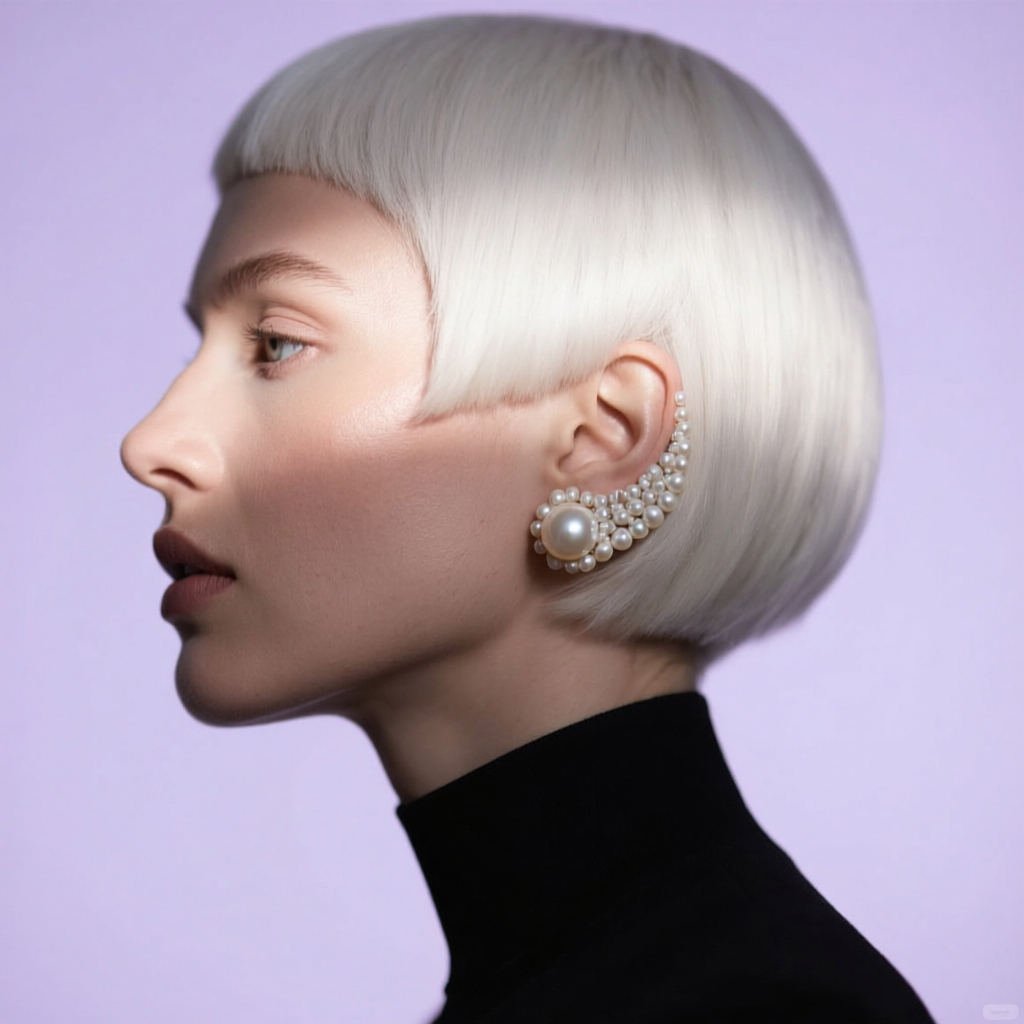
        }
        &
        \includegraphics[width=\qualImgWidth]{%
            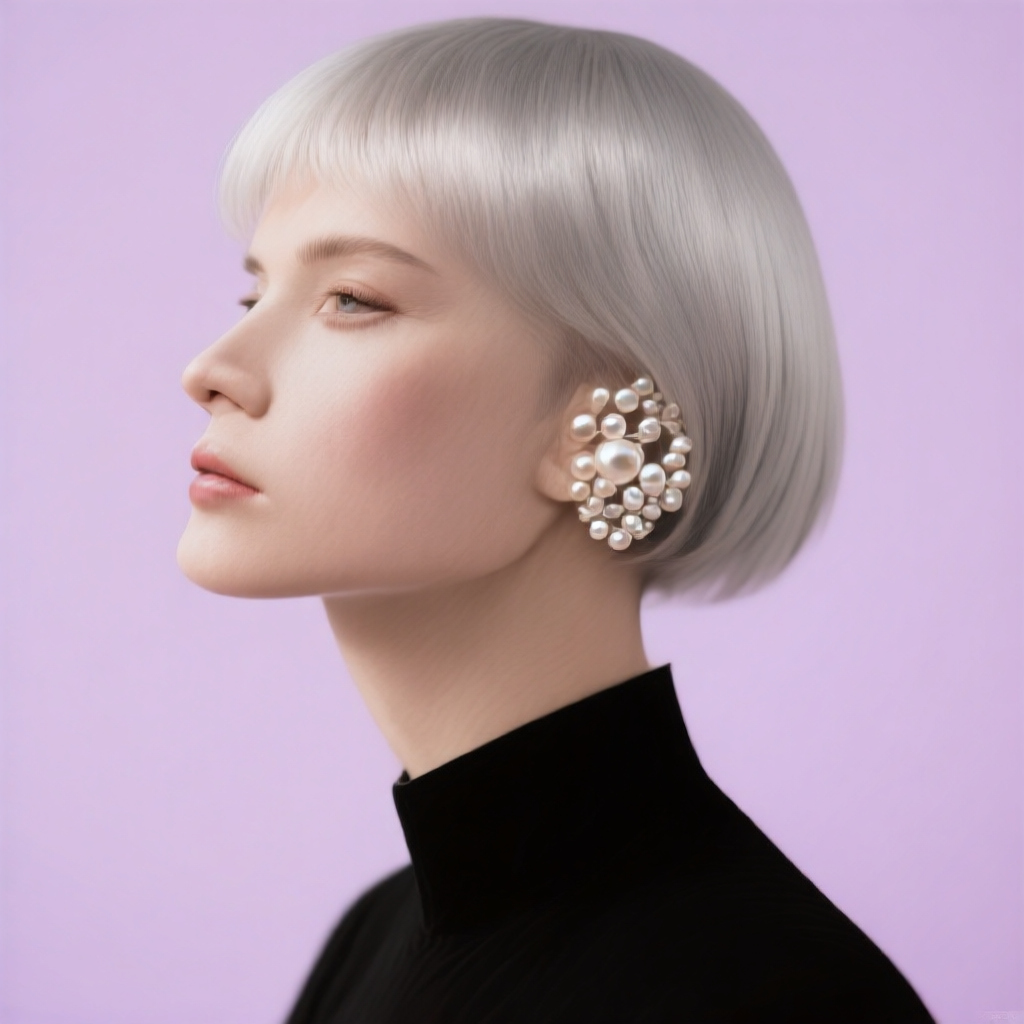
        }
        &
        \includegraphics[width=\qualImgWidth]{%
            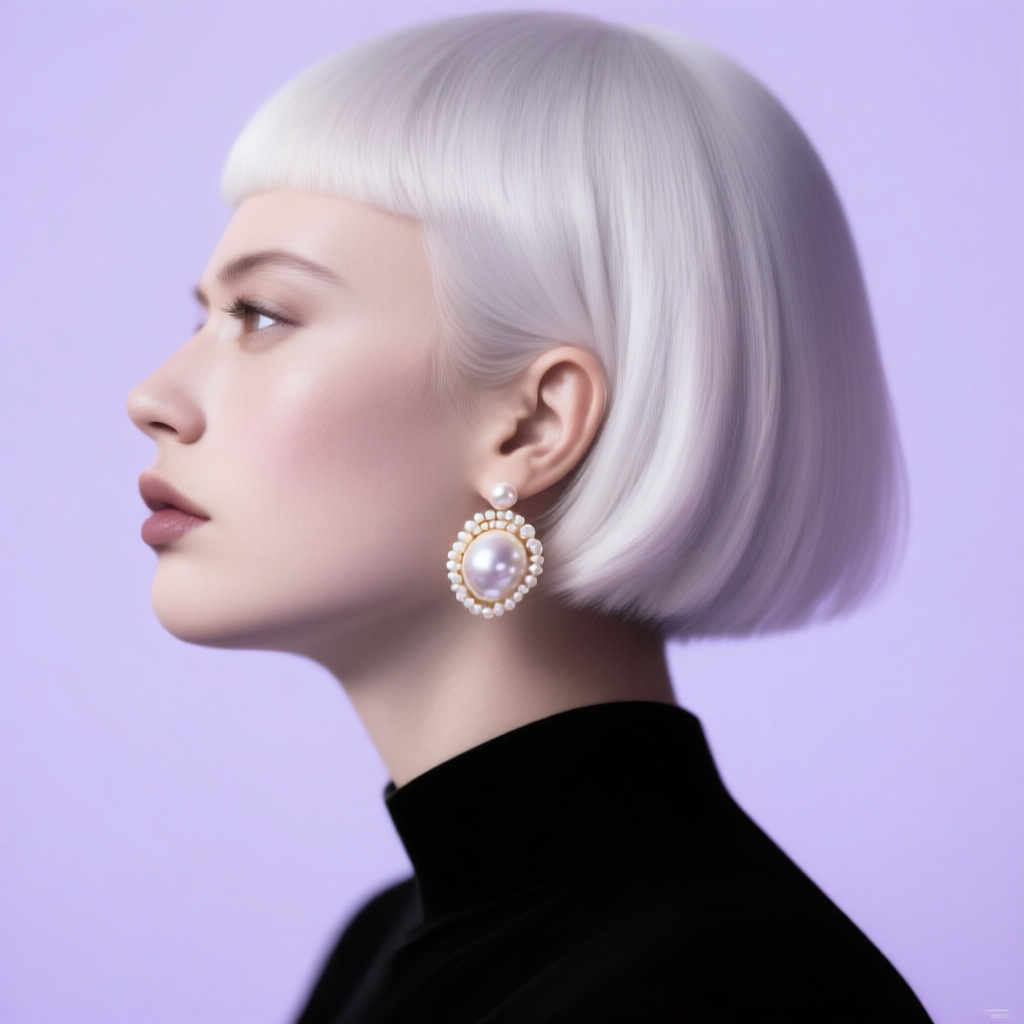
        }
        \\[1pt]

        \showprompt{Prompt 7:}{%
            A raspberry mille-feuille on a pale ceramic plate, with crisp pastry layers, ivory cream and a few fresh berries. Soft light from the side reveals powdered sugar and delicate flakes. Close food photography, a muted rose-colored tablecloth and an elegant off-center arrangement.
        }
        &
        \showprompt{Prompt 8:}{%
            A freshly cut sourdough loaf on a flour-dusted linen cloth, with a small dish of golden butter and a wooden knife nearby. The crust and airy crumb are clearly visible. Warm side-lit food photography, natural brown-and-cream tones and rich rustic texture.
        }
        \\[4pt]

        \includegraphics[width=\qualImgWidth]{%
            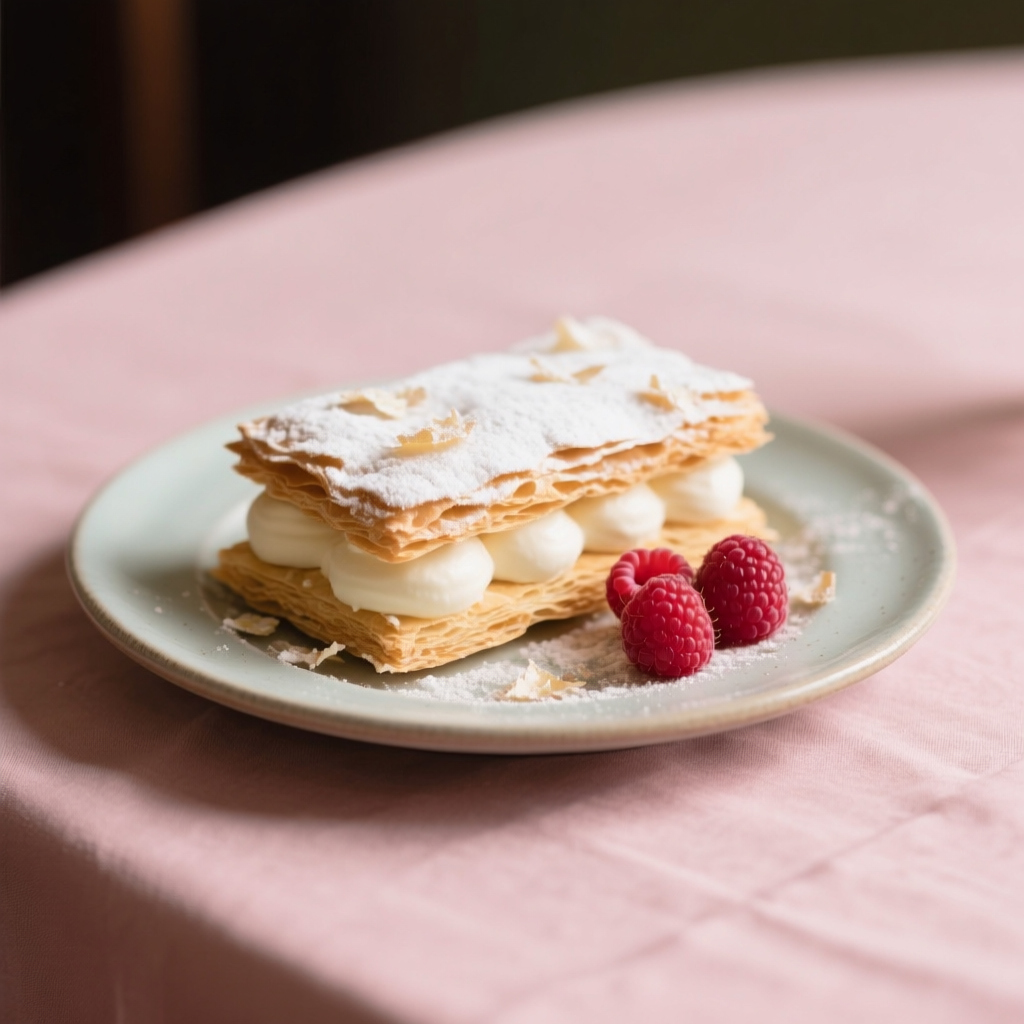
        }
        &
        \includegraphics[width=\qualImgWidth]{%
            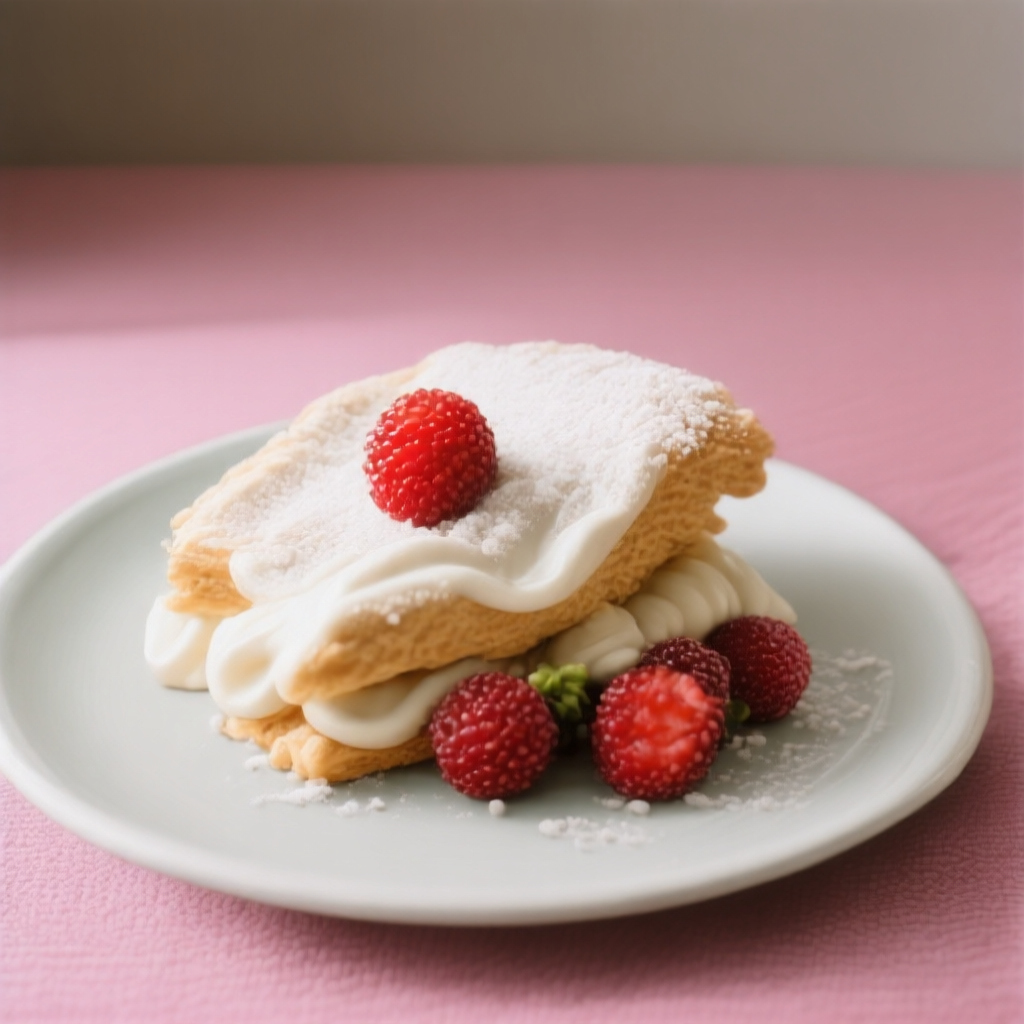
        }
        &
        \includegraphics[width=\qualImgWidth]{%
            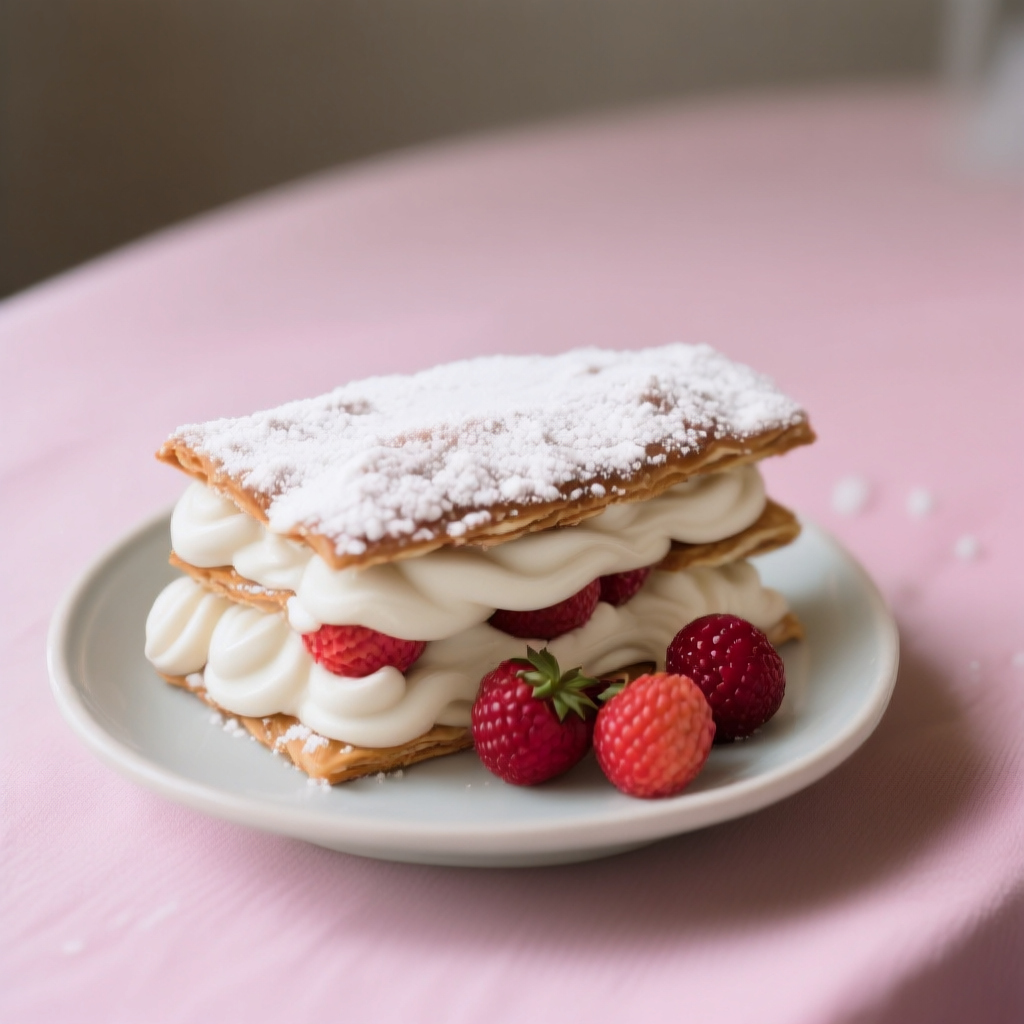
        }
        &
        \includegraphics[width=\qualImgWidth]{%
            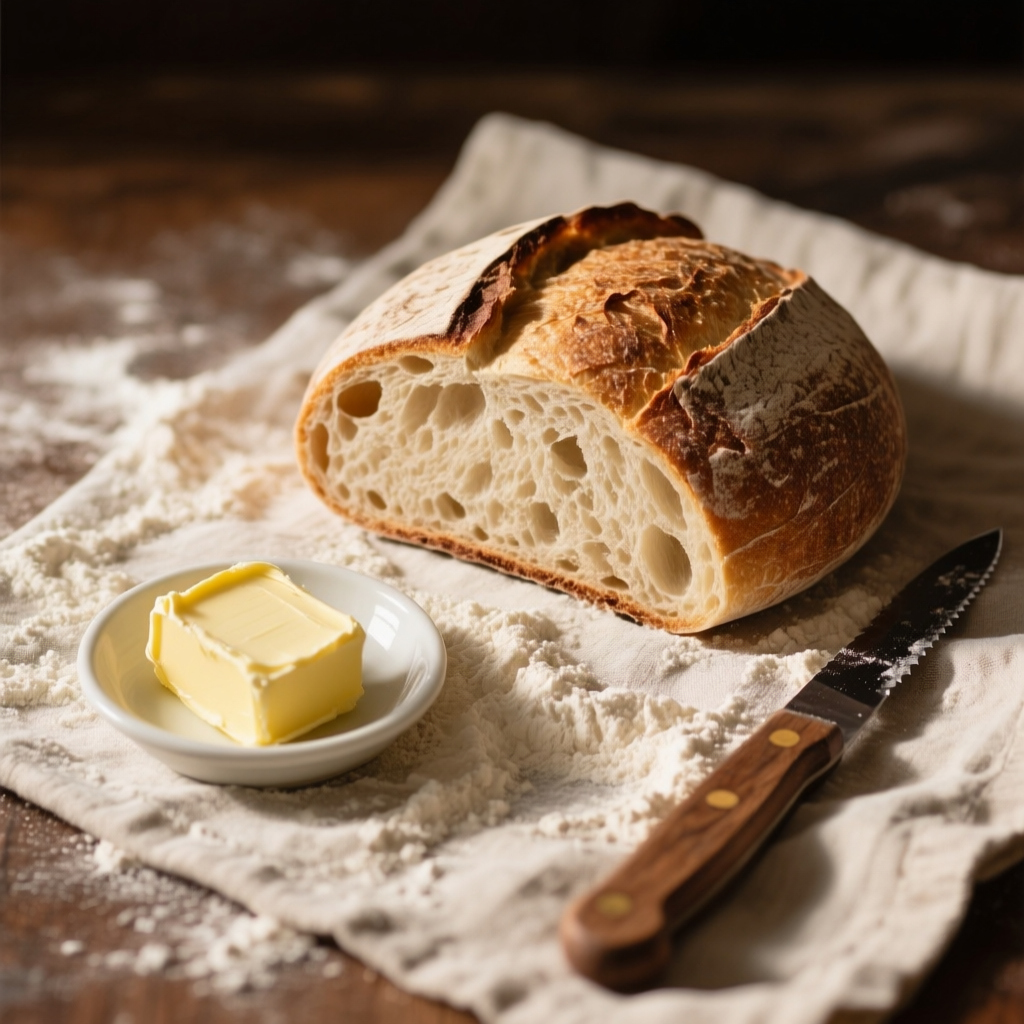
        }
        &
        \includegraphics[width=\qualImgWidth]{%
            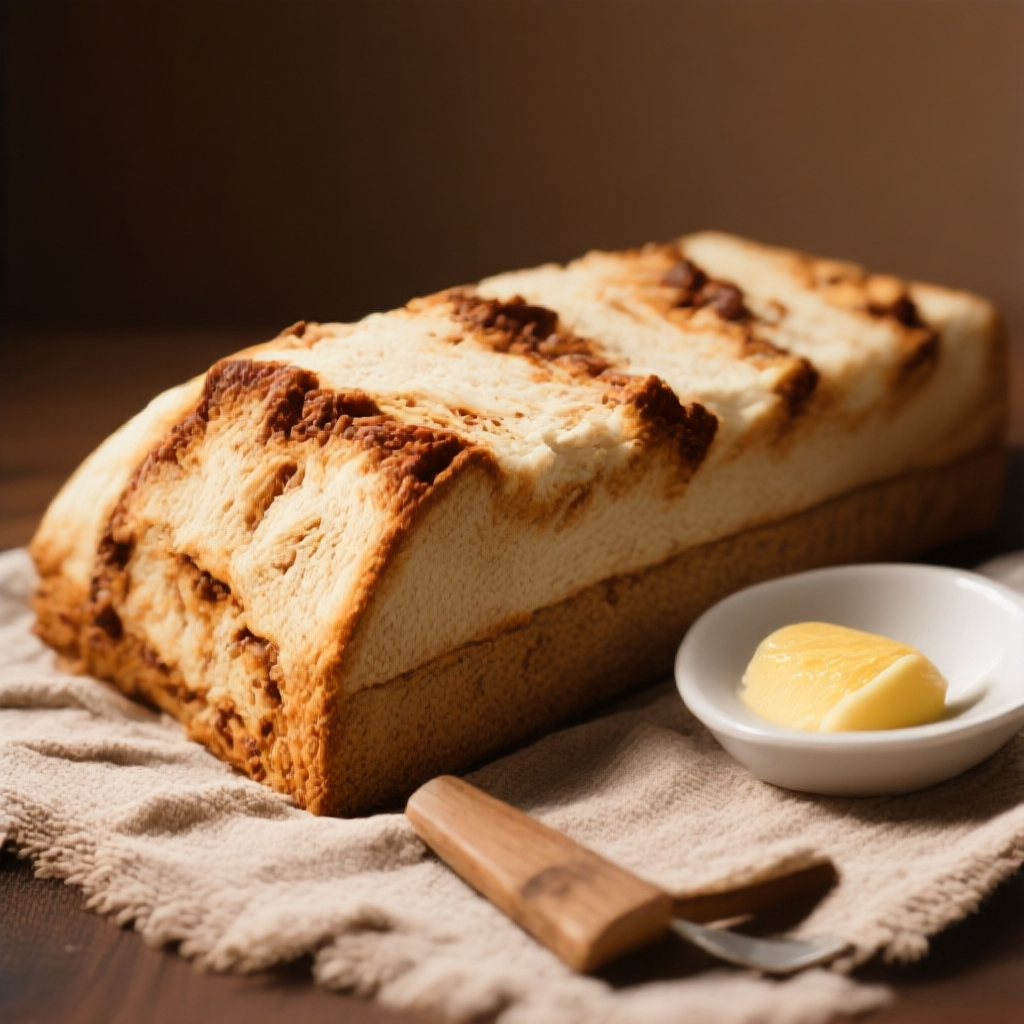
        }
        &
        \includegraphics[width=\qualImgWidth]{%
            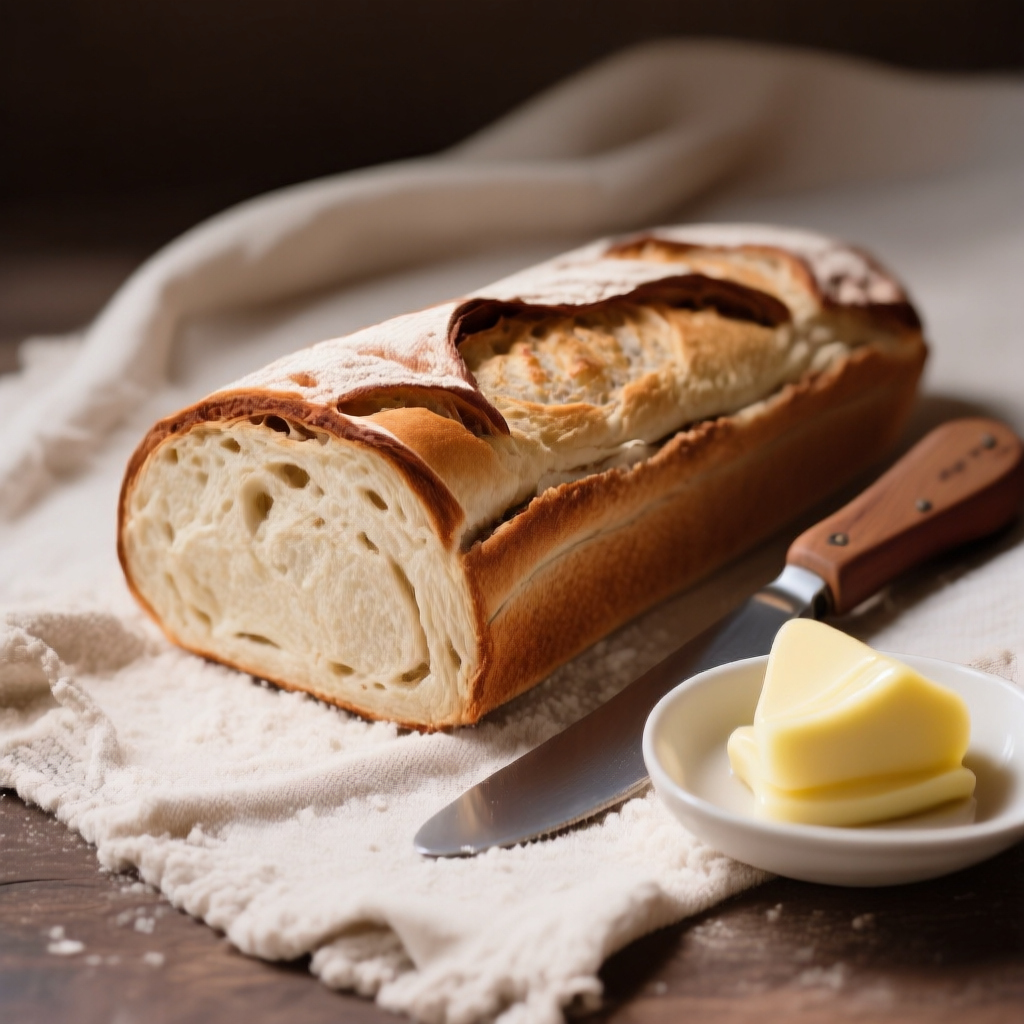
        }
        \\[1pt]

        \showprompt{Prompt 9:}{%
            An elegant ink-and-wash painting of two cranes standing among reeds in shallow water. Fine black brush lines define their feathers, with restrained red accents on their heads. Generous pale paper space, subtle gray washes and a calm asymmetrical composition.
        }
        &
        \showprompt{Prompt 10:}{%
            A large ivory fox with a flowing tail curled around a small mossy shrine in a secluded forest. Tiny lanterns illuminate the stone steps, and blue fireflies drift between the trees. Painterly fantasy art, gentle expression, luminous fur and a quiet protective mood.
        }
        \\[4pt]

        \includegraphics[width=\qualImgWidth]{%
            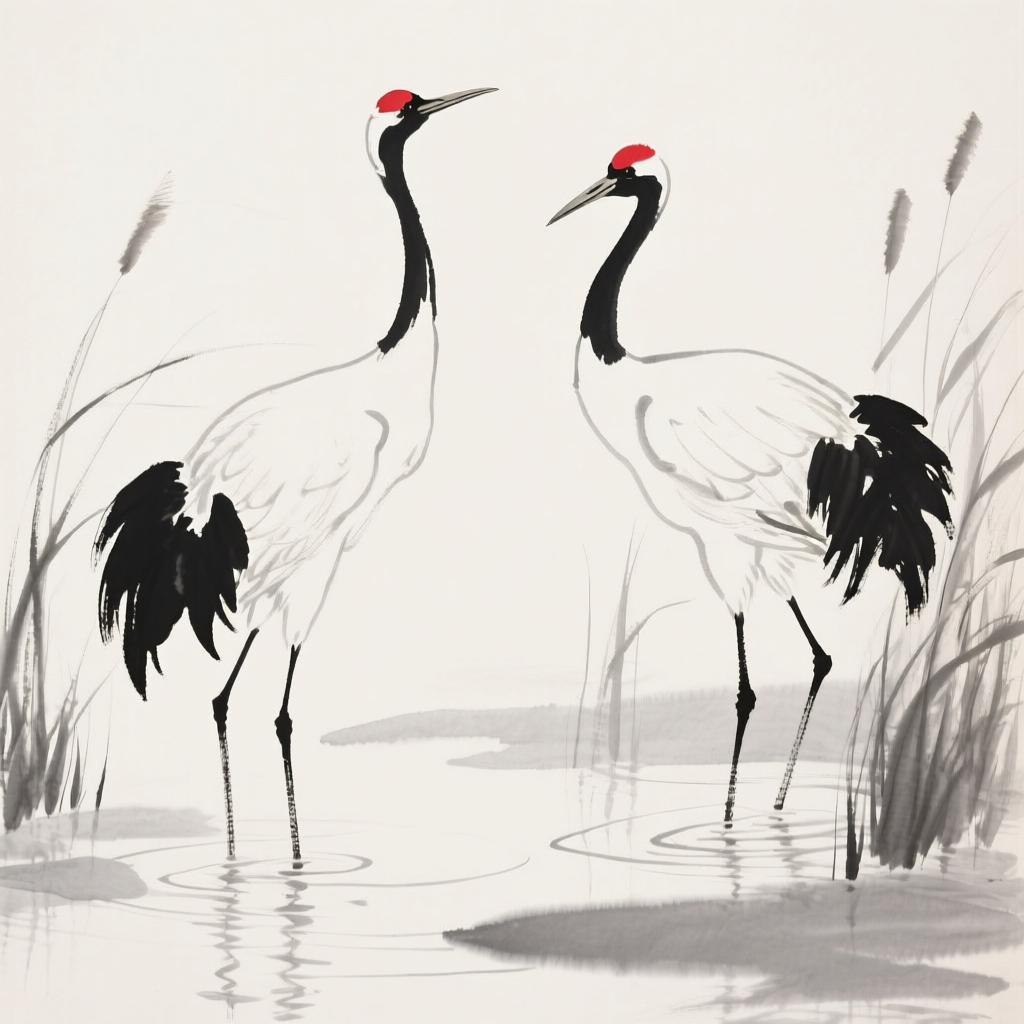
        }
        &
        \includegraphics[width=\qualImgWidth]{%
            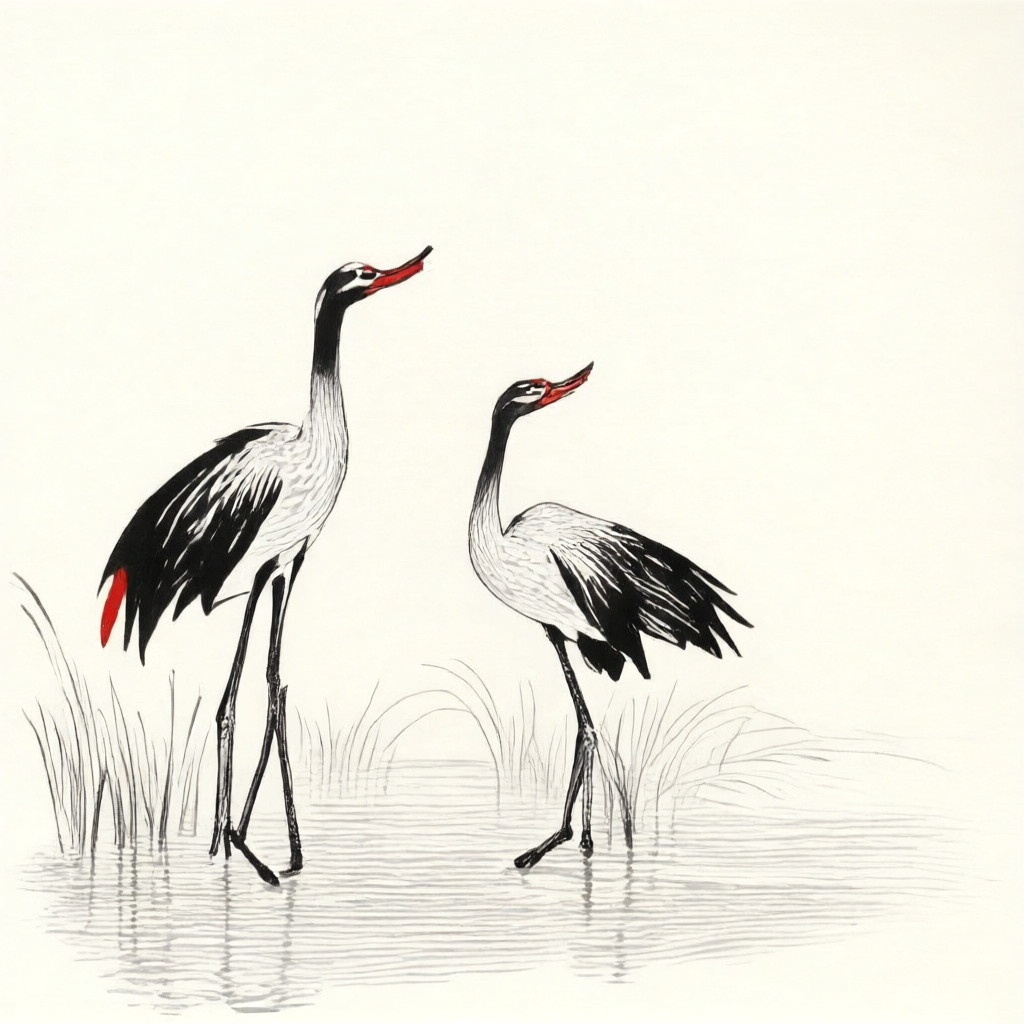
        }
        &
        \includegraphics[width=\qualImgWidth]{%
            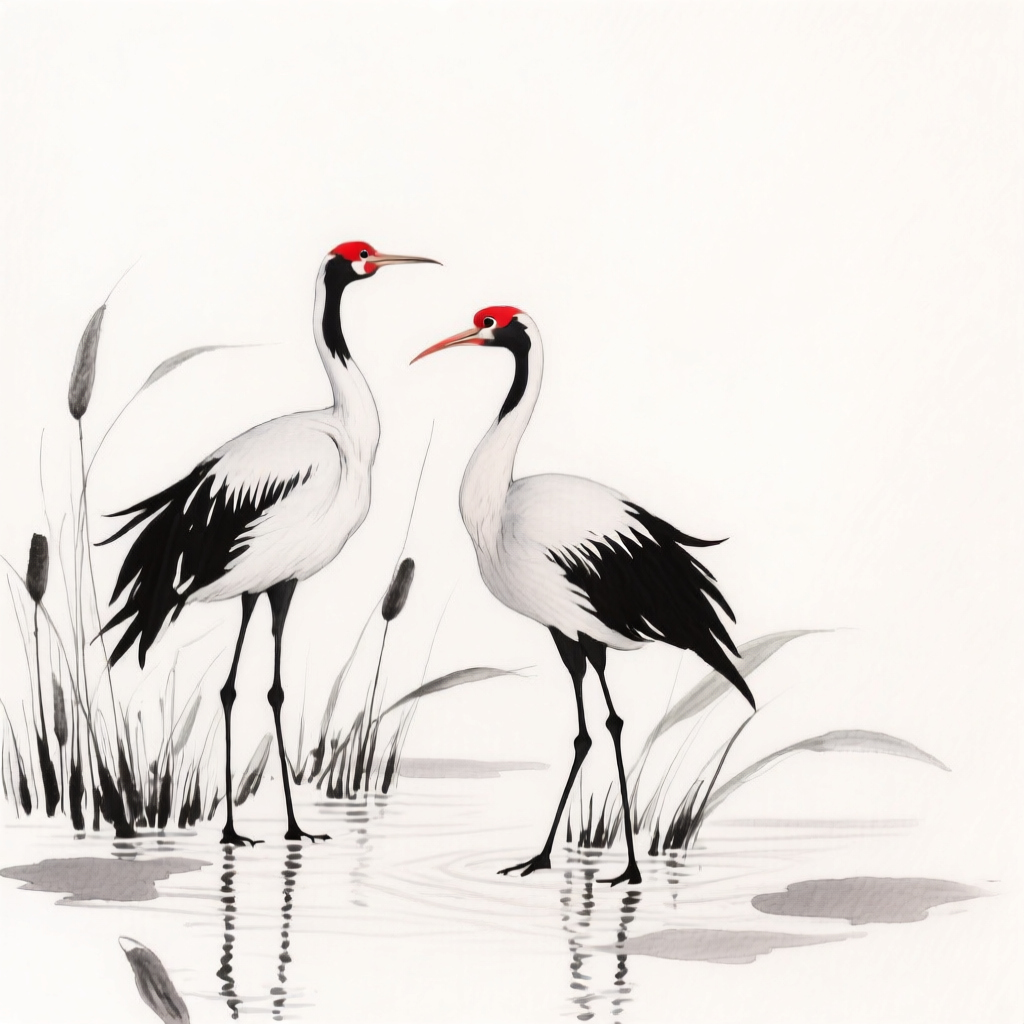
        }
        &
        \includegraphics[width=\qualImgWidth]{%
            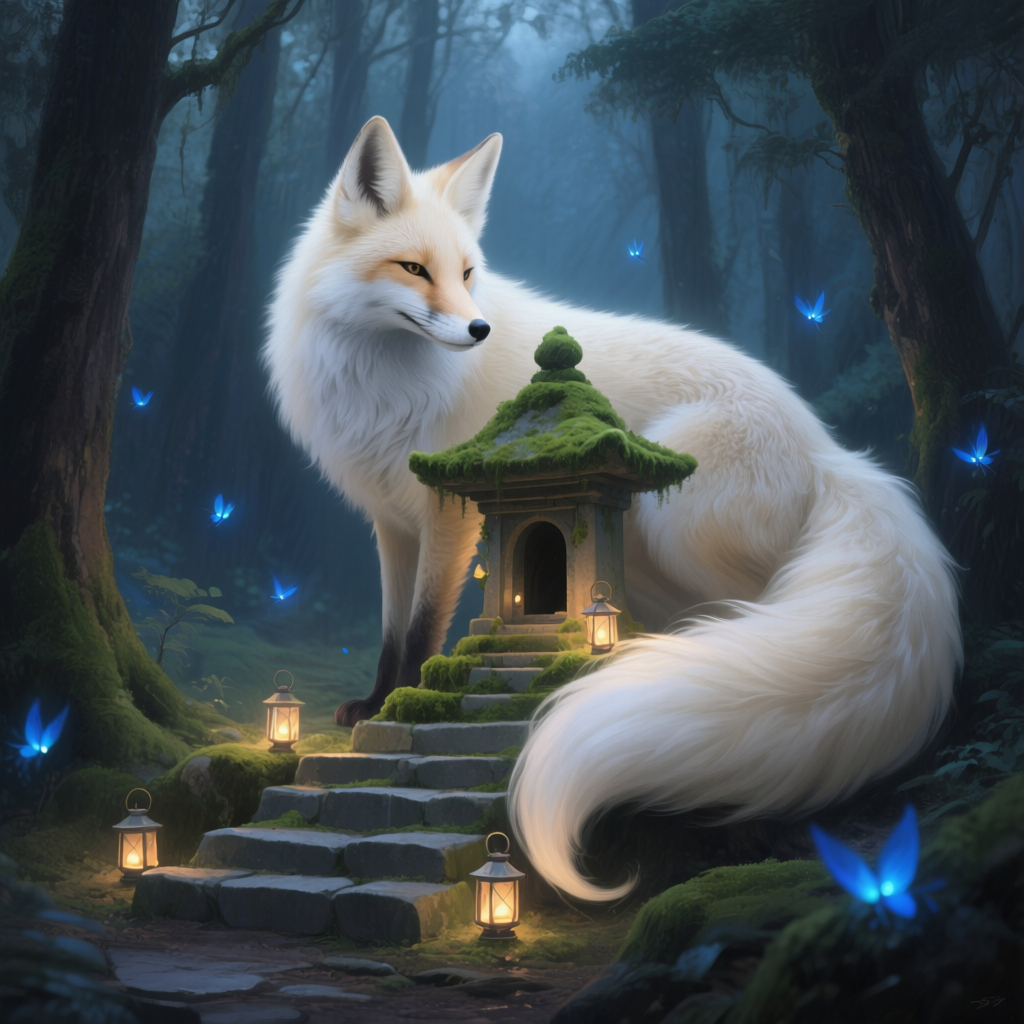
        }
        &
        \includegraphics[width=\qualImgWidth]{%
            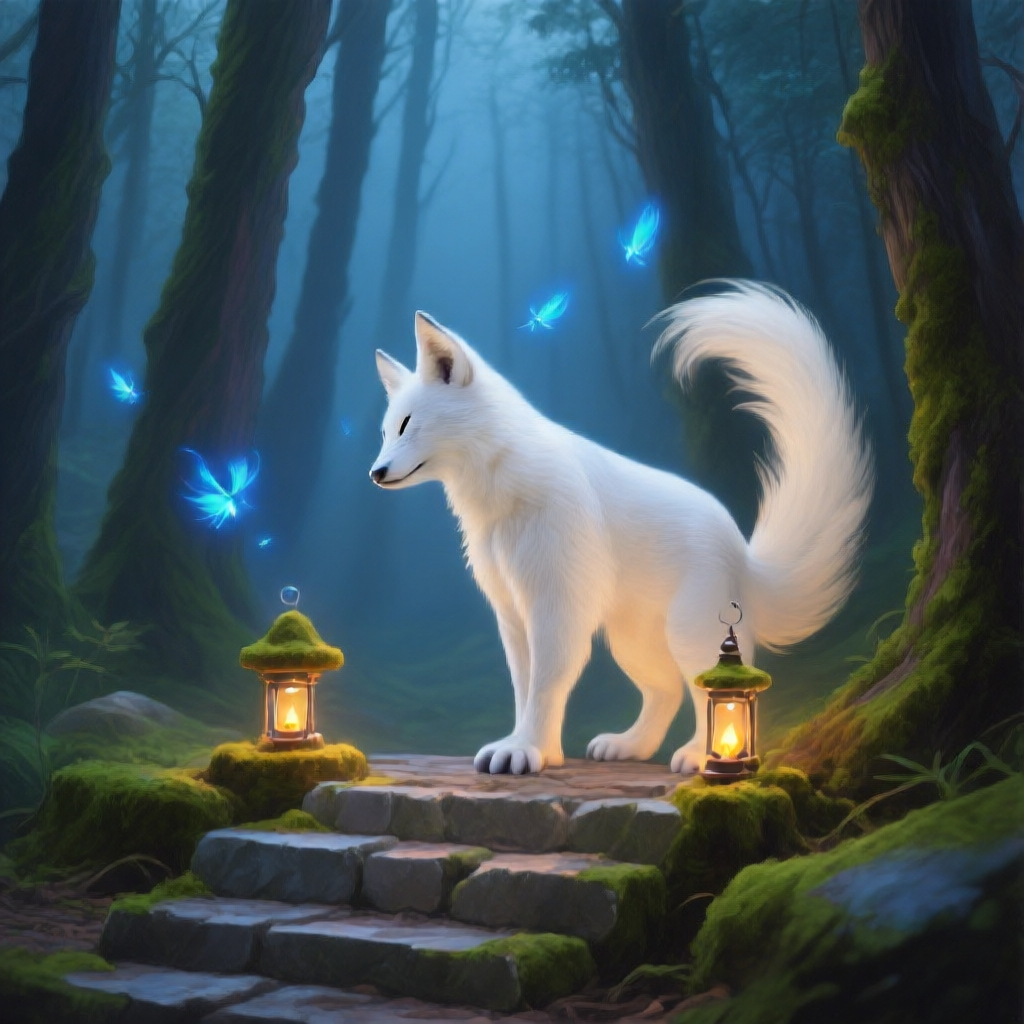
        }
        &
        \includegraphics[width=\qualImgWidth]{%
            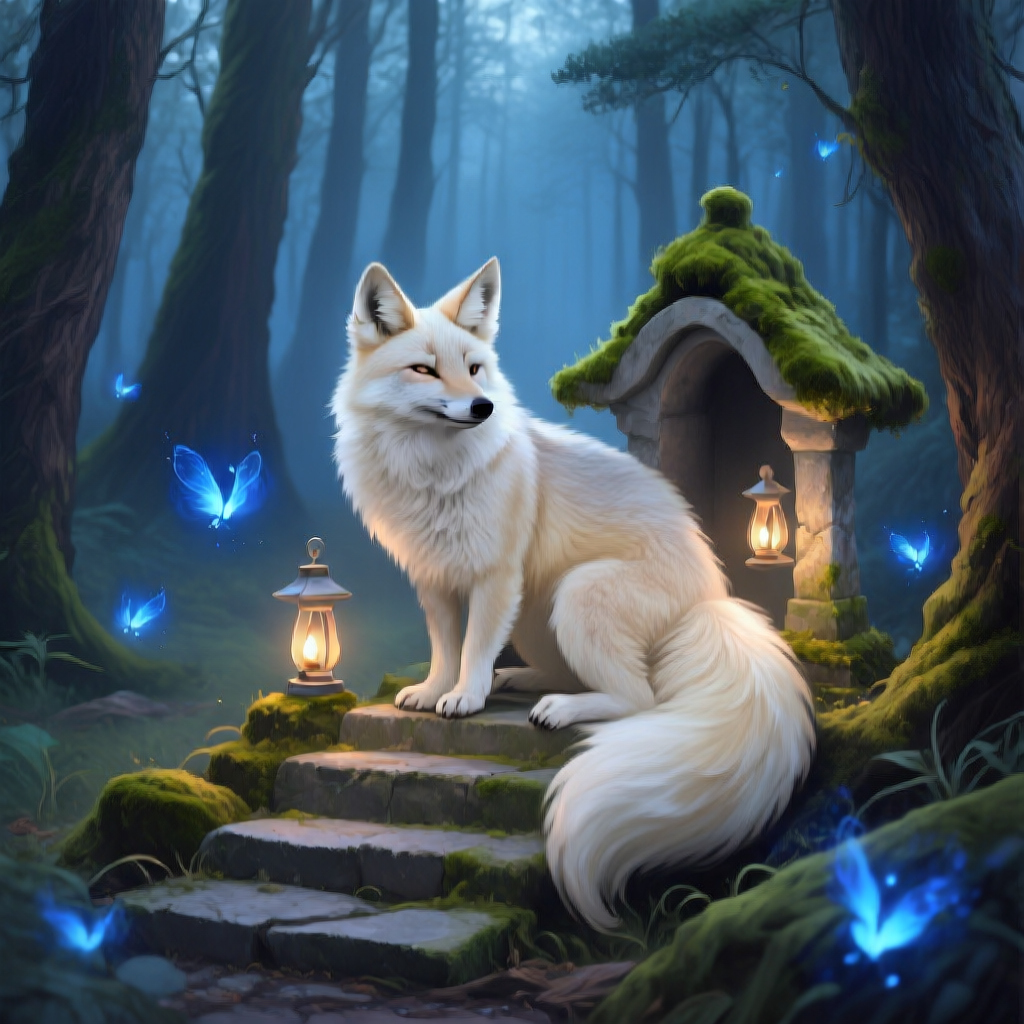
        }
        \\[1pt]

        \methodlabels

    \end{tabular}

    \endgroup
    \caption{\textbf{Qualitative comparison on Qwen-Image.}
    Each row shows two prompts and corresponding results of the original Qwen-Image, TinyFusion, and TinyLoop.}
    \label{fig:qwenimage_gallery}
\end{figure*}

We visualize class-conditional and text-to-image generation with TinyLoop models that retain approximately half the parameters of their respective backbones.
Fig.~\ref{fig:imagenet_gallery} shows shows 64 class-conditional samples generated by the 340M-parameter TinyLoop model derived from the 675M-parameter DiT-XL/2 backbone.
Fig.~\ref{fig:qwenimage_gallery} compares the original 20B-parameter Qwen-Image model with its TinyFusion and TinyLoop variants.

\newlength{\TLDimageSize}
\newlength{\TLDheightLimit}
\newlength{\TLDrowGap}

\newcommand{\TLDfile}[1]{figures/supply_dit/#1.png}
\newcommand{\TLDimage}[1]{%
  \begin{minipage}[c][\TLDimageSize][c]{\TLDimageSize}
    \centering
    \includegraphics[
      width=\TLDimageSize,
      height=\TLDimageSize,
      keepaspectratio
    ]{\TLDfile{#1}}%
  \end{minipage}%
}
\newcommand{\TLDrow}[8]{%
  \TLDimage{#1} & \TLDimage{#2} &
  \TLDimage{#3} & \TLDimage{#4} &
  \TLDimage{#5} & \TLDimage{#6} &
  \TLDimage{#7} & \TLDimage{#8}%
}

\clearpage
\begin{figure*}[p]
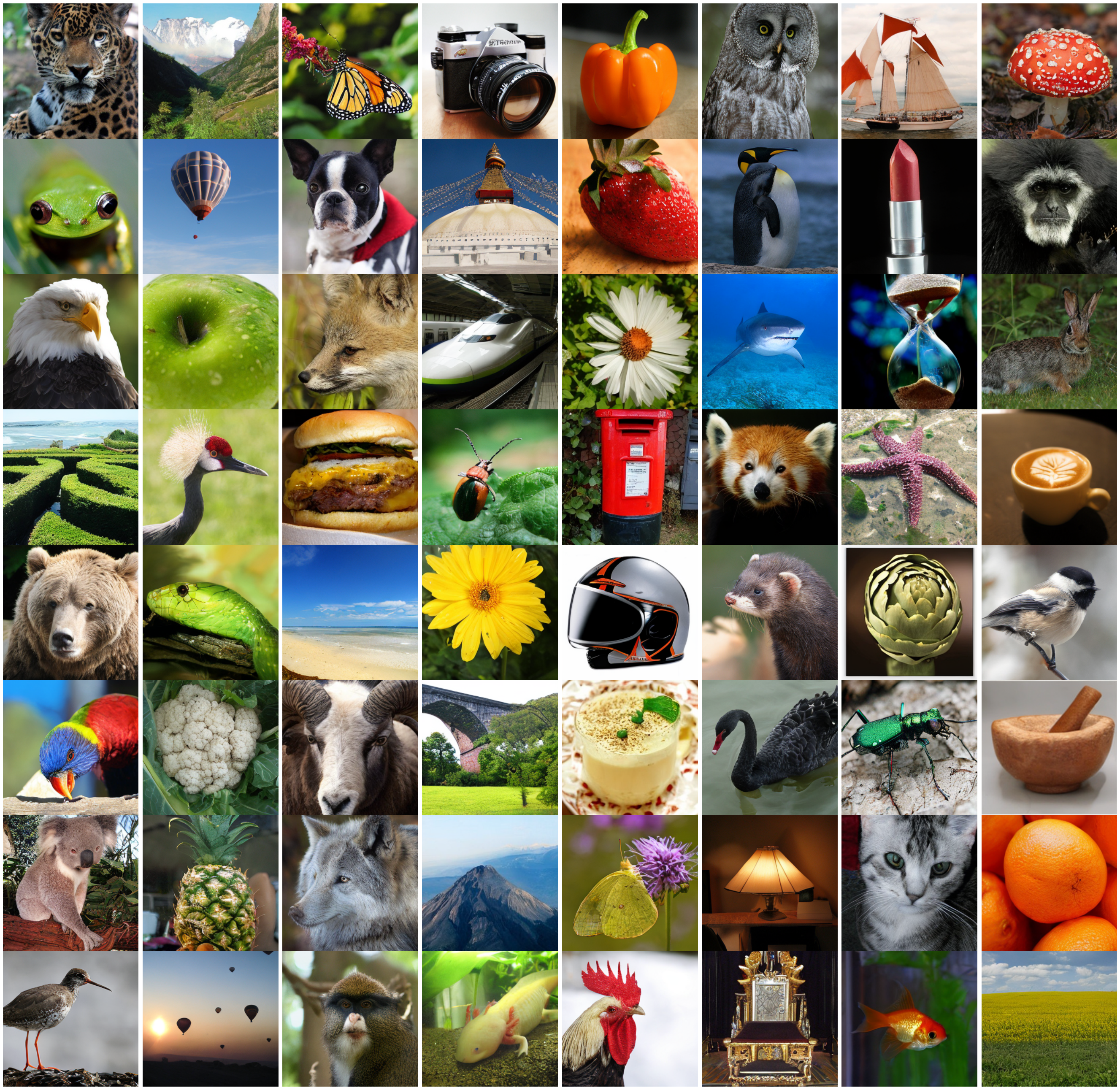

  \centering
  \begingroup

  \def\TLDrows{8}
  \setlength{\tabcolsep}{1pt}
  \renewcommand{\arraystretch}{1}
  \setlength{\parindent}{0pt}
  \setlength{\parskip}{0pt}
  \setlength{\lineskip}{0pt}
  \setlength{\TLDrowGap}{1mm}

  \setlength{\TLDimageSize}{%
    \dimexpr(\textwidth-14\tabcolsep)/8\relax
  }

  \setlength{\TLDheightLimit}{%
    \dimexpr(\textheight-25mm+\TLDrowGap)/\TLDrows
    -\TLDrowGap\relax
  }

  \ifdim\TLDimageSize>\TLDheightLimit
    \setlength{\TLDimageSize}{\TLDheightLimit}
  \fi

    \begin{tabular}{@{}cccccccc@{}}
      \TLDrow{01}{02}{03}{04}{05}{06}{07}{08}\\[\TLDrowGap]
      \TLDrow{09}{10}{11}{12}{13}{14}{15}{16}\\[\TLDrowGap]
      \TLDrow{17}{18}{19}{20}{21}{22}{23}{24}\\[\TLDrowGap]
      \TLDrow{25}{26}{27}{28}{29}{30}{31}{32}\\[\TLDrowGap]
      \TLDrow{33}{34}{35}{36}{37}{38}{39}{40}\\[\TLDrowGap]
      \TLDrow{41}{42}{43}{44}{45}{46}{47}{48}\\[\TLDrowGap]
      \TLDrow{49}{50}{51}{52}{53}{54}{55}{56}\\[\TLDrowGap]
      \TLDrow{57}{58}{59}{60}{61}{62}{63}{64}
    \end{tabular}\par

  \endgroup
    \caption{\textbf{Class-conditional generation on ImageNet-256.}
    The grid shows $256\times256$ samples from DiT-XL/2 with TinyLoop.}
  \label{fig:imagenet_gallery}
\end{figure*}
\clearpage

\end{document}